\documentclass[pdflatex,sn-mathphys-num]{sn-jnl}

\usepackage{graphicx}%
\usepackage{multirow}%
\usepackage{amsmath,amssymb,amsfonts}%
\usepackage{amsthm}%
\usepackage{mathrsfs}%
\usepackage[title]{appendix}%
\usepackage{xcolor}%
\newif\ifshowrevisions
\showrevisionsfalse
\definecolor{revisionblue}{RGB}{0,72,155}
\DeclareRobustCommand{\rev}[1]{\ifshowrevisions\textcolor{revisionblue}{#1}\else#1\fi}
\usepackage{textcomp}%
\usepackage{manyfoot}%
\usepackage{booktabs}%
\usepackage{algorithm}%
\usepackage{algorithmicx}%
\usepackage{algpseudocode}%
\usepackage{listings}%
\usepackage{tabularx}

\theoremstyle{thmstyleone}%
\theoremstyle{thmstyletwo}%

\theoremstyle{thmstylethree}%

\usepackage{fvextra}
\usepackage[most]{tcolorbox}
\usepackage{enumitem}
\usepackage{array}
\usepackage{makecell}
\usepackage{xltabular}
\makeatletter
\let\OriginalNormalSize\normalsize
\let\OriginalFigureCaptionFont\figurecaptionfont
\let\OriginalTableCaptionFont\tablecaptionfont
\newcommand{\MainTextLayout}{%
  \renewcommand\normalsize{\OriginalNormalSize\@setfontsize\normalsize{11pt}{15.5pt}}%
  \renewcommand\figurecaptionfont{\reset@font\fontfamily{\rmdefault}\fontsize{9.5bp}{12bp}\selectfont}%
  \renewcommand\tablecaptionfont{\reset@font\fontsize{9.5bp}{12bp}\selectfont}%
  \normalsize}
\newcommand{\SupplementTextLayout}{%
  \renewcommand\normalsize{\OriginalNormalSize\@setfontsize\normalsize{10pt}{13pt}}%
  \let\figurecaptionfont\OriginalFigureCaptionFont
  \let\tablecaptionfont\OriginalTableCaptionFont
  \normalsize}
\renewcommand\abstractheadfont{\reset@font\fontsize{12bp}{15bp}\bfseries\selectfont\centering}
\renewcommand\abstractfont{\reset@font\fontsize{11bp}{15.5bp}\selectfont\leftskip=0pt\rightskip=0pt\parfillskip=0pt plus 1fil}
\renewcommand\keywordfont{\reset@font\fontsize{10bp}{13bp}\selectfont\leftskip=0pt\rightskip=0pt plus .5fil}
\makeatother
\hypersetup{hypertexnames=false,pdftitle={Clinically grounded large language models for personalized diabetes management with continuous glucose monitoring},pdfauthor={Shenjian Gu et al.}}
\definecolor{casepurple}{RGB}{121,113,184}
\definecolor{casebackground}{RGB}{232,232,247}
\begin{document}

\title{Clinically grounded large language models for personalized diabetes management with continuous glucose monitoring}

\author[1,2,3]{\fnm{Shenjian} \sur{Gu}}
\equalcont{These authors contributed equally to this work.}

\author[1,2,3]{\fnm{Zhiwei} \sur{Cheng}}
\equalcont{These authors contributed equally to this work.}

\author[4]{\fnm{Yunjie} \sur{Cheng}}
\equalcont{These authors contributed equally to this work.}

\author[5]{\fnm{Sihui} \sur{Luo}}
\equalcont{These authors contributed equally to this work.}

\author[5]{\fnm{Xianming} \sur{Li}}

\author[5]{\fnm{Yanqin} \sur{Xu}}

\author[5]{\fnm{Xinyuan} \sur{Ye}}

\author[1]{\fnm{Zhe} \sur{Li}}

\author[1,2,3]{\fnm{Kai} \sur{Fan}}

\author[1,2,3]{\fnm{Rui} \sur{Yan}}

\author[6]{\fnm{Shaohua} \sur{Zhang}}

\author[5]{\fnm{Jianping} \sur{Weng}}

\author[7]{\fnm{Kezhi} \sur{Li}}

\author*[1,2,3]{\fnm{Kun} \sur{Zhang}}
\email{kkzhang@ustc.edu.cn}

\author*[1,2,3,8,9]{\fnm{Shaohua Kevin} \sur{Zhou}}
\email{skevinzhou@ustc.edu.cn}

\affil[1]{\orgdiv{School of Biomedical Engineering, Division of Life Sciences and Medicine},
\orgname{University of Science and Technology of China (USTC)},
\orgaddress{\city{Hefei}, \state{Anhui}, \postcode{230026}, \country{China}}}

\affil[2]{\orgdiv{Medical Imaging, Robotics, Analytic Computing \& Learning (MIRACLE) Lab},
\orgname{YRD-RIGHT, USTC Suzhou Institute for Advanced Research},
\orgaddress{\city{Suzhou}, \state{Jiangsu}, \postcode{215123}, \country{China}}}

\affil[3]{\orgname{Jiangsu Provincial Key Laboratory of Multimodal Digital Twin Technology},
\orgaddress{\city{Suzhou}, \state{Jiangsu}, \postcode{215123}, \country{China}}}

\affil[4]{\orgname{Shenqiu County People's Hospital},
\orgaddress{\city{Zhoukou}, \state{Henan}, \postcode{466300}, \country{China}}}

\affil[5]{\orgdiv{Department of Endocrinology and Metabolism, Centre for Leading Medicine and Advanced Technologies of IHM, The First Affiliated Hospital of USTC, Division of Life Sciences and Medicine},
\orgname{University of Science and Technology of China},
\orgaddress{\city{Hefei}, \state{Anhui}, \postcode{230001}, \country{China}}}

\affil[6]{\orgname{South China Hospital, Medical School, Shenzhen University},
\orgaddress{\city{Shenzhen}, \state{Guangdong}, \postcode{518116}, \country{China}}}

\affil[7]{\orgdiv{Institute of Health Informatics},
\orgname{University College London (UCL)},
\orgaddress{\city{London}, \postcode{NW1 2DA}, \country{United Kingdom}}}

\affil[8]{\orgname{Biomedical Basic Research Center (BBRC) of Jiangsu Province},
\orgaddress{\city{Suzhou}, \state{Jiangsu}, \postcode{215123}, \country{China}}}

\affil[9]{\orgname{State Key Laboratory of Precision and Intelligent Chemistry},
\orgaddress{\city{Hefei}, \state{Anhui}, \postcode{230026}, \country{China}}}

\abstract{
The expanding use of continuous glucose monitoring (CGM) creates a growing need to support clinically grounded, individualized diabetes management without proportionally increasing clinician workload. We establish GlucoReason-Bench with 15,866 \rev{concept-level entries grounded in clinician annotations} to evaluate clinical reasoning over glucose dynamics and patient-specific clinical information, revealing incomplete recognition of clinical findings, biased etiological attribution, and a preference for generic management advice among leading large language models. To address these limitations, we develop GlucoMind using Glycemic Sequential Concept Reasoning, which grounds individualized management recommendations in clinically meaningful findings and plausible contributing factors. GlucoMind improves the relevance and contextual specificity of management recommendations, outperforming the strongest guided frontier model, GPT-5.4, by 25.7 percentage points in report-level recommendation ranking (nDCG@5). 
\rev{The study draws on 1,718 patient-days from 304 individuals with type 1 or type 2 diabetes.} Improvements extend across independent type 1 and held-out type 2 diabetes cohorts, with favorable physician assessments of both daily and longitudinal management reports. In an offline physician–AI collaboration study, GlucoMind assistance reduces adjusted report preparation time by 76.4\% relative to independent physician writing, accompanied by favorable blinded assessments of the physician-finalized reports. Together, these findings highlight the potential of clinically grounded large language models to scale individualized diabetes management while reducing physician workload and preserving professional oversight.
}


\let\OriginalPrintAbstract\printabstract
\let\OriginalPrintKeywords\printkeywords

\renewcommand{\printabstract}{}
\renewcommand{\printkeywords}{}

\maketitle

\clearpage
\thispagestyle{empty}

\OriginalPrintAbstract
\OriginalPrintKeywords

\clearpage

\MainTextLayout
\section{Introduction}\label{sec1}
Diabetes affects an estimated 589 million adults aged 20–79 years worldwide, approximately 81\% of whom live in low- and middle-income countries~\cite{Genitsaridi2026IDF, IDFAtlas2025}. Delivering sustained, individualized diabetes management at this scale remains challenging, particularly where access to specialist care is limited. Continuous glucose monitoring (CGM) provides detailed information on glucose dynamics in daily life and has become an important component of diabetes management~\cite{Moor2023GMAI, Singhal2023ClinicalKnowledge, VanVeen2024ClinicalSummarization, Lutsker2026GluFormer, Danne2017CGMConsensus, Battelino2019TIR, ADA2026DiabetesTech, Beck2017DIAMOND, Lind2017GOLD}. Computational advances have further improved glucose forecasting and glycemic event detection~\cite{Liu2023MLGlucosePrediction, Shao2024Hypoglycemia, Sheng2024AIDiabetes, Fraser2025AIWearables}. However, moving from glucose monitoring, prediction, and interpretation toward clinically grounded, individualized management support remains an important clinical challenge.

Formulating such recommendations requires clinicians to integrate longitudinal glucose patterns with dietary records, treatment information, and patient-specific clinical context to identify relevant problems, assess plausible contributing factors, and prioritize appropriate interventions. \rev{Even within the same patient, daily variations in glucose patterns, dietary intake, and insulin administration can lead to different management needs.} This process demands substantial clinical expertise and time, creating a growing burden as CGM use expands. In a survey of 182 diabetes care providers in the United States, only 45.1\% reported sufficient time to obtain and interpret CGM data~\cite{Kompala2023CGMReview}, while a primary care implementation study identified additional barriers involving data interpretation, patient education, and clinical workflow integration~\cite{Tyagi2025CGMPrimaryCare}. The unmet need therefore extends beyond descriptive
interpretation of CGM data~\cite{Healey2025CGMAnalysis, Guo2026CGMCounseling} to the efficient formulation of evidence-grounded, patient-specific management recommendations. AI-assisted approaches offer a potential means of addressing this gap while preserving clinical judgment and professional oversight.

\begin{figure}[ht]
\centering
\includegraphics[
  width=1.0\textwidth,
  height=0.78\textheight,
  keepaspectratio
]{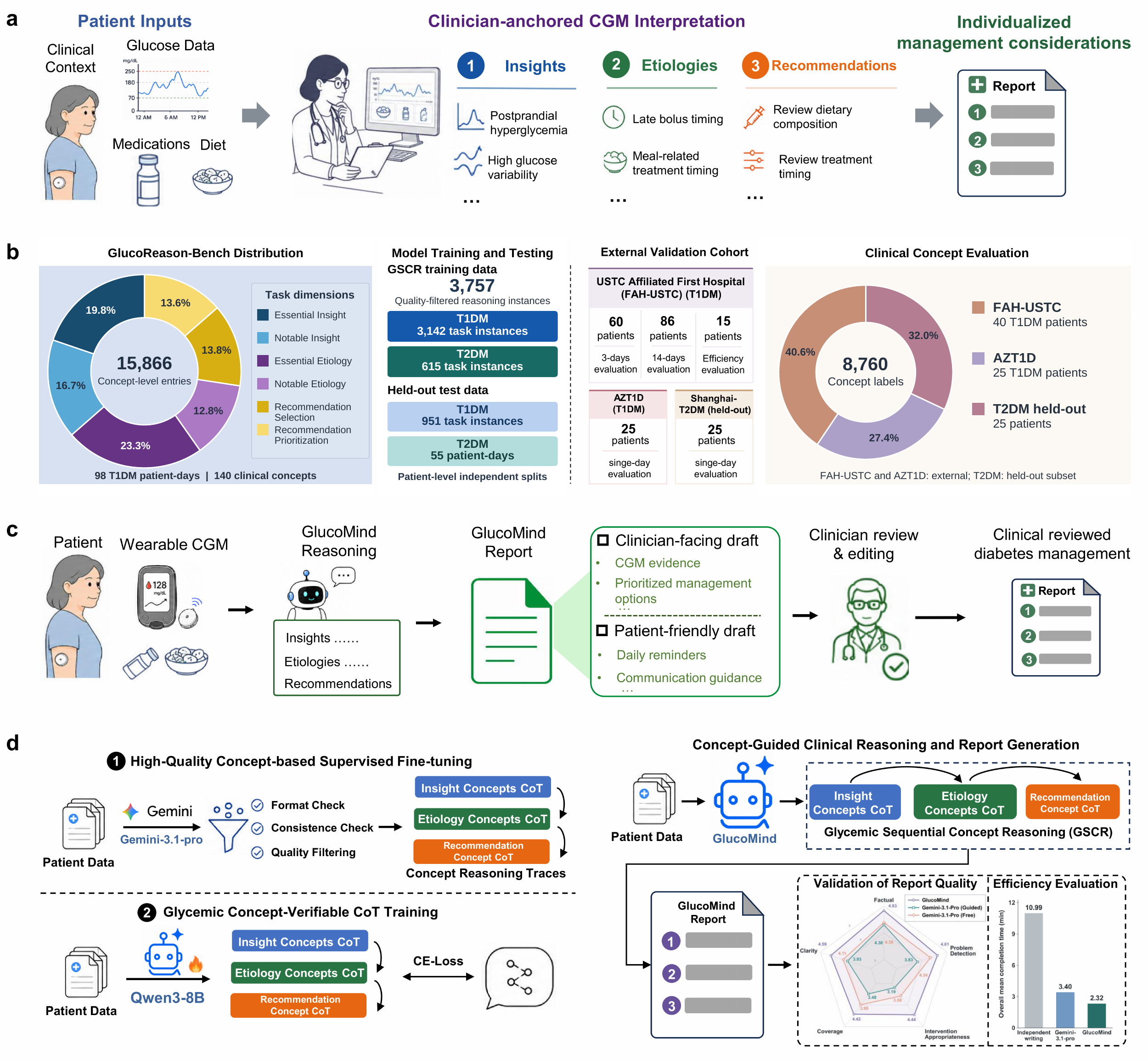} 
\caption{Overview of GlucoReason-Bench and GlucoMind
for individualized CGM management.
\rev{(a) Clinical motivation and task formulation integrating CGM data, dietary records, insulin treatment records, and baseline clinical information.
(b) GlucoReason-Bench composition, quality-filtered GSCR training data, patient-level held-out testing, and clinical evaluation cohorts. The 25 held-out T2DM patients undergoing clinical evaluation are a subset of the 55 T2DM test patients, not an independent external cohort.}
(c) GlucoMind-assisted generation of an integrated
individualized management report containing clinical
evidence, prioritized recommendations, and
patient-oriented guidance for clinician review.
(d) Development of GlucoMind-8B-Think using
Glycemic Sequential Concept Reasoning (GSCR),
progressing from Insight assessment to Etiology
assessment and Recommendation formulation,
\rev{together with its inference workflow, in which predicted recommendation concepts guide report composition by GPT-5.4.}}
\label{fig:fig0}
\end{figure}

Large language models (LLMs) offer opportunities to support individualized diabetes management by integrating CGM data with patient-specific clinical information~\cite{Moor2023GMAI, Singhal2023ClinicalKnowledge, Yang2022GatorTron, VanVeen2024ClinicalSummarization}. However, whether LLMs possess the clinical reasoning capabilities required for individualized diabetes management remains unclear. Generating clinically plausible reports does not necessarily ensure accurate recognition of glycemic abnormalities, assessment of contributing factors, or selection and prioritization of appropriate management recommendations~\cite{Hager2024LLMLimitations, Wu2025MedSBench, Asgari2025Hallucination}. To systematically evaluate these capabilities, we establish GlucoReason-Bench (Fig.~\ref{fig:fig0}a,b), comprising 4,706 evaluation instances and 15,866 \rev{concept-level entries} across six subsets, grounded in a clinician-curated vocabulary of 140 clinical concepts. Evaluation of leading LLMs reveals incomplete recognition of clinically important findings, biased etiological attribution, and a preference for generic advice over individualized recommendations. These limitations underscore a fundamental challenge in personalized diabetes management, where similar glycemic patterns may reflect different contributing factors and multiple coexisting clinical needs require careful integration of patient-specific evidence to determine appropriate management priorities.

To address these limitations, we develop GlucoMind, a framework that generates individualized management recommendations through clinically grounded reasoning over glucose dynamics and patient-specific clinical information (Fig.~\ref{fig:fig0}c,d). At its core, GlucoMind-8B-Think is trained using Glycemic Sequential Concept Reasoning (GSCR), which aligns quality-controlled reasoning supervision with clinician-annotated concepts and organizes clinical judgments in a sequential process from glycemic insight identification and etiological assessment to recommendation selection and prioritization. By explicitly supervising both the intermediate clinical judgments and their sequential organization, GSCR provides a structured and inspectable reasoning process linking patient-specific clinical evidence to individualized management recommendations. GlucoMind further integrates the resulting recommendations with supporting clinical findings and patient-oriented guidance into a single management report for clinician review. The framework is designed to assist, rather than replace, clinical judgment, with all reports requiring physician review before use.

We evaluate GlucoMind across clinical concept recognition, individualized recommendation generation, independent cohorts, and physician-assisted reporting. GlucoMind improves the identification of clinically relevant glycemic insights and etiologies, particularly the complete recovery of multiple coexisting findings. On the held-out GlucoReason-Bench test set, exact-match accuracy on Notable Etiology reaches 69.0\%, compared with 46.1\% for Gemini-3.1-Pro. These improvements extend to individualized management decisions, with ablation experiments showing that disrupting the clinically motivated GSCR sequence reduces recommendation-selection accuracy by 18.0 percentage points. At the report level, GlucoMind achieves 74.1\% nDCG@5, outperforming the strongest guided frontier LLM by 25.7 percentage points, with 84.3\% of extracted recommendations belonging to context-dependent categories. Improvements extend across independent T1DM cohorts and held-out T2DM data, accompanied by higher mean physician ratings of daily and longitudinal report quality. Importantly, in an offline physician--AI collaboration study, GlucoMind assistance is associated with a 76.4\% adjusted reduction in report preparation time relative to independent writing. In blinded assessments by an independent senior physician, GlucoMind-assisted, physician-finalized reports are rated
better than or comparable to each alternative in 12 of
15 cases per comparison. Together, these findings demonstrate the potential of clinically grounded LLM reasoning to improve individualized management recommendations while substantially reducing physicians' reporting workload, offering a pathway toward more accessible, physician-supervised diabetes management.

\section{Results}\label{sec2}

\subsection{GlucoReason-Bench enables fine-grained evaluation of clinical reasoning for individualized CGM management}
\label{sec:res_benchmark}

We establish GlucoReason-Bench to systematically assess the clinical reasoning capabilities underlying individualized diabetes management recommendations for people using CGM (Fig.~\ref{fig:fig0}a,b). Based on patient-day records from the publicly available ShanghaiT1DM dataset~\cite{zhao2023chinese}, the benchmark integrates glucose trajectories, dietary records, treatment information, and relevant clinical context. Its evaluation framework follows three interconnected clinical judgments: identifying meaningful glycemic patterns (Insights), assessing plausible contributing factors (Etiologies), and selecting appropriate management actions (Recommendations). The clinician-reviewed framework comprises 59 insight concepts, 59 etiology concepts, and 22 recommendation categories, with case-specific clinical annotations serving as reference labels (Section~\ref{sec:benchmark_construction}; Supplementary Sections~\ref{sec:supp_02}--\ref{sec:supp_03} and Supplementary Tables~\ref{tab:supp_concept_family_mapping}--\ref{tab:supp_recommendation_groups}).

GlucoReason-Bench comprises 4,706 task instances constructed from 98 patient-days across 12 individuals, including 1,862 insight, 2,529 etiology, and 315 recommendation instances, with 15,866 \rev{concept-level entries} across six complementary subsets (Fig.~\ref{fig:fig0}b; Supplementary Section~\ref{sec:supp_01} and Supplementary Tables~\ref{tab:supp_study_cohorts} and~\ref{tab:supp_t1dm_six_subsets}). Within the Insight and Etiology dimensions, Essential and Notable subsets distinguish relatively frequent and less frequently observed concepts, respectively. Both subsets encompass clinically important concepts, regardless of their frequency. Evaluating them separately reduces the influence of frequent concepts on performance assessment and provides a more fine-grained evaluation of clinical reasoning capabilities. The Recommendation dimension examines how models formulate patient-specific evidence into management decisions at two complementary levels. Recommendation Selection assesses whether models can distinguish a clinically relevant intervention from plausible alternatives that differ in their applicability to a given patient. Recommendation Prioritization evaluates whether models can identify multiple clinically relevant recommendation concepts from the full candidate set, reflecting the clinical need to address multiple concurrent management concerns rather than a single intervention.

By assessing individual concept predictions, complete case-level concept recovery, and context-sensitive management recommendations, GlucoReason-Bench provides a clinically grounded framework for systematically characterizing the capabilities and limitations of LLMs in individualized CGM management. Its structured evaluation enables diagnostic analysis of model performance across interconnected clinical reasoning stages, providing an empirical basis for understanding model behavior and guiding targeted improvements.

\begin{figure}[tp]
\centering
\includegraphics[
  width=1.0\textwidth,
  height=0.78\textheight,
  keepaspectratio
]{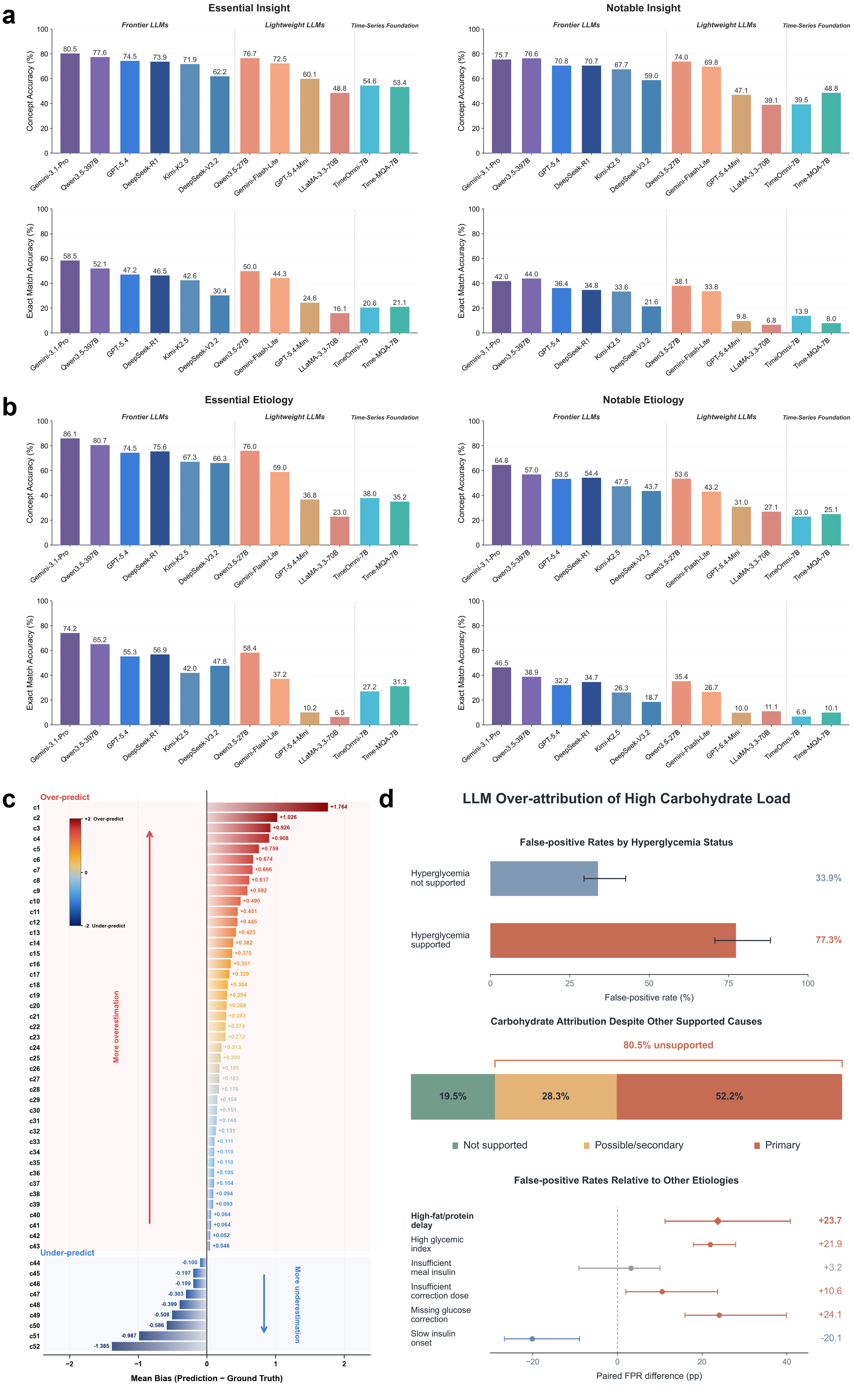}
\caption{Evaluation of LLMs on clinician-annotated glycemic
insights and etiological concepts across the full
GlucoReason-Bench dataset.
(a) Model performance on Essential Insight and Notable Insight, evaluated by concept accuracy and exact-match accuracy.
(b) Model performance on Essential Etiology and Notable Etiology using the same metrics. Concept accuracy measures correctness across individual concept labels, whereas exact-match accuracy requires all evaluated concept labels within a sample to be correct.
(c) Mean prediction bias across clinical concepts, calculated as model-predicted scores minus clinician-annotated scores. Positive and negative values indicate overestimation and underestimation, respectively.
(d) Statistical analysis of high-carbohydrate-load attribution bias,
including false-positive rates stratified by hyperglycemia status,
unsupported attribution in the presence of other clinician-supported
etiologies, and paired false-positive-rate differences relative to
other etiological concepts.
}
\label{fig:evaluation_cgm_llms}
\end{figure}

\subsection{LLMs incompletely recover clinical concepts and exhibit biased etiological attribution}
\label{subsec2}
We evaluate ten LLMs and two time-series foundation models on the full GlucoReason-Bench dataset (Supplementary Sections~\ref{sec:supp_04}--\ref{sec:supp_06} and Supplementary Tables~\ref{tab:supp_model_list}--\ref{tab:supp_exact_match_group_size}). Across the Insight and Etiology tasks, LLMs show a consistent gap between individual concept accuracy and exact-match accuracy, which requires predictions for all concepts in a given clinical concept group to match clinician annotations (Fig.~\ref{fig:evaluation_cgm_llms}a,b). Gemini-3.1-Pro~\cite{Gemini-3.1-Pro} achieves concept accuracies of 80.5\% and 86.1\% on Essential Insight and Essential Etiology, respectively, but corresponding exact-match accuracies of only 58.5\% and 74.2\%. On Notable Insight and Notable Etiology, the highest exact-match accuracies across models reach only 44.0\% and 46.5\%, respectively. Time-series foundation models, including TimeOmni-7B~\cite{TimeOmni-7B} and Time-MQA-7B~\cite{Time-MQA-7B}, generally underperform frontier LLMs. These results indicate that accurate individual concept
judgments do not necessarily ensure complete recovery of the evaluated clinical concept groups, highlighting limitations in the joint assessment of related glycemic
findings and potential contributing factors.

Beyond incomplete concept recovery, models exhibit systematic overestimation and underestimation of individual clinical concepts, with mean prediction biases across the 12 baseline models ranging from $-1.385$ to $+1.764$ relative to clinician-annotated scores (Fig.~\ref{fig:evaluation_cgm_llms}c). A particularly pronounced pattern is the over-attribution of postprandial hyperglycemia to high carbohydrate load (Fig.~\ref{fig:evaluation_cgm_llms}d). When clinician annotations do not support high carbohydrate load as an etiology, its false-positive rate increases from 33.9\% in meals without severe postprandial hyperglycemia to 77.3\% in meals with this finding. Even when at least one non-dietary contributing factor is supported in the latter group, 80.5\% of model predictions attribute hyperglycemia to high carbohydrate load without corresponding annotation support, with 52.2\% identifying it as a primary contributing factor. Within-meal paired comparisons further show higher false-positive rates for high carbohydrate load than for several alternative etiological concepts.

Together, these findings reveal two complementary limitations of current models: incomplete recovery of clinically relevant concept profiles and outcome-associated attribution bias. The latter suggests a tendency to favor intuitive explanations associated with observed glycemic abnormalities without sufficient grounding in patient-specific evidence. Both limitations are consequential for individualized management, in which similar glycemic patterns may arise from different contributing factors and require different management actions.

\begin{figure}[tp]
\centering
\includegraphics[
  width=1.0\textwidth,
  height=0.78\textheight,
  keepaspectratio
]{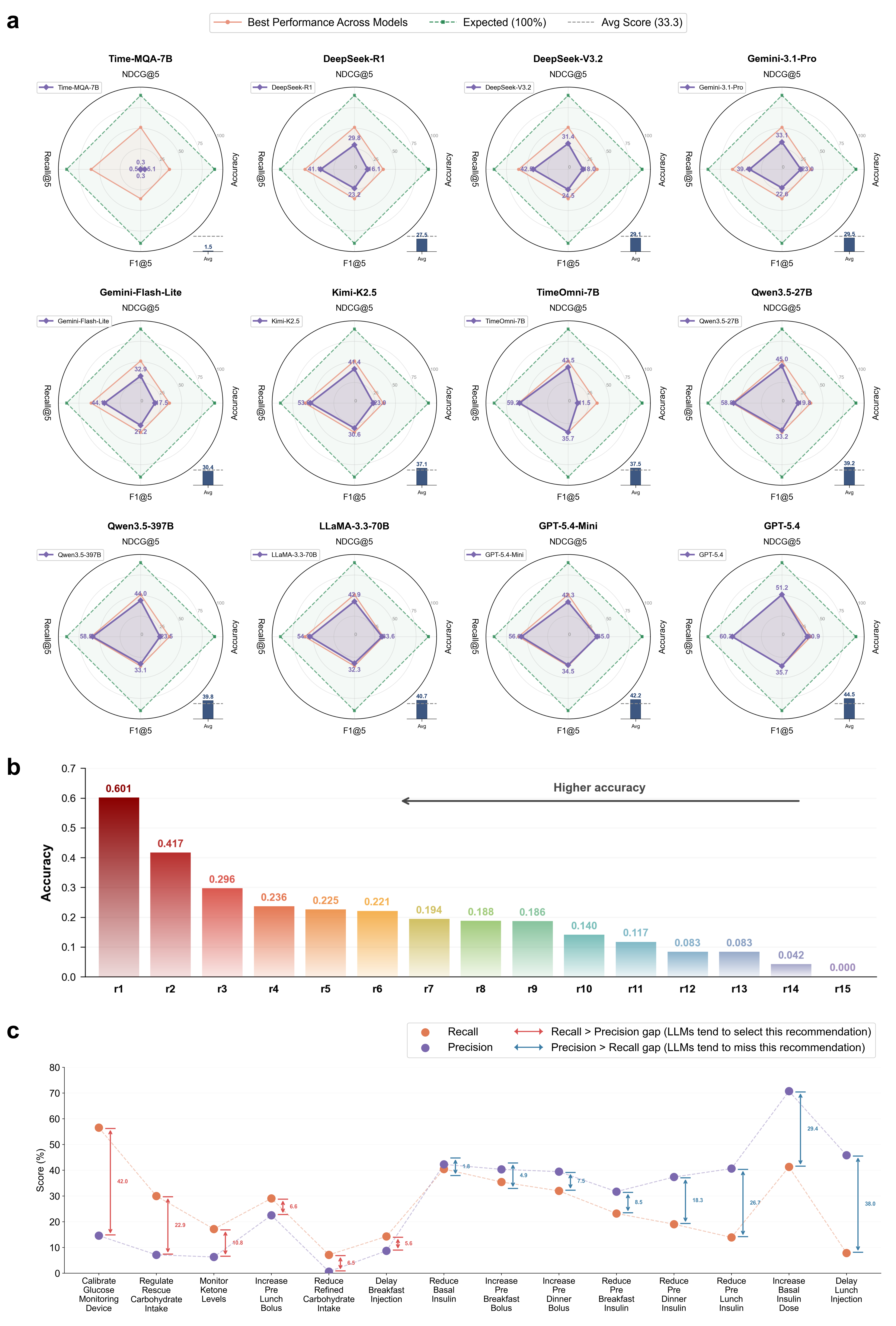}
\caption{Evaluation of LLMs on individualized CGM management
recommendation tasks across the full GlucoReason-Bench dataset.
(a) Recommendation Selection accuracy and Recommendation Prioritization nDCG@5, Recall@5, and F1@5; the mean score is their unweighted average.
(b) Accuracy across individual recommendation concepts, showing variation in model performance across management actions. Eight of the 22 concepts have zero accuracy, of which seven are omitted from this panel for clarity.
(c) Concept-specific precision and recall illustrating
uneven prediction patterns across management
recommendations.
}
\label{fig:fig2}
\end{figure}

\subsection{LLMs favor broadly applicable recommendations over individualized management advice}
\label{subsec_recommendation_bias}
We next evaluate whether LLMs can formulate relevant management recommendations based on patient-specific evidence through Recommendation Selection and Recommendation Prioritization (Fig.~\ref{fig:fig2}a; Supplementary Sections~\ref{sec:supp_03}, \ref{sec:supp_05}--\ref{sec:supp_06} and Supplementary Tables~\ref{tab:supp_recommendation_groups}--\ref{tab:supp_recommendation_statistics} and \ref{tab:supp_evaluation_tasks_metrics}). GPT-5.4 achieves the highest mean score of only 44.5\% across four equally weighted metrics: Selection accuracy and Prioritization nDCG@5, Recall@5, and F1@5. Its nDCG@5 reaches 51.2\%. Time-series foundation models provide no consistent advantage, with TimeOmni-7B and Time-MQA-7B achieving mean scores of 37.5\% and 1.5\%, respectively. These results reveal substantial limitations in both identifying relevant individual interventions and recovering multiple clinically relevant recommendations for a given patient.

Recommendation Selection accuracy varies markedly across clinical concepts (Fig.~\ref{fig:fig2}b). Averaged across the 12 baseline models, accuracy reaches 60.1\% for glucose monitoring device calibration, but decreases to 41.7\% for reducing basal insulin and 29.6\% for increasing basal insulin dose. Most recommendation concepts achieve accuracies below 25\%, with eight categories showing zero accuracy (seven omitted from the figure for clarity). These results indicate that successful predictions are concentrated in a limited subset of management actions, leaving many clinically relevant interventions rarely or never correctly identified in the evaluated samples.

Concept-specific precision and recall, averaged across
the 12 baseline models, further characterize this uneven
recommendation performance (Fig.~\ref{fig:fig2}c).
Glucose monitoring device calibration and regulation of
rescue carbohydrate intake exhibit substantially higher
recall than precision, indicating frequent selection
without corresponding clinician annotation support.
In contrast, interventions such as meal-specific insulin
adjustments and injection timing generally exhibit higher
precision but lower recall, indicating that models
frequently overlook these actions when clinically relevant.
At the category level, broadly applicable recommendations
account for 42.7\% of model predictions but only 9.2\%
of clinician-annotated reference recommendations.
Their false-positive rate is also higher than that of
context-dependent recommendations (29.2\% versus 13.0\%;
Supplementary Section~\ref{sec:supp_06}).
Together, these findings reveal a tendency toward
overprediction of broadly applicable management advice
and insufficient recovery of clinically relevant
context-dependent recommendations, highlighting a key
limitation of current LLMs in individualized diabetes
management.

\begin{figure}[tp]
\centering
\includegraphics[
  width=1.0\textwidth,
  height=0.78\textheight,
  keepaspectratio
]{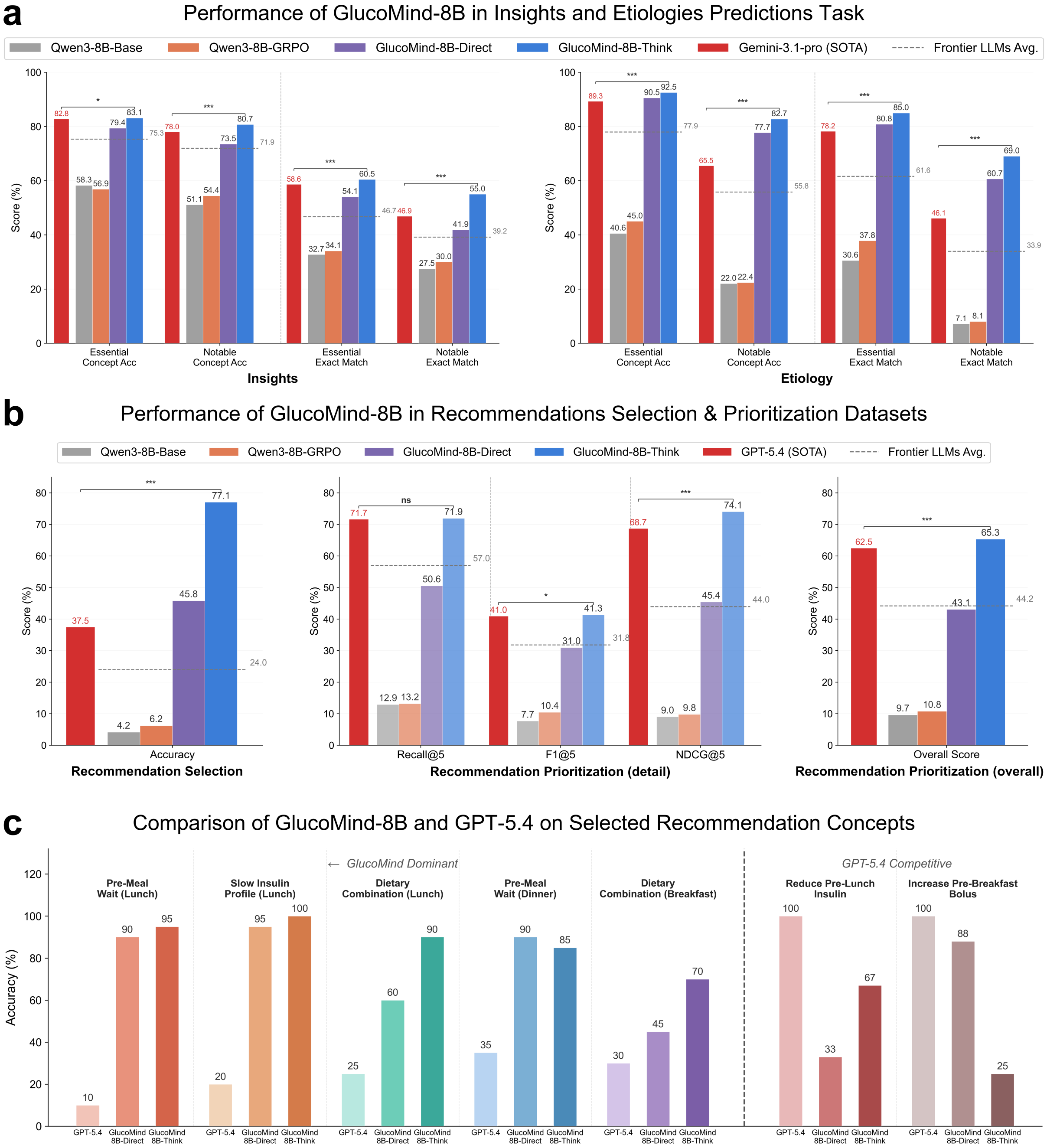}
\caption{Comparative evaluation of GlucoMind and
baseline models on the held-out GlucoReason-Bench
test partition.
(a) Concept and exact-match accuracies for Essential and Notable Insight/Etiology.
(b) Recommendation Selection accuracy and Recommendation Prioritization nDCG@5, Recall@5, F1@5, and weighted overall score.
(c) Prediction accuracy across selected clinical concepts for
GlucoMind-8B-Think, GlucoMind-8B-Direct, and GPT-5.4.
}
\label{fig:fig3}
\end{figure}

\subsection{GlucoMind improves clinical concept recovery and recommendation prioritization}
\label{subsec3}
To address the limitations in clinical concept recovery and individualized recommendation selection identified above, we develop GlucoMind, centered on GlucoMind-8B-Think, an 8B-parameter model trained using Glycemic Sequential Concept Reasoning (GSCR) supervision (Fig.~\ref{fig:fig0}d). GSCR organizes clinical reasoning into a sequence of glycemic insight identification, etiological assessment, and recommendation selection and prioritization. Rather than relying solely on direct prediction of final labels, GSCR explicitly supervises the intermediate clinical judgments connecting patient-specific evidence with management decisions. Guided by physician-annotated clinical concepts, we construct structured reasoning examples using Gemini-3.1-Pro and retain 3,757 examples after quality filtering, including 3,142 from ShanghaiT1DM and 615 from ShanghaiT2DM, to fine-tune Qwen3-8B (Supplementary Sections~\ref{sec:supp_07}--\ref{sec:supp_08} and Supplementary Tables~\ref{tab:supp_finetuning_hyperparameters}--\ref{tab:supp_gscr_training_data}). All models in this comparison are evaluated on the same held-out patient-level test partition, comprising 951 task instances from 20 patient-days across three patients.

GlucoMind consistently improves the identification of glycemic insights and plausible etiological factors, with notable gains in complete recovery of evaluated clinical concepts (Fig.~\ref{fig:fig3}a). On Essential Insight and Notable Insight, GlucoMind achieves concept accuracies of 83.1\% and 80.7\%, respectively, with corresponding exact-match accuracies of 60.5\% and 55.0\%. Improvements are more pronounced for etiological concepts: GlucoMind achieves 92.5\% concept accuracy and 85.0\% exact-match accuracy on Essential Etiology, and 82.7\% and 69.0\%, respectively, on Notable Etiology. These results exceed the best evaluated frontier-LLM performance across the reported metrics. The improvements in exact-match accuracy, particularly on the Notable subsets, indicate that GlucoMind more reliably recovers multiple clinical concepts together, including less frequently observed but clinically relevant concepts that general-purpose LLMs often miss.

These improvements extend to individualized management recommendation selection and prioritization (Fig.~\ref{fig:fig3}b). On Recommendation Selection, GlucoMind achieves 77.1\% accuracy, compared with 37.5\% for the strongest evaluated frontier LLM. On Recommendation Prioritization, GlucoMind achieves 74.1\% nDCG@5, exceeding the best frontier-LLM result of 68.7\%. These results demonstrate an improved ability to distinguish among plausible interventions and identify multiple clinically relevant recommendations for an individual patient.

Ablation analysis further investigates the contributions of structured clinical reasoning supervision beyond task-specific fine-tuning (Supplementary Sections~\ref{sec:supp_08}--\ref{sec:supp_09} and Supplementary Table~\ref{tab:ablation_cot}). GlucoMind-8B-Direct, independently fine-tuned with direct-answer supervision, achieves 45.8\% accuracy on Recommendation Selection and 45.4\% nDCG@5 on Recommendation Prioritization, compared with 77.1\% and 74.1\% for GlucoMind-8B-Think, respectively. Importantly, the benefits of GSCR extend beyond the inclusion of intermediate reasoning content. Randomly shuffling the order of the complete Insight CoT, Etiology CoT, and Recommendation CoT components during training, while preserving their content and internal reasoning steps, reduces Selection accuracy and Prioritization nDCG@5 by 18.0 and 16.3 percentage points, respectively, to 59.1\% and 57.8\%. Removing Insight or Etiology supervision reduces Selection accuracy by 5.7 and 6.2 percentage points, respectively, with corresponding decreases of 5.2 and 4.9 percentage points in Prioritization nDCG@5. Omitting reasoning-trace quality filtering reduces the two metrics by 6.8 and 7.4 percentage points, respectively. Together, these results highlight the contributions of clinically meaningful intermediate concepts, their reasoning sequence, and supervision quality to individualized recommendation performance.

Concept-specific analysis further reveals improvements in clinical concepts requiring detailed patient-specific assessment (Fig.~\ref{fig:fig3}c). Compared with GPT-5.4, GlucoMind achieves higher accuracy on most displayed concepts involving dietary composition, pre-meal waiting time, and long-acting insulin-related factors. For example, accuracy on Dietary Combination (Lunch) increases from 25\% to 90\%. These improvements address the limitations identified by GlucoReason-Bench in assessing clinical concepts that depend on individual dietary and treatment information. Collectively, these findings demonstrate the effectiveness of GSCR in improving clinical concept recovery and identifying patient-specific management priorities, providing a stronger reasoning foundation for individualized CGM recommendation generation.

\begin{figure}[tp]
\centering
\includegraphics[
  width=1.0\textwidth,
  height=0.78\textheight,
  keepaspectratio
]{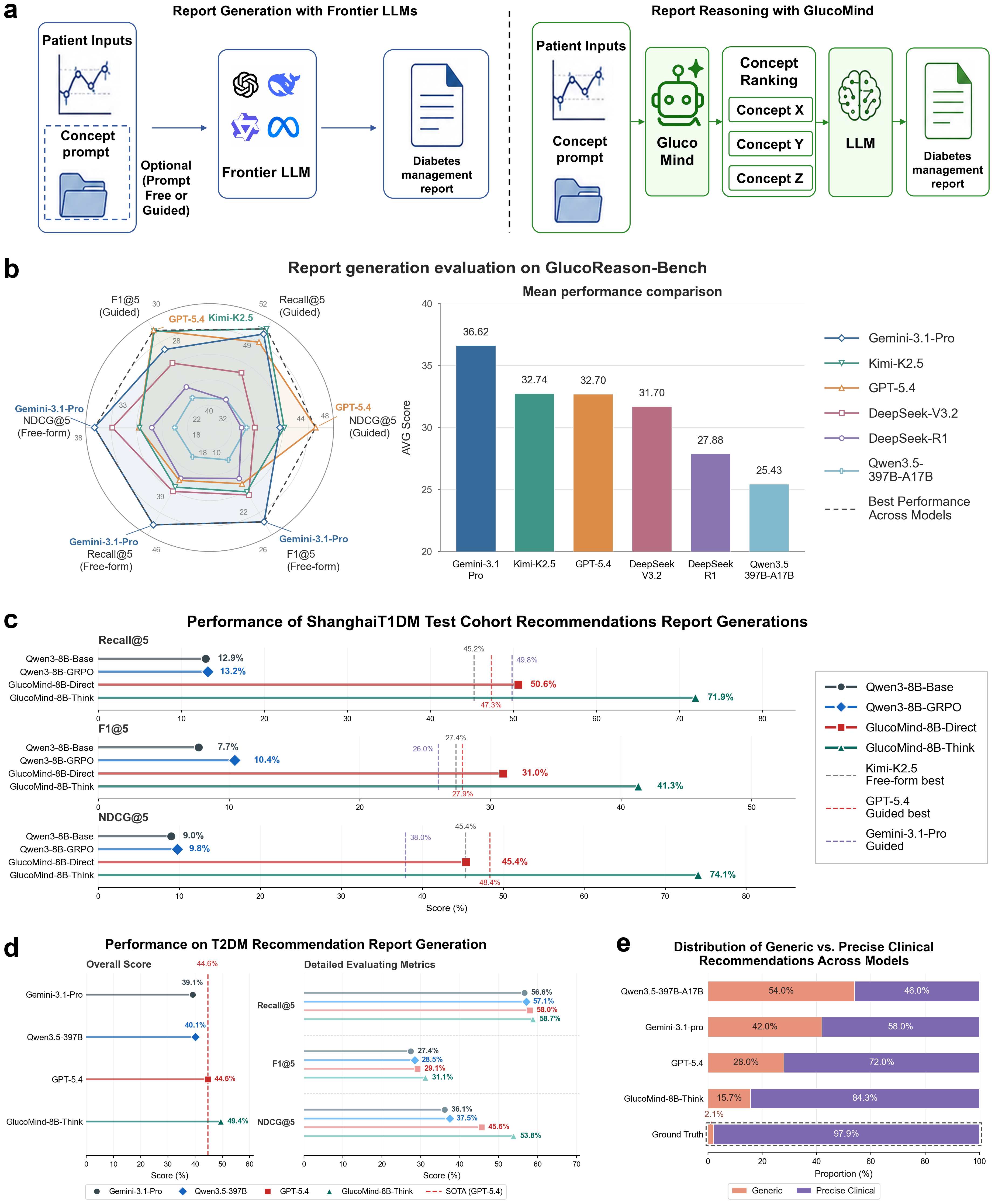}
\caption{Evaluation of recommendation report generation.
(a) Report-generation workflows for frontier LLMs
and GlucoMind.
(b) Frontier-LLM performance on T1DM report generation
under free-form and concept-guided settings.
(c) Comparative performance on T1DM report generation.
Dashed lines indicate the best frontier-LLM performance
under free-form and guided settings.
(d) Performance on the held-out ShanghaiT2DM
report-generation test set.
(e) Proportions of broadly applicable and
context-dependent recommendation concepts in generated
reports and clinician-annotated references.
}
\label{fig:fig4}
\end{figure}

\subsection{GlucoMind improves recommendation relevance and contextual specificity in CGM management reports}
\label{subsec4}
We evaluate whether LLMs can integrate glucose dynamics and patient-specific clinical information to generate individualized diabetes management reports (Fig.~\ref{fig:fig4}a). Frontier LLMs generate reports under two settings: free-form generation using structured patient profiles without recommendation concept prompts, and guided generation with an additional prompt containing the same 22 predefined recommendation concepts used by GlucoMind. Recommendations extracted from the generated reports are compared with clinician annotations using nDCG@5, Recall@5, and F1@5 (Supplementary Sections~\ref{sec:supp_10}--\ref{sec:supp_11}). These metrics assess the recovery and top-ranked placement of clinician-annotated relevant recommendations rather than agreement with a clinician-defined urgency order. Frontier LLMs exhibit limited performance even when provided with the recommendation vocabulary (Fig.~\ref{fig:fig4}b). Gemini-3.1-Pro achieves the highest mean report-generation score of 36.6\%, followed by Kimi-K2.5 and GPT-5.4, both at approximately 32.7\%, while Qwen3.5-397B-A17B achieves only 25.4\%. GPT-5.4 achieves the highest guided nDCG@5 of 48.4\%, whereas free-form results range from 20.5\% to 36.3\%. These findings indicate that access to predefined recommendation concepts alone is insufficient to identify management actions relevant to individual patients.

In contrast, GlucoMind evaluates and ranks candidate recommendation concepts based on patient-specific evidence before using GPT-5.4 to compose reports guided by the predicted concepts (Fig.~\ref{fig:fig4}a). Under a shared report composition model and prompt, GlucoMind-8B-Think outperforms its untuned, GRPO-trained, and direct-answer fine-tuned counterparts, supporting the contribution of structured recommendation reasoning to report-level performance (Fig.~\ref{fig:fig4}c). Recommendations extracted from GlucoMind-generated reports achieve 74.1\% nDCG@5, 71.9\% Recall@5, and 41.3\% F1@5 on the held-out T1DM evaluation. The complete GlucoMind reasoning-to-report workflow exceeds guided GPT-5.4 by 25.7 percentage points in nDCG@5 on the same cases. Improvements extend to the held-out ShanghaiT2DM test set, where GlucoMind achieves the highest overall score of 49.4\% and an nDCG@5 of 53.8\%, exceeding GPT-5.4 by 4.8 and 8.2 percentage points, respectively (Fig.~\ref{fig:fig4}d).

GlucoMind also generates reports with a higher proportion
of context-dependent recommendations (Fig.~\ref{fig:fig4}e).
Broadly applicable recommendations account for 54.0\%,
42.0\%, and 28.0\% of the extracted recommendation concepts
for Qwen3.5-397B-A17B, Gemini-3.1-Pro, and GPT-5.4,
respectively. In contrast, context-dependent recommendations
constitute 84.3\% of those extracted from GlucoMind-generated
reports, closer to the clinician-annotated reference
proportion of 97.9\%.

To further assess the relevance of context-dependent
recommendations, we examine their agreement with
clinician-annotated references in an exploratory
evaluation of 20 cases. GlucoMind achieves the highest
precision, recall, and F1 among the four evaluated
methods, with an F1 score of 60.7\% compared with
55.5\% for GPT-5.4 (Supplementary Table~\ref{tab:supp_contextual_relevance}).
Together, these findings suggest that GlucoMind
not only generates a higher proportion of
context-dependent recommendations but also more
effectively recovers clinician-annotated relevant
recommendations within this category.

GlucoMind explicitly connects recommendation concepts with glycemic insights, plausible contributing factors, and patient context, making intermediate clinical judgments available for physician review (Supplementary Fig.~\ref{fig:supp_interpretability_longitudinal}a). This is particularly relevant for medication- or insulin-related recommendations requiring professional judgment. In a representative case characterized by low time in range, post-breakfast hyperglycemia, and evidence suggesting insufficient basal insulin without observed hypoglycemia, GlucoMind recovers the major clinician-annotated relevant recommendations and links them to the underlying glycemic findings (Supplementary Fig.~\ref{fig:supp_interpretability_longitudinal}b). By comparison, Qwen3.5-397B-A17B and GPT-5.4 generate partially relevant but less complete recommendations. This example illustrates how explicit intermediate concepts can support physician examination of individualized recommendations and their clinical rationale. Additional examples are provided in Supplementary Section~\ref{sec:supp_12}.

\begin{figure}[tp]
\centering
\includegraphics[
  width=1.0\textwidth,
  height=0.78\textheight,
  keepaspectratio
]{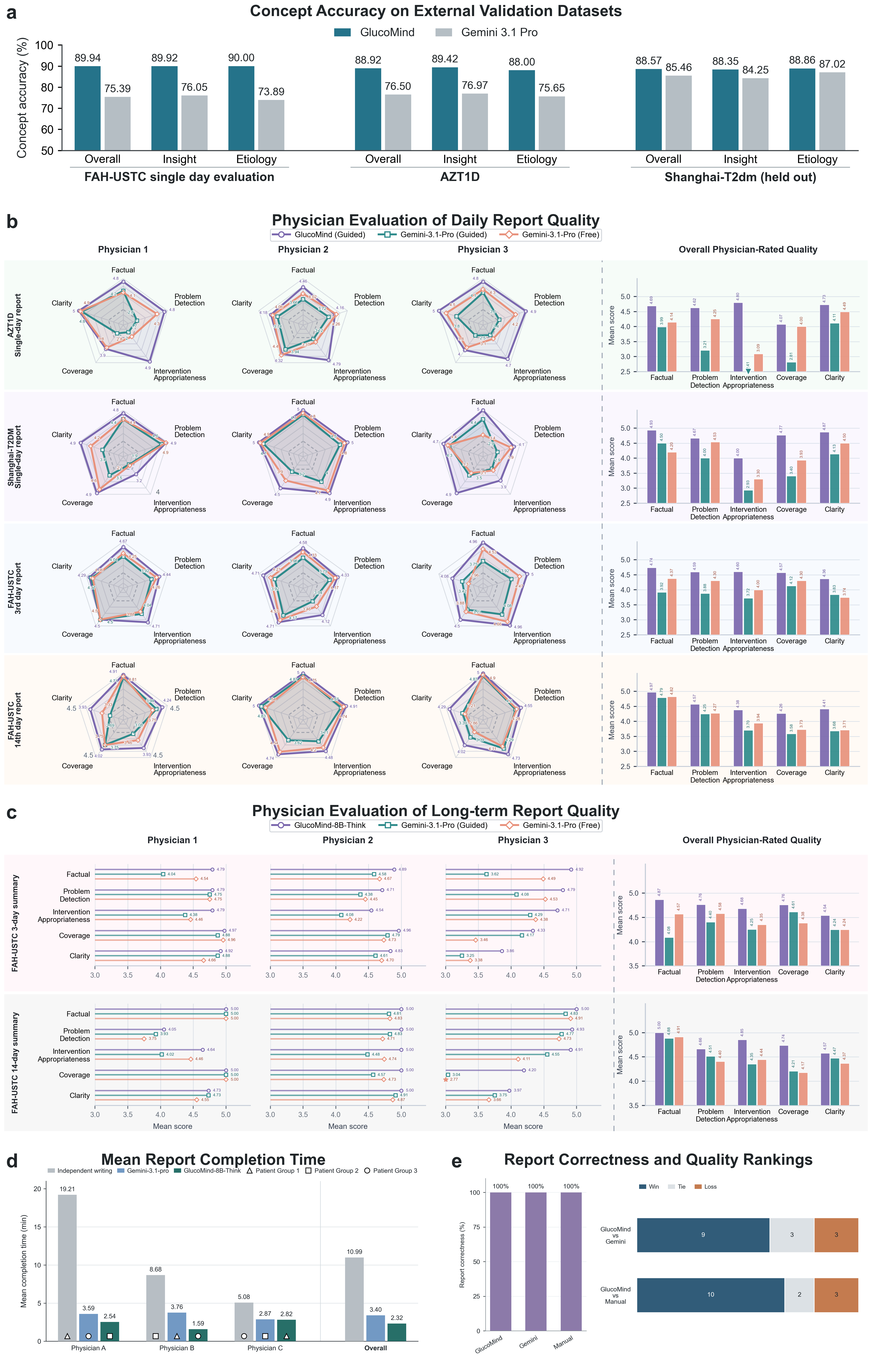}
\caption{Cross-cohort evaluation, physician-rated report quality, and physician–AI collaboration.
(a) Concept prediction accuracy in FAH-USTC (40 patients),
AZT1D (25 patients) and held-out ShanghaiT2DM (25 patients).
(b) Physician ratings of daily reports for the same AZT1D
and ShanghaiT2DM patients and for day-3 and day-14 reports from the
respective FAH-USTC cohorts (60 and 86 patients).
(c) Physician ratings of 3-day and 14-day FAH-USTC summaries
generated from daily reports using a shared GPT-5.5 summarizer
(60 and 86 patients, respectively).
(d) Mean report preparation times by physician and overall
in a counterbalanced study with three physicians and 15 cases per
condition. Times include model generation in both AI-assisted conditions.
(e) Blinded quality assessments of physician-finalized reports,
including case-matched win, tie, and loss counts across preparation conditions.
An independent senior physician blinded to preparation condition
assessed the finalized reports.
}
\label{fig:fig6}
\end{figure}

\subsection{GlucoMind improves clinical concept prediction across cohorts and achieves favorable physician-rated report quality}
\label{sec:res_external_evaluation}

To assess the applicability of GlucoMind beyond the original benchmark, we evaluate clinical concept prediction across independent T1DM cohorts and held-out T2DM data, together with physician assessments of daily and longitudinal management reports (Fig.~\ref{fig:fig6}).

GlucoMind consistently outperforms Gemini-3.1-Pro in clinical concept prediction across all three evaluated cohorts (Fig.~\ref{fig:fig6}a). In the independent FAH-USTC T1DM cohort (40 patients), GlucoMind achieves an overall concept accuracy of 89.94\%, exceeding Gemini-3.1-Pro by 14.55 percentage points. In the independent AZT1D cohort (25 patients), accuracy reaches 88.92\%, a gain of 12.42 percentage points. This advantage extends to the held-out ShanghaiT2DM cohort (25 patients), where GlucoMind achieves 88.57\% accuracy, exceeding Gemini-3.1-Pro by 3.11 percentage points. Although ShanghaiT2DM contributes separate recommendation-training samples, the evaluated patients are excluded from model training. These results indicate that the improvements in clinical concept prediction extend beyond the original T1DM benchmark.

Accurate clinical concept prediction does not necessarily ensure that the resulting management reports are clinically informative, appropriate, or sufficiently comprehensive. We therefore engage three physicians to independently assess daily reports from AZT1D (25 patients), ShanghaiT2DM (25 patients), and the 3-day and 14-day FAH-USTC cohorts (60 and 86 patients, respectively) across five clinically relevant dimensions: factuality, problem detection, intervention appropriateness, coverage, and clarity (Fig.~\ref{fig:fig6}b; Supplementary Section~\ref{sec:supp_13} and Supplementary Table~\ref{tab:physician_evaluation_criteria}). GlucoMind-generated reports receive the highest mean ratings across all five dimensions in each evaluated cohort, with particularly favorable results for problem detection and intervention appropriateness. These descriptive findings provide complementary evidence that improvements in structured clinical reasoning are also reflected in physician-rated report quality.

As diabetes management often requires interpreting glucose patterns over multiple days, we further evaluate whether the advantages of GlucoMind-generated daily reports extend to longitudinal summaries (Fig.~\ref{fig:fig6}c; Supplementary Fig.~\ref{fig:supp_interpretability_longitudinal}c). Daily reports from each method are synthesized into 3-day and 14-day management summaries using the same GPT-5.5 summarization procedure. Across both monitoring durations, summaries derived from GlucoMind reports receive higher mean physician ratings across all five dimensions. These findings suggest that the favorable quality of GlucoMind-generated reports extends to longitudinal management summaries integrating clinical information over longer monitoring periods.

To characterize the consistency of comparative report
assessment across physicians, we further examine
relative preferences between report-generation methods.
Among comparisons in which both physicians express
non-tied preferences, agreement reaches 75.6\% for
factuality, 73.9\% for problem detection, and 75.1\%
for intervention appropriateness. These findings
provide complementary evidence of directional
consistency in physicians' comparative assessments
across key clinical dimensions (Supplementary Section~\ref{sec:supp_relative_preference_agreement} and Supplementary Table~\ref{tab:supp_relative_preference_agreement}).

\subsection{GlucoMind improves physician reporting efficiency with positive final-report quality assessments}
\label{sec:res_physician_collaboration}

To assess whether AI assistance improves physician reporting efficiency while supporting final-report quality, we conduct an offline physician--AI collaboration study involving three physicians and 15 patient cases under three counterbalanced conditions: independent report writing, Gemini-3.1-Pro assistance, and GlucoMind assistance (Fig.~\ref{fig:fig6}d,e). Each case is assessed under all three conditions by different physicians, enabling case-matched comparisons while accounting for physician and case effects (Supplementary Section~\ref{sec:supp_13}).

Mean report preparation time decreases from 10.99 minutes with independent writing to 3.40 minutes with Gemini assistance and 2.32 minutes with GlucoMind assistance, including model generation time in both AI-assisted conditions (Fig.~\ref{fig:fig6}d). After adjustment for physician and case effects, GlucoMind assistance is associated with a 76.4\% reduction in preparation time relative to independent writing (adjusted time ratio, 0.236; 95\% CI, 0.162--0.344; Holm-adjusted $P=2.94\times10^{-6}$), compared with a 66.8\% reduction with Gemini assistance (adjusted time ratio, 0.332; 95\% CI, 0.209--0.528; Holm-adjusted $P=0.000322$). GlucoMind achieves the shortest observed preparation time, corresponding to an additional estimated reduction of 29.0\% relative to Gemini, although this difference is not statistically significant (adjusted time ratio, 0.711; 95\% CI, 0.385--1.310; Holm-adjusted $P=0.251$).

These efficiency gains are accompanied by favorable assessments of physician-finalized reports by an independent senior physician blinded to the preparation condition (Fig.~\ref{fig:fig6}e; Supplementary Section~\ref{sec:supp_13}). In case-matched comparisons, GlucoMind-assisted reports receive 10 wins, two ties, and three losses relative to independently written reports, and nine wins, three ties, and three losses relative to Gemini-assisted reports. Thus, GlucoMind-assisted reports are rated better than or comparable to each alternative in 12 of 15 cases (80.0\%). Although these exploratory assessments by a single evaluator do not establish formal noninferiority, the findings support the potential of GlucoMind to reduce physician reporting workload while supporting the quality of individualized CGM management reports within a physician-led workflow.

\section{Discussion}
The growing use of continuous glucose monitoring (CGM) creates a need for individualized diabetes management support without a proportional increase in physician workload. \rev{Recent studies have explored LLM-based diabetes management support, including integrated image--language systems for primary diabetes care~\cite{Li2024DeepDRLLM}, CGM-based interpretation and patient counseling~\cite{Healey2025LLMCGM, Healey2025CGMAnalysis, Guo2026CGMCounseling}, and EHR-based support for individualized outpatient diabetes treatment~\cite{He2026DiabetesEHR}.} Complementing these efforts, our study advances CGM interpretation toward clinically grounded personalized management support by systematically investigating and improving the clinical reasoning capabilities required for individualized management recommendations. GlucoReason-Bench identifies limitations in these capabilities among leading LLMs, while GlucoMind improves them through clinician-anchored sequential concept supervision. Physician assessments and a physician--AI collaboration study further examine the clinical quality and practical value of the resulting management reports within a physician-led workflow.

Our findings highlight that the challenge of individualized CGM management extends beyond generating clinically plausible advice to recovering relevant clinical concepts, assessing plausible contributing factors, and identifying appropriate management priorities. This distinction is important because similar glucose patterns may arise from different dietary, treatment, and behavioral circumstances, while multiple management needs may coexist. Incomplete concept recovery, biased etiological attribution, and a preference for broadly applicable recommendations may therefore compromise the relevance of otherwise plausible reports. The improvements achieved through GSCR, together with
the stage-shuffling and concept-removal ablations,
suggest that both the clinical concepts involved and
their sequential organization contribute to effective
individualized management reasoning. Notably, disrupting
the clinically motivated reasoning sequence while
preserving its constituent reasoning content reduces
both recommendation-selection accuracy and ranking
performance, supporting the value of sequential
reasoning from glycemic insights and etiological
assessment to individualized management recommendations.

Beyond improvements in clinical reasoning, an equally important question is whether AI assistance can improve the quality and efficiency of individualized management support within physician-led workflows. Favorable physician assessments across the evaluated cohorts and monitoring durations provide complementary evidence of report quality, while the physician--AI collaboration study examines the practical value of these capabilities within a physician-led workflow. The substantial reduction in report preparation time, accompanied by favorable exploratory assessments of physician-finalized reports, suggests that GlucoMind could help reduce the burden of repetitive synthesis of glucose and clinical information and subsequent report preparation. Such assistance may enable physicians to devote greater attention to clinical decision-making, patient communication, and individualized follow-up. This potential is particularly relevant in settings with limited access to specialist diabetes care, where expanding CGM use may otherwise increase demands on existing clinical resources.

Safety and professional oversight are central to the intended clinical application of GlucoMind. Medication- and insulin-related recommendations are retained within the clinical concept framework because they represent consequential aspects of individualized diabetes management that should not be excluded from reasoning evaluation. In clinical use, however, these recommendations are intended as candidate management considerations for professional assessment rather than autonomous treatment instructions. By making intermediate clinical judgments and their associated rationale available for inspection, GlucoMind allows physicians to verify supporting evidence, identify unsupported interpretations, and revise or reject proposed recommendations before patient communication. Although such inspectability does not guarantee reasoning correctness or treatment safety, it provides a practical basis for structured clinical review. Physician approval and editing of the final management report remain essential to the intended workflow.


\rev{This study has several limitations. The benchmark focuses on densely annotated patient-days to capture day-to-day variations in individualized management needs, although the number of contributing individuals remains limited. Accessible datasets jointly providing CGM trajectories, dietary records, insulin administration records and baseline clinical information remain scarce~\cite{DelGiudice2026OpenGlycemicData, Alsuhaymi2025MultimodalT1D, CGMacros2025}. Our independent external evaluations provide evidence of generalizability across patient populations and monitoring durations, complemented by a patient-disjoint held-out T2DM evaluation given the limited availability of suitable independent T2DM datasets.
The concept vocabulary and frequency-based group definitions are established using the benchmark as a whole before patient-level fine-tuning and testing. Differences in report presentation and partial overlap between clinical annotators and report evaluators may introduce assessment bias despite blinded evaluation. Absolute agreement in report ratings is limited, although physicians show greater directional agreement in comparative assessments of key clinical dimensions. The physician--AI collaboration study is exploratory. The fixed recommendation vocabulary may not capture all management needs, and the current report-generation workflow relies on both a local concept predictor and external LLM services.} Further prospective studies across diverse patient populations and clinical settings are needed to evaluate clinical utility, recommendation safety, and effects on patient outcomes.

In summary, GlucoReason-Bench and GlucoMind provide a foundation for advancing CGM interpretation toward clinically grounded personalized management support. By combining structured clinical reasoning with physician oversight, this approach offers a potential pathway toward more scalable individualized diabetes care while preserving clinicians as the final decision-makers.

\section{Methods}\label{sec11}
\subsection{Study population, data sources and partitioning}
\label{sec:study_cohorts}
\rev{The study included individuals with established type 1 or type 2 diabetes. The patient-day was the primary analytical unit for clinical reasoning and daily management recommendation generation; patients were the unit of separation between training and testing. Multiple patient-days from the same individual could contribute to longitudinal management assessment.}

The study used four data sources: the publicly available 
ShanghaiT1DM and ShanghaiT2DM datasets~\cite{zhao2023chinese}, 
the clinical cohort from the First Affiliated Hospital of 
the University of Science and Technology of China 
(FAH-USTC; Anhui Provincial Hospital), and the publicly 
available Arizona Type 1 Diabetes (AZT1D) dataset~\cite{AZT1D}. 
\rev{The study included 1,718 patient-days from 304 unique patients across the four data sources (1,562 patient-days from 238 individuals with T1DM and 156 patient-days from 66 individuals with T2DM). The patient-day totals include designated longitudinal monitoring windows, rather than independently physician-rated daily reports for every day.}
The composition, data partitioning, and analytical roles of
the study cohorts are summarized in Supplementary Table~\ref{tab:supp_study_cohorts};
additional benchmark split details are provided in Supplementary Section~\ref{sec:supp_01}.
Demographic and monitoring characteristics are summarized in
Supplementary Table~\ref{tab:supp_cohort_characteristics}.

\rev{Eligible patient-day records contained four essential components: timestamped CGM data, corresponding dietary records, insulin treatment records, and baseline clinical information. Baseline clinical information included demographic and diabetes characteristics, treatment regimen, relevant complications and comorbidities, and insulin treatment parameters, where available. Patient-days lacking any of the four essential components were excluded. Available fields could differ across data sources. Other glucose-lowering medication records were incorporated where available.}

The ShanghaiT1DM cohort used to construct GlucoReason-Bench 
was partitioned at the patient level into a training set 
of 78 patient-days from nine patients and a test set of 
20 patient-days from three patients. For ShanghaiT2DM, 
156 patient-days were partitioned into 101 patient-days 
from 11 patients for training and 55 patient-days from 
55 patients for testing. The ShanghaiT1DM training data 
were used for insight, etiology, and recommendation 
concept prediction, whereas the ShanghaiT2DM training 
data were used exclusively for recommendation concept 
prediction. \rev{Training and held-out testing used non-overlapping patient partitions.}

\rev{Independent external validation was conducted using the FAH-USTC and AZT1D cohorts (226 patients and 1,464 patient-days in designated monitoring windows), neither of which was involved in GlucoReason-Bench construction or model training.} The
FAH-USTC cohorts were retrospectively constructed from
existing de-identified T1DM records from completed and
archived clinical care episodes. Inclusion required CGM
records covering the designated monitoring window
(1, 3, or 14 consecutive days), with at least 90\% CGM data
completeness, \rev{together with the other required data components.} Cases not meeting these data availability
and completeness requirements were excluded.

The FAH-USTC data included 60 patients with 3-day monitoring
periods and 86 patients with 14-day monitoring periods.
Reports from the final monitoring day and the corresponding
longitudinal reports were evaluated by physicians. A separate
cohort of 40 patients was used for single-day clinical concept
prediction evaluation, and 15 patient cases were used for the
physician--AI collaboration study. The four FAH-USTC cohorts
were mutually non-overlapping and comprised 201 unique patients.

For AZT1D and ShanghaiT2DM, 25 patients from each dataset 
were included in both clinical concept prediction and 
physician evaluation of daily report quality, with one 
patient-day evaluated per patient. The ShanghaiT2DM 
evaluation cohort comprised 25 patients selected from 
the 55 patients in the held-out test partition.

\rev{Patient records across all cohorts were standardized into structured patient-day profiles describing daily glucose trajectories, meal-related contexts, insulin treatment, and baseline clinical information.} Clinical reference annotations were
obtained by the same three physicians using the concept
definitions, scoring criteria, and consensus-based annotation
protocol described in Section~\ref{sec:benchmark_construction}.

Inter-rater agreement was assessed using clinical 
concept-level entries with confirmed ratings from all 
three physicians. The mean pairwise agreement was 94.29\%, 
with a Fleiss' $\kappa$ of 0.899 (95\% CI, 0.838--0.952) 
and an ordinal Krippendorff's $\alpha$ of 0.904 
(95\% CI, 0.838--0.961), indicating high inter-rater 
agreement. Confidence intervals were estimated using 
5,000 patient-level bootstrap resamples stratified by cohort.

\subsection{GlucoReason-Bench construction}
\label{sec:benchmark_construction}

\rev{GlucoReason-Bench was constructed using the publicly available ShanghaiT1DM dataset~\cite{zhao2023chinese}, comprising 98 patient-days from 12 individuals with type 1 diabetes. Each patient-day was standardized into a structured profile using the four data components described in Section~\ref{sec:study_cohorts}.}

The benchmark was organized around three interconnected dimensions
of individualized CGM management: identification of glycemic insights,
assessment of potential etiologies, and formulation of management
recommendations. Gemini-3-Pro was used to explore candidate clinical
concepts across patient records for all three dimensions.
Clinicians subsequently reviewed the proposed concepts and could
reject, revise, merge, or supplement them based on clinical relevance
and semantic overlap (Supplementary Fig.~\ref{fig:supp_benchmark_construction}).
This clinician-led refinement process established a vocabulary of
140 clinical concepts, comprising 59 insight concepts, 59 etiology
concepts, and 22 recommendation concepts covering dietary modification,
medication and insulin management, and glucose monitoring.

Clinical annotations were performed by three physicians: one chief physician and two attending physicians. For insight and etiology annotation, the three physicians
independently reviewed the patient-day records and assessed the
corresponding clinical concepts using a three-level ordinal scale
(Supplementary Fig.~\ref{fig:supp_benchmark_construction}a).
For insights, scores of 0, 1, and 2 represented absent, minor,
and major clinical findings, respectively. For etiologies, the
corresponding scores represented absent, minor, and major
contributing factors. The final reference label for each concept
was determined by majority voting among the three physicians.
When all three physicians assigned different scores, the chief
physician led a discussion to reach a consensus on the final label.

Following clinical annotation, insight and etiology concepts were 
stratified according to their empirical occurrence frequencies into 
Essential and Notable subsets, representing more and less frequently 
observed concepts, respectively. Each task instance comprised a 
structured patient profile, a set of candidate clinical concepts, 
and their corresponding clinician-annotated reference labels. 
This procedure yielded four concept prediction subsets: Essential 
Insight, Notable Insight, Essential Etiology, and Notable Etiology.

For recommendation annotation, the three physicians independently
reviewed the patient records and selected up to five clinically
relevant management recommendations for each case from the
predefined recommendation vocabulary. The final reference
recommendation set was established through majority voting,
with unresolved disagreements resolved through clinician
discussion (Supplementary Fig.~\ref{fig:supp_benchmark_construction}b).
Two complementary tasks were constructed from these annotations.
For Recommendation Selection, recommendation concepts were grouped
by semantic similarity, and each instance paired a clinician-selected
positive recommendation with plausible negative candidates sampled
from within and across concept groups. For Recommendation
Prioritization, models were required to select and rank five relevant
management recommendations from the complete candidate vocabulary.
The clinician-selected recommendations formed an unordered reference
set for relevance-based ranking evaluation.

The resulting GlucoReason-Bench comprises 4,706 task instances
across six subsets, including 1,862 insight, 2,529 etiology,
and 315 recommendation instances, with 15,866 \rev{concept-level entries}. These entries comprise 11,517 clinician-annotated
insight and etiology concept labels and 4,349 recommendation
candidate entries derived from clinician-annotated recommendation
sets. Dataset composition and splits, clinical concept vocabulary,
indexed concept-family mappings, recommendation-category mappings,
candidate construction, and evaluation-set statistics are provided
in Supplementary Sections~\ref{sec:supp_01}--\ref{sec:supp_03}
and Supplementary Tables~\ref{tab:supp_t1dm_six_subsets}--\ref{tab:supp_recommendation_statistics}.
The study cohorts and patient-level data partitioning are described in
Section~\ref{sec:study_cohorts}.

\subsection{Model selection and deployment}
\label{sec:model_selection}
We evaluated three groups of models on GlucoReason-Bench. 
The frontier LLMs included Gemini-3.1-Pro~\cite{Gemini-3.1-Pro}, 
Qwen3.5-397B-A17B~\cite{Qwen3.5-397B}, 
GPT-5.4~\cite{GPT-5.4}, DeepSeek-R1~\cite{DeepSeek-R1}, 
Kimi-k2.5~\cite{Kimi-K2.5}, and 
DeepSeek-V3.2~\cite{DeepSeek-V3.2}. 
Additional general-purpose LLMs included 
Qwen3.5-27B~\cite{Qwen3.5-27B}, 
Gemini-3.1-Flash-Lite~\cite{Gemini-Flash-Lite}, 
GPT-5.4-Mini~\cite{GPT-5.4-Mini}, and 
LLaMA-3.3-70B~\cite{LLaMA-3.3-70B}. 
We also included two time-series foundation models, 
TimeOmni-7B~\cite{TimeOmni-7B} and 
Time-MQA-7B~\cite{Time-MQA-7B}, to assess the applicability 
of time-series models to clinical reasoning over CGM and 
contextual patient records.

Models received structured patient profiles integrating CGM trajectories with available dietary, treatment, and clinical background information, as described in Section~\ref{sec:benchmark_construction}, together with task-specific instructions and candidate clinical concepts where applicable. For insight and etiology 
prediction, models assigned scores to predefined clinical 
concepts using the three-level annotation scale. 
For Recommendation Selection, models selected a single 
recommendation from the provided candidates. 
For Recommendation Prioritization, models selected and 
ranked the five most relevant recommendations from the 
predefined recommendation vocabulary.

API-based models were accessed through their official 
service interfaces, whereas locally deployed open-source 
LLMs and time-series foundation models were served using 
the vLLM inference framework with released model weights. 
Within each task, models were evaluated using standardized 
patient profiles, prompt templates, candidate concept sets, 
and output formats. Decoding settings were kept consistent 
across comparable models where supported. Detailed model 
deployment configurations and inference parameters are 
provided in Supplementary Tables~\ref{tab:supp_model_list} and \ref{tab:supp_inference_parameters}, and task-specific 
prompt templates and output formats are provided in 
Supplementary Section~\ref{sec:supp_05}.

We adopted two evaluation settings for distinct analytical
purposes. To characterize the capabilities and limitations
of existing models, we evaluated baseline models across
the full GlucoReason-Bench dataset, comprising 4,706 task
instances from 98 patient-days across 12 patients.
For comparative evaluation of GlucoMind, all models
were evaluated exclusively on the same held-out test
partition, comprising 951 task instances from 20
patient-days across three patients. These patients were
excluded from model fine-tuning. The patient-level data
partitioning is described in
Section~\ref{sec:study_cohorts}.

For cross-cohort clinical concept prediction, 
GlucoMind-8B-Think and Gemini-3.1-Pro were evaluated 
on insight and etiology prediction using the independent 
FAH-USTC and AZT1D cohorts and the held-out ShanghaiT2DM 
cohort described in Section~\ref{sec:study_cohorts}. 
The evaluation followed the clinical concept definitions, 
annotation scale, and task formulation established in 
GlucoReason-Bench.

\subsection{Evaluation metrics}
\label{subsec:evaluation_metrics}

For insight and etiology prediction, we evaluated model performance
using concept accuracy and exact-match accuracy. Concept accuracy
was defined as the proportion of correctly predicted labels across
all evaluated clinical concepts, whereas exact-match accuracy was
defined as the proportion of task instances for which all evaluated
concept labels matched the clinician-annotated reference labels.
Both metrics were calculated separately for the Essential and
Notable subsets of insight and etiology prediction. For cross-cohort
evaluation, overall concept accuracy was calculated by pooling all
evaluated insight and etiology concept labels within each cohort.

For Recommendation Selection, performance was evaluated using
single-choice accuracy, defined as the proportion of task instances
in which the model-selected recommendation matched the
clinician-annotated positive recommendation. For Recommendation
Prioritization and report-level recommendation evaluation, we used
normalized discounted cumulative gain at five (nDCG@5), Recall@5,
and F1@5. For each instance, the clinician-selected recommendations
constituted an unordered reference set. Accordingly, nDCG@5
measured whether relevant recommendations appeared near the top of
the predicted ranking, rather than agreement with a clinician-specified
ordering of recommendation priorities. We calculated nDCG@5
for instance $i$ as

\begin{equation}
\mathrm{nDCG@5}^{(i)}
=
\frac{
\sum_{j=1}^{5}
\frac{\mathrm{rel}_{ij}}{\log_{2}(j+1)}
}{
\mathrm{IDCG@5}^{(i)}
},
\label{eq:nDCG@5}
\end{equation}

where $\mathrm{rel}_{ij}$ equals 1 if the recommendation at rank
$j$ belongs to the reference set for instance $i$ and 0 otherwise.
$\mathrm{IDCG@5}^{(i)}$ denotes the ideal discounted cumulative
gain at five for the same instance. Recall@5 measured the
proportion of reference recommendations recovered among the
top five predicted recommendations, while F1@5 was calculated
as the harmonic mean of Precision@5 and Recall@5. Metrics were
aggregated across the evaluated instances.

To summarize performance across Recommendation Selection and
Recommendation Prioritization, we calculated the mean recommendation
score as the unweighted average of the four evaluation metrics:

\begin{equation}
\mathrm{MeanScore}
=
\frac{
\mathrm{Accuracy}
+
\mathrm{nDCG@5}
+
\mathrm{Recall@5}
+
\mathrm{F1@5}
}{4}.
\label{eq:mean_score}
\end{equation}

For ranking-based recommendation evaluation, including
Recommendation Prioritization and report-level recommendation
evaluation, we additionally calculated a weighted overall score:

\begin{equation}
\mathrm{OverallScore}
=
0.50 \cdot \mathrm{nDCG@5}
+
0.25 \cdot \mathrm{Recall@5}
+
0.25 \cdot \mathrm{F1@5}.
\label{eq:overall}
\end{equation}

The mean recommendation score summarizes performance across
both selection and prioritization tasks, whereas the weighted
overall score summarizes ranking performance only. These scores
therefore characterize different aspects of recommendation
performance.

To characterize systematic prediction patterns across existing
models, we conducted concept-level analyses using all 12 baseline
models on the full GlucoReason-Bench dataset, including ten
general-purpose LLMs and two time-series foundation models.
For each insight and etiology concept, mean prediction bias was
calculated as the average difference between the model-predicted
scores and the corresponding reference scores. Positive and
negative values indicated overestimation and underestimation,
respectively. For each recommendation concept, concept-specific
selection accuracy was calculated over instances in which that
concept was the clinician-annotated positive recommendation.
Concept-specific precision and recall were calculated by comparing
predicted recommendations with their corresponding reference
annotations. Each metric was first calculated separately for
each model and subsequently averaged across the 12 models
with equal weight (Figs.~\ref{fig:evaluation_cgm_llms}c
and~\ref{fig:fig2}b,c).

To further characterize etiological attribution bias
(Fig.~\ref{fig:evaluation_cgm_llms}d), we linked insight and
etiology predictions at the meal level using patient identifiers,
dates, and meal periods. The analysis included the same 12
baseline models. High carbohydrate load was considered a
false-positive attribution when its reference etiology score
was 0 but the model assigned a score of 1 or 2. False-positive
rates were calculated separately for meals with and without
clinician-supported severe postprandial hyperglycemia, defined
by reference insight scores of $\geq 1$ and 0, respectively.

We further examined unsupported high-carbohydrate-load
attribution in meals with clinician-supported severe
postprandial hyperglycemia and at least one supported
non-dietary contributing factor. The five evaluated non-dietary
factors comprised insufficient mealtime insulin, insufficient
correction insulin, delayed insulin onset, omission of the
hyperglycemia correction component, and missed mealtime insulin
administration. A contributing factor was considered supported
when its reference etiology score was $\geq 1$.

To compare attribution errors across etiological concepts,
we performed paired comparisons of false-positive rates
within the same model and meal, restricted to meals with
clinician-supported severe postprandial hyperglycemia for
which both the high-carbohydrate-load concept and the
comparator concept had reference scores of 0 and valid
model predictions. Differences were expressed in percentage
points as the false-positive rate for high carbohydrate load
minus that for the comparator concept.

Confidence intervals were estimated using patient-clustered
bootstrap resampling with 2,000 replicates, retaining all
eligible meals and associated model predictions for each
resampled patient. The 95\% confidence intervals were obtained
from the 2.5th and 97.5th percentiles of the bootstrap
distribution. These analyses were exploratory, and confidence
intervals were not adjusted for multiple comparisons.

For report-level recommendation analysis, we evaluated
the composition of broadly applicable and context-dependent
recommendation categories and further assessed reference-set
precision, recall, and F1 within the context-dependent
category using micro-aggregation. Detailed definitions
and implementations are provided in Supplementary Section~\ref{sec:supp_contextual_recommendations}.

Detailed metric implementations, output parsing procedures,
parse-failure handling, and task-to-metric mappings are
provided in Supplementary Section~\ref{sec:supp_06} and Supplementary Table~\ref{tab:supp_evaluation_tasks_metrics}.

\subsection{Fine-tuning and inference of GlucoMind-8B-Think}
We develop GlucoMind-8B-Think by fine-tuning Qwen3-8B using
the proposed Glycemic Sequential Concept Reasoning (GSCR)
supervision. GSCR organizes clinical reasoning around three
successive judgments: identifying relevant glycemic insights,
assessing plausible etiological factors in the context of
patient-specific evidence, and selecting and prioritizing
appropriate management recommendations. Each stage is aligned
with clinician-defined concepts, establishing a structured
progression from clinical observations and potential
contributing factors to management decisions.

To construct GSCR supervision, we use Gemini-3.1-Pro to generate
structured reasoning traces aligned with clinician-annotated
concepts. Physician-annotated training data from ShanghaiT1DM
provide supervision for Insight and Etiology prediction,
Recommendation Selection, and Recommendation Prioritization.
Additional training data from ShanghaiT2DM are used
exclusively for recommendation concept prediction, as
described in Section~\ref{sec:study_cohorts}. Task-specific reasoning traces
are organized according to the relevant clinical stages and
their intended sequence. The task-specific reasoning templates and instructions are
provided in Supplementary Section~\ref{sec:supp_07}; the fine-tuning configuration
and independently trained model variants are described in
Supplementary Sections~\ref{sec:supp_08}--\ref{sec:supp_09}.

Generated CoT samples undergo quality control before
model training, including format validation, task-label
consistency checks, and removal of incomplete or
contradictory reasoning traces. From the 3,755 task
instances in the ShanghaiT1DM training partition,
3,142 reasoning examples are retained after quality
filtering. An additional 615 quality-filtered examples
from ShanghaiT2DM provide recommendation-specific
supervision, yielding a total of 3,757 reasoning
examples for supervised fine-tuning. Full-parameter
fine-tuning is adopted, with the training data composition
and hyperparameters detailed in Supplementary Section~\ref{sec:supp_08}
and Supplementary Tables~\ref{tab:supp_finetuning_hyperparameters}--\ref{tab:supp_gscr_training_data}.
Model fine-tuning is restricted to the patient-level training 
partition. Comparative evaluation on GlucoReason-Bench is 
conducted exclusively on the held-out patient-level test 
\rev{partition, with no patient overlap with the fine-tuning data.} During inference, GlucoMind-8B-Think generates structured 
intermediate reasoning before producing clinical concept 
predictions or ranked recommendation concepts, depending 
on the task. For report generation, the ranked 
recommendations subsequently guide report composition 
by GPT-5.4, as described in Section~\ref{sec:report_validation}.

To distinguish the contributions of direct-answer fine-tuning,
structured reasoning supervision, and reasoning-stage organization,
we construct several model variants. GlucoMind-8B-Direct is
independently fine-tuned from the same Qwen3-8B base model using
clinician-annotated concept labels as direct prediction targets,
without intermediate reasoning supervision.

To examine the importance of the clinical reasoning sequence,
we construct a Stage-shuffled GSCR variant that randomly shuffles
the order of the complete Insight CoT, Etiology CoT, and
Recommendation CoT components in the training reasoning traces
before fine-tuning, while preserving the content and internal
reasoning steps of each component. Additional ablations
remove Insight supervision, Etiology supervision, or reasoning-trace
quality filtering. These variants are evaluated on the same held-out
patient-level test partition using Recommendation Selection accuracy
and Recommendation Prioritization nDCG@5. Training configurations and ablation results are provided in Supplementary Section~\ref{sec:supp_08} and Supplementary Tables~\ref{tab:supp_finetuning_hyperparameters}--\ref{tab:ablation_cot}.

\subsection{Recommendation report generation and validation}
\label{sec:report_validation}

We evaluated the generation of individualized daily 
management reports from patient profiles describing 
glucose patterns and relevant clinical context. In the 
free-form setting, frontier LLMs generated reports 
directly from patient profiles. In the guided setting, 
they additionally received the predefined vocabulary 
of 22 recommendation concepts through the 
\texttt{reference\_actions} field.

The GlucoMind framework adopted a two-stage procedure 
that separated clinical recommendation reasoning from 
report composition. GlucoMind-8B-Think first evaluated 
and ranked candidate recommendation concepts based on 
patient-specific evidence. GPT-5.4 subsequently received 
the patient profile, including CGM measurements, glycemic 
summary metrics, dietary records, and medication records, 
together with the predicted ranked recommendation concepts. 
Neither the predicted Insight and Etiology concepts nor 
the intermediate reasoning traces were provided to the 
composition model.

The composition prompt instructed GPT-5.4 to elaborate 
the supplied recommendation concepts into actionable, 
patient-specific advice without introducing additional 
recommendations or altering their intended actions. 
Recommendations involving medication, insulin, or pump 
setting adjustments were required to specify physician 
supervision. GPT-5.4 was used without additional fine-tuning, 
with a temperature of 0.3, a maximum completion length of 
6,144 tokens, and extra-high reasoning effort.

For controlled comparison, Untuned Qwen3-8B, 
Qwen3-8B-GRPO, and GlucoMind-8B-Direct followed the 
same two-stage procedure. All four models shared 
the same report composition model, prompt, patient 
clinical inputs, and inference configurations, 
differing only in the upstream recommendation predictor 
and its predicted recommendations. Detailed inference procedures 
and report generation prompts are provided in 
Supplementary Sections~\ref{sec:supp_09}--\ref{sec:supp_10}.

Unlike Recommendation Prioritization, which directly evaluated 
model-predicted recommendation rankings, report-level evaluation 
was performed on the final generated reports. Free-text 
recommendations from each report were extracted and mapped to 
the predefined recommendation vocabulary using Gemini-3.1-Pro 
with a fixed extraction-and-mapping prompt. For all evaluated 
methods, nDCG@5, Recall@5, and F1@5 were independently calculated 
from the recommendation rankings extracted from the final reports 
against clinician-annotated reference sets. The report-to-concept extraction and mapping procedure and
prompt are described in Supplementary Section~\ref{sec:supp_11}.

For T2DM report-generation evaluation, we used the 55 
held-out patient-days from ShanghaiT2DM, as described 
in Section~\ref{sec:study_cohorts}. The ShanghaiT2DM 
training partition was used exclusively for recommendation 
concept prediction rather than training a report 
composition model. This experiment therefore represents 
held-out evaluation rather than zero-shot external 
validation. Prompts were adapted to the corresponding diabetes type
where explicitly specified, while all other instructions
remained unchanged.

For recommendation-category analysis, the 22 predefined
recommendation concepts were classified into broadly
applicable and context-dependent categories using a
fixed concept-level mapping. Category composition was
calculated by micro-aggregation across reports.
In an exploratory evaluation of 20 cases, we further
assessed the reference-set relevance of context-dependent
recommendations using micro-averaged precision, recall,
and F1. Detailed category definitions and evaluation
procedures are provided in Supplementary Section~\ref{sec:supp_contextual_recommendations}
and Supplementary Tables~\ref{tab:supp_contextual_mapping}--\ref{tab:supp_contextual_relevance}.

This categorization reflects recommendation specificity 
rather than clinical correctness or suitability for 
direct delivery to patients. The integrated management 
report is intended for clinician review and editing; 
clinically sensitive recommendations, particularly those 
involving medication or insulin adjustment, remain 
subject to professional assessment.

\subsection{Longitudinal report generation}
\label{sec:longitudinal_report_generation}
We adopted a hierarchical generation procedure for 
3-day and 14-day recommendation reports 
(Supplementary Fig.~\ref{fig:supp_interpretability_longitudinal}c). For each patient, daily reports 
were independently generated using the GlucoMind 
framework, Gemini-3.1-Pro (guided), and Gemini-3.1-Pro 
(free-form) from the corresponding CGM trajectories, 
dietary records, and medication information.

For each method, daily reports were arranged 
chronologically and synthesized into a longitudinal 
report using GPT-5.5. The summarization model received 
only the generated daily reports, without access to 
the original patient records or CGM time series. 
For three-day synthesis, the prompt instructed the model 
to identify recurring and contradictory glycemic patterns, 
infer plausible shared causes, and consolidate 
recommendations according to the consistency and 
strength of the supporting evidence. The model was 
instructed to distinguish reported observations from 
recommendations and avoid introducing unsupported 
clinical events or quantitative treatment adjustments.

The 14-day synthesis followed the same prompt design 
as the 3-day synthesis, with the input extended to 
14 chronologically ordered daily reports. For each 
evaluation window, the same summarization model, 
prompt, and inference configurations were used across 
all three report generation methods. The longitudinal 
synthesis prompt is provided in Supplementary Section~\ref{sec:supp_interpretability_longitudinal}, and the corresponding physician assessment 
protocol is described in Supplementary Section~\ref{sec:supp_13}.

\subsection{Physician evaluation of report quality}
\label{subsec:external_physician_evaluation}
Three attending physicians independently evaluated daily and longitudinal recommendation reports generated through the GlucoMind framework, Gemini-3.1-Pro (guided), and Gemini-3.1-Pro (free-form). The evaluation cohorts
and longitudinal report generation procedure are described in
Sections~\ref{sec:study_cohorts}
and~\ref{sec:longitudinal_report_generation}, respectively.

Reports were assessed across five dimensions: factuality, problem detection, intervention appropriateness, coverage, and clarity. Factuality assessed consistency with the patient records. Problem detection assessed the identification of clinically relevant glycemic abnormalities and contributing factors without introducing unsupported findings. Intervention appropriateness assessed whether recommendations were evidence-grounded, patient-specific, and clinically appropriate for physician consideration. Coverage assessed the completeness of clinically relevant findings and management recommendations. Clarity assessed report organization, readability, and interpretability. All reports were anonymized to conceal model labels. 
For each patient and report type, reports generated by the 
three methods were presented together, with presentation 
order independently randomized for each physician. All 
physicians followed a standardized evaluation rubric and 
participated in a calibration exercise before formal assessment. 
Physicians independently evaluated the reports with access
to the corresponding patient records but were blinded to
model labels, study hypotheses, automated evaluation results,
and the ratings of other evaluators. Clinician-annotated
reference recommendations were not provided during report
assessment.

The same evaluation rubric was applied to daily and 
longitudinal reports. Each dimension was rated on a 
three-level ordinal scale (poor, moderate, or good). 
All three physicians independently evaluated every report, 
with no missing ratings. For each evaluation group, method, 
and dimension, scores were first averaged across patients 
for each physician and subsequently averaged across the 
three physicians with equal weight. The physician evaluation 
protocol and rubric are provided in Supplementary Section~\ref{sec:supp_13} 
and Supplementary Table~\ref{tab:physician_evaluation_criteria}.

Given the comparative objective of physician assessment,
we examined agreement in relative method preferences
derived from within-physician ratings. For each patient,
report type, and evaluation dimension, relative
preferences were determined by pairwise comparisons
of ratings across report-generation methods.
Agreement was characterized using explicit preference
agreement, no-reversal agreement, and complete ranking
agreement. Confidence intervals were estimated using
cohort-stratified patient-level cluster bootstrap
resampling. Detailed definitions and results are
provided in Supplementary Sections~\ref{sec:supp_13} and \ref{sec:supp_relative_preference_agreement} and
Supplementary Table~\ref{tab:supp_relative_preference_agreement}.

\subsection{Physician--AI collaboration study}
\label{sec:physician_ai_collaboration}
We conducted an offline physician--AI collaboration study
involving the same three attending physicians who participated
in the report quality evaluation and 15 patient cases. The cases were divided into three groups of five. A counterbalanced design was adopted across three report preparation conditions: independent writing, Gemini-3.1-Pro-assisted writing, and GlucoMind-assisted writing. Each physician used a different preparation condition for each patient group, such that every case was assessed under all three conditions by different physicians.

In the independent writing condition, physicians prepared reports directly from patient records. In the AI-assisted conditions, physicians reviewed and modified reports generated through the GlucoMind framework or by Gemini-3.1-Pro (free-form). Report preparation time was measured from the start of patient data review to report finalization and included model generation time in both AI-assisted conditions.

We analyzed log-transformed report preparation time using linear
regression with preparation condition, physician fixed effects, and
patient-case fixed effects. Standard errors were clustered by patient
case with a finite-sample correction. We exponentiated the three
pairwise contrasts to obtain adjusted time ratios and their 95\%
confidence intervals. We used two-sided tests and applied the Holm
correction across the three comparisons. Confidence intervals were
calculated for individual contrasts. Sensitivity analyses included exact
case-matched Wilcoxon signed-rank tests and bootstrap resampling at the
patient-case level.

A chief physician who did not participate in report preparation compared finalized reports under blinded conditions. For each patient, the three reports were presented as A, B, and C, with a consistent display order within the case and preparation conditions concealed. The evaluator assessed overall clinical quality by considering factual consistency, problem identification, recommendation appropriateness and safety, completeness, and clinical usability. GlucoMind-assisted reports were compared with each alternative and classified as better, comparable, or worse, with results summarized descriptively as wins, ties, and losses.
Protocol details are provided in Supplementary Section~\ref{sec:supp_13}.

\section*{Code availability}
The source code is openly available for non-commercial research purposes at \url{https://github.com/ADreamPen/GlucoMind-8B-Think}.

\section*{Data availability}
The study used three publicly available diabetes datasets:
ShanghaiT1DM and ShanghaiT2DM~\cite{zhao2023chinese}, available at
\url{https://doi.org/10.6084/m9.figshare.c.6310860}, and
AZT1D~\cite{AZT1D}, available at
\url{https://data.mendeley.com/datasets/gk9m674wcx/1}.
ShanghaiT1DM was used for GlucoReason-Bench construction and model
development; ShanghaiT2DM was used for recommendation concept
prediction training and held-out evaluation; and AZT1D was used for
independent external validation. The study also used retrospective,
de-identified clinical CGM-related data from FAH-USTC for clinical
evaluations and an offline physician--AI collaboration study.
Patient-level FAH-USTC clinical data are not publicly distributed
because of patient privacy and institutional data governance
requirements. Requests regarding access to eligible processed research
materials may be directed to
\href{mailto:shenjian-gu@mail.ustc.edu.cn}{shenjian-gu@mail.ustc.edu.cn};
any access is subject to applicable data-use permissions and
institutional authorization.

\section*{Funding}
This work was supported by the National Natural Science Foundation of China (Grants 62502490 and 62271465); the Natural Science Foundation of Jiangsu Province (Grants BK20250496 and BK20255001); the Sanming Project of Medicine in Shenzhen (Grant SZSM202411033); the China Postdoctoral Science Foundation (Grant 2024M763178); the Jiangsu Funding Program for Excellent Postdoctoral Talent; the National Key R\&D Program of China (Grant 2025YFC3408300); the Suzhou Basic Research Program (Grant SYG202338); and the 2023 Annual Research Project of the Institute of Pioneer Medicine and Advanced Technologies, Institute of Health and Medicine, Hefei Comprehensive National Science Center (Grant 2023IHM01060).

The funders had no role in study design, data collection, data analysis, data interpretation, manuscript preparation, or the decision to submit the manuscript for publication.

\section*{Author contributions}
S.G. and K.Z. conceived the study, designed the methodology
and experimental protocols, and wrote the original draft
of the manuscript. 
S.G. performed data preprocessing,
model implementation, experimental validation, and
analysis and interpretation of the results. 
K.Z. and S.K.Z. supervised the research, provided scientific guidance, contributed to the interpretation of the results, acquired funding, and critically revised the manuscript.
Z.C., Y.C., and S.L. coordinated clinical collaborations, organized
the clinical annotation and physician evaluation processes,
and contributed to clinical annotation and evaluation.
X.L., Y.X., and X.Y. contributed to clinical annotation
and physician evaluation. Z.L., K.F., R.Y., and S.Z.
contributed to research discussions. J.W. facilitated
data acquisition from external clinical centers and
provided feedback on the manuscript. K.L. reviewed
the manuscript and provided suggestions for revision.
S.G., Z.C., Y.C., and S.L. contributed equally to this work.
K.Z. and S.K.Z. are co-corresponding authors.
All authors reviewed and approved the final manuscript.

\section*{Competing interests}
The authors declare no competing interests.

\section*{Inclusion and ethics statement}
This study was approved by the Ethics Committee of the Suzhou Institute for Advanced Research, University of Science and Technology of China (approval no. BE-2026-PJ-002).
This retrospective study analyzed existing de-identified CGM and
related clinical records and included an offline physician evaluation
of AI-assisted report preparation. No patients were prospectively
recruited or assigned to treatment, and no additional diagnostic
procedures or biological samples were obtained for this study.
The AI-generated management reports were evaluated in an offline
research setting and were intended for clinician review rather
than autonomous patient management.

\bibliography{sn-bibliography}

\clearpage
\newgeometry{left=22mm,right=22mm,top=24mm,bottom=25mm,bindingoffset=0mm,headheight=12pt}
\SupplementTextLayout
\setlength{\LTcapwidth}{\textwidth}
\section*{Supplementary Information}
\setcounter{section}{0}
\setcounter{subsection}{0}
\setcounter{table}{0}
\setcounter{figure}{0}
\setcounter{equation}{0}
\renewcommand{\thesection}{S\arabic{section}}
\renewcommand{\thesubsection}{\thesection.\arabic{subsection}}
\renewcommand{\thetable}{S\arabic{table}}
\renewcommand{\thefigure}{S\arabic{figure}}
\renewcommand{\theequation}{S\arabic{equation}}
\renewcommand{\tablename}{Supplementary Table}
\renewcommand{\figurename}{Supplementary Fig.}
\renewcommand{\theHsection}{supp.\arabic{section}}
\renewcommand{\theHsubsection}{\theHsection.\arabic{subsection}}
\renewcommand{\theHtable}{supp.\arabic{table}}
\renewcommand{\theHfigure}{supp.\arabic{figure}}
\renewcommand{\theHequation}{supp.\arabic{equation}}

\section{Study data and benchmark composition}
\label{sec:supp_01}

\subsection{Study populations and data characteristics}
\label{sec:supp_cohort_characteristics}
\rev{The study used four data sources: ShanghaiT1DM, ShanghaiT2DM, AZT1D, and retrospective FAH-USTC clinical records. The records used in this study spanned September 2020 to June 2026 across the four data sources. FAH-USTC records were obtained from completed and archived clinical care episodes, with no additional patient recruitment, follow-up, data collection, or intervention for this study. Inclusion and exclusion criteria are described in Section~\ref{sec:study_cohorts}.}

\rev{A structured patient-day profile contained CGM data, dietary records, insulin treatment records, and baseline clinical information. For example, the FAH-USTC baseline profile included age, sex, height, weight, diabetes type and diagnosis date, treatment regimen, complications (such as nephropathy, retinopathy, and peripheral neuropathy), comorbidities, prior acute complications and ketoacidosis at diagnosis, basal pump insulin, total daily insulin dose, meal bolus doses, and oral glucose-lowering medication codes. These are examples of available fields, not a requirement that every field be present in every data source.}

Supplementary Table~\ref{tab:supp_cohort_characteristics} summarizes the demographic and monitoring characteristics of the 304 unique patients included in this study. For FAH-USTC, age statistics were available for 199 of the 201 patients: 87 (43.7\%) were younger than 18 years and 112 (56.3\%) were adults. The remaining two patients were not included in the age distribution statistics.

\begin{table}[!htbp]
\centering
\caption{Demographic and monitoring characteristics of the study cohorts. Age ranges refer to the patients used in this study. The FAH-USTC age range is based on 199 patients with valid age records; the female percentage is calculated using the full cohort size. Recording intervals refer to the CGM data used for analysis. Device information for ShanghaiT1DM and ShanghaiT2DM follows the original dataset publication~\cite{zhao2023chinese}, and that for AZT1D follows the original dataset publication~\cite{AZT1D}.}
\label{tab:supp_cohort_characteristics}
\small
\setlength{\tabcolsep}{4pt}
\renewcommand{\arraystretch}{1.15}
\begin{tabularx}{\linewidth}{@{}>{\raggedright\arraybackslash}p{2.5cm}r c c >{\raggedright\arraybackslash}X c@{}}
\toprule
\textbf{Dataset} & \textbf{Patients} & \makecell{\textbf{Age range}\\\textbf{(years)}} &
\makecell{\textbf{Female,}\\\textbf{n (\%)}} & \textbf{CGM device} &
\makecell{\textbf{Recording}\\\textbf{interval}} \\
\midrule
ShanghaiT1DM & 12 & 37--73 & 7 (58.3\%) & FreeStyle Libre H (Abbott) & 15 min \\
ShanghaiT2DM & 66 & 35--72 & 26 (39.4\%) & FreeStyle Libre H (Abbott) & 15 min \\
AZT1D & 25 & 27--80 & 13 (52.0\%) & Dexcom G6 Pro & 5 min \\
FAH-USTC & 201 & 2--55$^{\ast}$ & 108 (53.7\%) & SIBIONICS; Abbott FreeStyle Libre & 5 min \\
\bottomrule
\multicolumn{6}{@{}l@{}}{\footnotesize $^{\ast}$ Based on 199 patients with valid age records.} \\
\end{tabularx}
\end{table}

\clearpage
\subsection{Data partitioning and evaluation cohorts}

\rev{The study included 1,718 patient-days from 304 unique patients. Patient-days refer to study-specific monitoring days rather than the full monitoring duration of the original datasets. Training, held-out testing, and independent external evaluation cohorts are summarized in Supplementary Table~\ref{tab:supp_study_cohorts}. The 25-patient T2DM cohort used for clinical concept and physician report assessment was a subset of the 55-patient held-out T2DM cohort. It was not counted again. Neither FAH-USTC nor AZT1D contributed to model fine-tuning.}

\begin{table}[!htbp]
\centering
\caption{\rev{Study cohorts, patient-days and analytical roles. Patient-days in FAH-USTC longitudinal cohorts are calculated from designated monitoring windows and do not imply that every daily report was independently rated or every CGM measurement available. The 25-patient held-out T2DM evaluation subset is included in the 55-patient test partition.}}
\label{tab:supp_study_cohorts}
\small
\setlength{\tabcolsep}{4pt}
\renewcommand{\arraystretch}{1.13}
\ifshowrevisions\color{revisionblue}\fi
\begin{tabularx}{\linewidth}{@{}>{\raggedright\arraybackslash}p{2.55cm}lrr>{\raggedright\arraybackslash}X@{}}
\toprule
\textbf{Data source} & \textbf{Type} & \makecell[r]{\textbf{Patient-}\\\textbf{days}} & \textbf{Patients} & \textbf{Analytical role} \\
\midrule
\multicolumn{5}{@{}l}{\textit{Training}} \\
ShanghaiT1DM & T1DM & 78 & 9 & Insight, etiology, and recommendation concept prediction \\
ShanghaiT2DM & T2DM & 101 & 11 & Recommendation concept prediction \\
\midrule
\multicolumn{5}{@{}l}{\textit{Held-out testing}} \\
ShanghaiT1DM & T1DM & 20 & 3 & Benchmark concept and recommendation report evaluation \\
ShanghaiT2DM & T2DM & 55 & 55 & Recommendation report evaluation; a 25-patient subset also underwent concept prediction and physician assessment \\
\midrule
\multicolumn{5}{@{}l}{\textit{Independent external evaluation}} \\
FAH-USTC & T1DM & 40 & 40 & Single-day concept prediction \\
FAH-USTC & T1DM & 180 & 60 & Day-3 and 3-day report assessment \\
FAH-USTC & T1DM & 1,204 & 86 & Day-14 and 14-day report assessment \\
FAH-USTC & T1DM & 15 & 15 & Offline physician--AI collaboration \\
AZT1D & T1DM & 25 & 25 & Concept prediction and daily report assessment \\
\midrule
\textbf{Total} & & \textbf{1,718} & \textbf{304} & \\
\bottomrule
\end{tabularx}
\end{table}

\subsection{Composition of GlucoReason-Bench}

\rev{GlucoReason-Bench was constructed from 98 T1DM patient-days across 12 individuals. Multiple task instances could be constructed from one patient-day by evaluating different clinical concept groups or recommendation candidates. The benchmark contained 4,706 task instances, including 1,862 insight, 2,529 etiology and 315 recommendation instances. The patient-level split yielded 3,755 training task instances (78 patient-days from nine patients) and 951 held-out test task instances (20 patient-days from three patients). Supplementary Section~\ref{sec:supp_02} describes benchmark-wide concept group development and stratification. The T2DM data were used for recommendation-specific training and held-out evaluation, not for construction of GlucoReason-Bench.}

\begin{table}[!htbp]
\caption{Number of task instances in the six ShanghaiT1DM benchmark subsets.}
\label{tab:supp_t1dm_six_subsets}
\centering
\small
\setlength{\tabcolsep}{4pt}
\renewcommand{\arraystretch}{1.12}

\begin{tabularx}{\linewidth}{
    @{}
    >{\raggedright\arraybackslash}X
    >{\raggedright\arraybackslash}X
    >{\raggedleft\arraybackslash}p{1.5cm}
    @{}
}
\toprule
\textbf{Subset}
& \textbf{Task dimension}
& \textbf{Task instances} \\
\midrule
Essential Insight
& Insight identification
& 1,078 \\

Notable Insight
& Insight identification
& 784 \\

Essential Etiology
& Etiology analysis
& 1,557 \\

Notable Etiology
& Etiology analysis
& 972 \\

Recommendation Selection
& Recommendation
& 217 \\

Recommendation Prioritization
& Recommendation
& 98 \\
\midrule
Total
& --
& 4,706 \\
\bottomrule
\end{tabularx}
\end{table}

\section{Clinical concept vocabulary, group construction and family mapping}
\label{sec:supp_02}
The clinical concept vocabulary was developed through
Gemini-3-Pro-assisted candidate exploration followed by
clinician review and refinement, as described in
Section~\ref{sec:benchmark_construction}. GlucoReason-Bench
comprises 140 fine-grained clinical concepts, including
59 glycemic insight concepts, 59 etiology concepts, and
22 recommendation concepts. Meal-specific variants are
treated as distinct concepts. The complete glycemic insight
and etiology concept vocabularies are listed in Supplementary
Tables~\ref{tab:supp_full_insight_concepts}
and~\ref{tab:supp_full_etiology_concepts}, respectively.
The full set of recommendation concepts and their clinical
intent groups is provided in Supplementary
Table~\ref{tab:supp_recommendation_groups}.

To improve readability in the main figures, clinical concept
families and selected recommendation concepts are represented
by indexed labels. Supplementary
Table~\ref{tab:supp_concept_family_mapping} maps the indexed
glycemic insight and etiology concept families used in the
prediction-bias analysis, while Supplementary
Table~\ref{tab:supp_recommendation_concept_mapping} maps the
indexed recommendation concepts used in the recommendation-concept
accuracy analysis. These indexed labels are used for visualization
and analysis rather than as clinical annotation scores.

\begin{table}[!htbp]
\caption{Mapping of indexed clinical concept families used in the prediction-bias analysis.}
\label{tab:supp_concept_family_mapping}
\centering
\small
\setlength{\tabcolsep}{6pt}
\renewcommand{\arraystretch}{1.12}
\begin{tabular}{@{}p{1.2cm}p{5.2cm}p{1.2cm}p{5.2cm}@{}}
\toprule
\textbf{Label} & \textbf{Clinical concept family} & \textbf{Label} & \textbf{Clinical concept family} \\
\midrule
c1  & Slow-acting insulin profile & c27 & Delayed postprandial hyperglycemia \\
c2  & Excessive basal insulin & c28 & High glucose variability \\
c3  & High carbohydrate load & c29 & Preprandial hyperglycemia \\
c4  & Insufficient correction dose & c30 & Effective hypoglycemia recovery \\
c5  & Insufficient basal insulin & c31 & Nocturnal hyperglycemia \\
c6  & High glycemic index impact & c32 & Postprandial hypoglycemia \\
c7  & High fat-protein delay & c33 & Severe hypoglycemia burden \\
c8  & Unsafe injection context & c34 & Nocturnal progressive hyperglycemia \\
c9  & Missed bolus & c35 & Severe postprandial hyperglycemia \\
c10 & Premature bolus timing & c36 & Moderate postprandial peak \\
c11 & Missing correction component & c37 & Significant snack excursion \\
c12 & Dawn phenomenon & c38 & Low time in range \\
c13 & Persistent postprandial hyperglycemia & c39 & Significant hypoglycemia event \\
c14 & Excessive correction dose & c40 & Protective basal suspension \\
c15 & Insulin stacking risk & c41 & Effective correction intervention \\
c16 & Insufficient bolus dose & c42 & Rapid postprandial correction \\
c17 & Early postprandial dip & c43 & Optimal basal setting \\
c18 & Secondary postprandial rise & c44 & Normal preprandial glucose \\
c19 & Hypoglycemia overcorrection & c45 & Optimal bolus dose \\
c20 & Nocturnal hypoglycemia & c46 & High time in range \\
c21 & Somogyi effect & c47 & Stable postprandial control \\
c22 & Excessive bolus dose & c48 & Stable nocturnal control \\
c23 & Rebound hyperglycemia & c49 & Zero hypoglycemia events \\
c24 & Rapid postprandial decline & c50 & Effective basal action \\
c25 & Negative postprandial response & c51 & Appropriate dietary combination \\
c26 & Severe preprandial hypoglycemia & c52 & Sufficient pre-meal wait \\
\bottomrule
\end{tabular}
\end{table}

\begin{table}[!htbp]
\caption{Mapping of indexed recommendation concepts used in the recommendation-concept accuracy analysis.}
\label{tab:supp_recommendation_concept_mapping}
\centering
\small
\setlength{\tabcolsep}{6pt}
\renewcommand{\arraystretch}{1.12}
\begin{tabular}{@{}p{1.4cm}p{10.8cm}@{}}
\toprule
\textbf{Label} & \textbf{Recommendation concept} \\
\midrule
r1  & Calibrate glucose monitoring device \\
r2  & Reduce basal insulin \\
r3  & Increase basal insulin dose \\
r4  & Reduce pre-breakfast insulin \\
r5  & Regulate rescue carbohydrate intake \\
r6  & Increase pre-breakfast bolus \\
r7  & Increase pre-dinner bolus \\
r8  & Increase pre-lunch bolus \\
r9  & Reduce pre-dinner insulin \\
r10 & Reduce pre-lunch insulin \\
r11 & Delay lunch injection \\
r12 & Monitor ketone levels \\
r13 & Delay breakfast injection \\
r14 & Reduce refined carbohydrate intake \\
r15 & Reduce total carbohydrate intake \\
\bottomrule
\end{tabular}
\end{table}

\begin{table}[p]
\caption{Complete vocabulary of glycemic insight concepts in GlucoReason-Bench.}
\label{tab:supp_full_insight_concepts}
\centering
\small
\setlength{\tabcolsep}{6pt}
\renewcommand{\arraystretch}{1.12}
\begin{tabularx}{\linewidth}{@{}>{\raggedright\arraybackslash}X >{\raggedright\arraybackslash}X@{}}
\toprule
\textbf{Glycemic insight concept} & \textbf{Glycemic insight concept} \\
\midrule
Low time in range & Nocturnal hypoglycemia \\
High time in range & Stable nocturnal control \\
High glucose variability & Negative post-breakfast response \\
Severe hypoglycemia burden & Secondary post-breakfast rise \\
Zero hypoglycemia events & Rapid post-breakfast correction \\
Early post-breakfast dip & Negative post-dinner response \\
Rapid post-breakfast decline & Secondary post-dinner rise \\
Early post-dinner dip & Rapid post-dinner correction \\
Rapid post-dinner decline & Negative post-lunch response \\
Early post-lunch dip & Secondary post-lunch rise \\
Rapid post-lunch decline & Rapid post-lunch correction \\
Stable post-breakfast control & Effective hypoglycemia recovery (breakfast) \\
Severe post-breakfast hyperglycemia & Moderate post-breakfast peak \\
Delayed post-breakfast hyperglycemia & Normal pre-breakfast glucose \\
Post-breakfast hypoglycemia & Persistent post-breakfast hyperglycemia \\
Stable post-dinner control & Effective hypoglycemia recovery (dinner) \\
Severe post-dinner hyperglycemia & Moderate post-dinner peak \\
Delayed post-dinner hyperglycemia & Normal pre-dinner glucose \\
Post-dinner hypoglycemia & Persistent post-dinner hyperglycemia \\
Stable post-lunch control & Effective hypoglycemia recovery (lunch) \\
Severe post-lunch hyperglycemia & Moderate post-lunch peak \\
Delayed post-lunch hyperglycemia & Normal pre-lunch glucose \\
Post-lunch hypoglycemia & Persistent post-lunch hyperglycemia \\
Pre-breakfast hyperglycemia & Nocturnal progressive hyperglycemia \\
Severe pre-breakfast hypoglycemia & Dawn phenomenon \\
Pre-dinner hyperglycemia & Rebound hyperglycemia \\
Severe pre-dinner hypoglycemia & Effective basal action \\
Pre-lunch hyperglycemia & Significant snack excursion \\
Severe pre-lunch hypoglycemia & Significant hypoglycemia event \\
Nocturnal hyperglycemia &  \\
\bottomrule
\end{tabularx}
\end{table}

\begin{table}[p]
\caption{Complete vocabulary of etiology concepts in GlucoReason-Bench.}
\label{tab:supp_full_etiology_concepts}
\centering
\small
\setlength{\tabcolsep}{6pt}
\renewcommand{\arraystretch}{1.12}
\begin{tabularx}{\linewidth}{@{}>{\raggedright\arraybackslash}X >{\raggedright\arraybackslash}X@{}}
\toprule
\textbf{Etiology concept} & \textbf{Etiology concept} \\
\midrule
Insufficient basal insulin & Sufficient pre-meal wait (lunch) \\
Optimal basal setting & Slow-acting insulin profile (lunch) \\
Excessive bolus dose (breakfast) & Unsafe injection context (breakfast) \\
Insufficient bolus dose (breakfast) & Insulin stacking risk (breakfast) \\
Optimal bolus dose (breakfast) & Unsafe injection context (dinner) \\
Excessive bolus dose (dinner) & Insulin stacking risk (dinner) \\
Insufficient bolus dose (dinner) & Unsafe injection context (lunch) \\
Optimal bolus dose (dinner) & Insulin stacking risk (lunch) \\
Excessive bolus dose (lunch) & Excessive basal insulin \\
Insufficient bolus dose (lunch) & Protective basal suspension \\
Optimal bolus dose (lunch) & Somogyi effect \\
Effective correction intervention (breakfast) & High-glycemic-index impact (breakfast) \\
Insufficient correction dose (breakfast) & Hypoglycemia overcorrection (breakfast) \\
Effective correction intervention (dinner) & Excessive correction dose (breakfast) \\
Insufficient correction dose (dinner) & High-glycemic-index impact (dinner) \\
Effective correction intervention (lunch) & Hypoglycemia overcorrection (dinner) \\
Insufficient correction dose (lunch) & Excessive correction dose (dinner) \\
Appropriate dietary combination (breakfast) & High-glycemic-index impact (lunch) \\
High-fat/high-protein delay (breakfast) & Hypoglycemia overcorrection (lunch) \\
High carbohydrate load (breakfast) & Excessive correction dose (lunch) \\
Appropriate dietary combination (dinner) & Premature bolus timing (breakfast) \\
High-fat/high-protein delay (dinner) & Premature bolus timing (dinner) \\
High carbohydrate load (dinner) & Premature bolus timing (lunch) \\
Appropriate dietary combination (lunch) & Missed breakfast bolus \\
High-fat/high-protein delay (lunch) & Missing correction component (breakfast) \\
High carbohydrate load (lunch) & Missed dinner bolus \\
Sufficient pre-meal wait (breakfast) & Missing correction component (dinner) \\
Slow-acting insulin profile (breakfast) & Missed lunch bolus \\
Sufficient pre-meal wait (dinner) & Missing correction component (lunch) \\
Slow-acting insulin profile (dinner) &  \\
\bottomrule
\end{tabularx}
\end{table}

\subsection{Construction of insight and etiology prediction tasks}
\label{sec:supp_concept_group_construction}

\paragraph{Clinical concept group development.}
Gemini-3-Pro was used to explore candidate collections of
clinically related insight and etiology concepts across the
source records of all 12 ShanghaiT1DM participants
(98 patient-days). Clinicians subsequently reviewed the
candidate concept groups, refined their composition according
to clinical relevance and semantic relationships, and
determined the final group definitions. A concept vocabulary
specifies the individual clinical concepts that can be
annotated; a concept group specifies the set of concepts
jointly presented to the model in a single prediction task.
In contrast, the indexed concept families in Supplementary
Table~\ref{tab:supp_concept_family_mapping} aggregate clinically
corresponding concepts for the prediction-bias analysis,
including meal-specific variants of the same finding or
contributing factor.

\paragraph{Group templates and meal-specific expansion.}
The concept groups were organized around clinical meaning and temporal context. A group template is a shared semantic grouping (stored as \texttt{family} in the released data). Meal-specific templates are instantiated separately for breakfast, lunch, and dinner; non-meal-specific templates are evaluated at the patient-day level. This yields 9 insight templates (19 distinct instantiated groups) and 10 etiology templates (26 distinct instantiated groups). The complete mapping is given in Supplementary Tables~\ref{tab:supp_insight_group_mapping} and~\ref{tab:supp_etiology_group_mapping}. The 59 insight and 59 etiology concept keys are each assigned to exactly one instantiated group within their respective task dimension. Each group has a fixed concept set across patient-day records. The mapping tables pair the key patterns with English clinical names; for meal-specific entries, the name is interpreted in the corresponding breakfast, lunch, or dinner context. The released prompts contain each exact key, its Chinese clinical name, and its definition.

\paragraph{Frequency-based and clinician-informed stratification.}
After concept groups had been defined and clinical annotation completed, their empirical occurrence frequencies were computed over all 98 patient-days, including records subsequently assigned to the held-out test partition. A group was counted as present in a task instance if at least one of its constituent concepts received a clinician-annotated label of 1 or 2; multiple nonzero labels in the same instance counted as one occurrence. Occurrence frequency was defined as the number of such instances. Frequency ranking was performed separately for insight and etiology. The upper 50\% of the frequency ranking served as an initial reference for stratification; clinicians subsequently reviewed and adjusted the assignments in light of clinical importance. Groups not assigned to Essential were classified as Notable. The resulting stratification combines empirical occurrence frequencies with clinical judgment, enabling separate evaluation of concept groups with different occurrence profiles and clinical characteristics. The resulting group assignments are recorded in Supplementary Tables~\ref{tab:supp_insight_group_mapping} and~\ref{tab:supp_etiology_group_mapping}. Benchmark-wide concept development and stratification were distinct from the patient-level separation of examples for model training and held-out evaluation.

\paragraph{Task instance construction.}
For each patient-day, the predefined insight and etiology group templates were traversed, with meal-specific tasks instantiated for the corresponding meal contexts. An instance pairs the structured patient-day record with a specified concept group and the clinician-annotated ordinal labels of all its concepts. All-zero label instances are retained, enabling evaluation of the absence as well as the presence of clinical concepts. No additional random sampling, downsampling, repeated sampling, or label-based filtering was applied in constructing these concept prediction tasks. The released dataset contains all 1,862 possible insight instances (98 patient-days $\times$ 19 groups) and 2,529 observed etiology instances out of 2,548 possible patient-day--group combinations (98 $\times$ 26). Together with 315 recommendation instances, the observed insight and etiology instances constitute the 4,706-task benchmark.

The prompt variable \texttt{group\_name} is the instantiated group name in the mapping tables, and \texttt{concepts} contains all its constituent keys, clinical names and definitions. Across the 4,391 released insight and etiology instances, the concept keys listed in the user prompt exactly match the keys in the reference label object. The original prompt templates are provided in Supplementary Section~\ref{sec:supp_05}.

\clearpage
\begingroup
\scriptsize
\setlength{\tabcolsep}{3pt}
\renewcommand{\arraystretch}{1.10}
\begin{xltabular}{\linewidth}{@{}>{\raggedright\arraybackslash}p{0.21\linewidth} >{\raggedright\arraybackslash}p{0.12\linewidth} >{\raggedright\arraybackslash}X >{\raggedright\arraybackslash}p{0.23\linewidth} r@{}}
\caption{Complete concept-group mapping for insight prediction. For meal-specific templates, the exact instantiated group name is the listed template followed by \texttt{ (\{M\})}, where \texttt{\{M\}} is replaced by \texttt{Breakfast}, \texttt{Lunch}, or \texttt{Dinner}; replace the same placeholder in every concept key. Day-level templates use the listed name and keys without expansion. Clinical names in meal-specific rows refer to the corresponding meal. The last column reports the number of released instances with at least one nonzero reference label over the total number of instances for the template, pooled over meals where applicable.}\label{tab:supp_insight_group_mapping}\\
\toprule
\textbf{Group template} & \textbf{Subset / scope} & \textbf{Concept key pattern} & \textbf{Clinical name} & \textbf{Present / total} \\
\midrule
\endfirsthead
\multicolumn{5}{l}{\small\tablename~\thetable{} (continued)}\\
\toprule
\textbf{Group template} & \textbf{Subset / scope} & \textbf{Concept key pattern} & \textbf{Clinical name} & \textbf{Present / total} \\
\midrule
\endhead
\midrule
\multicolumn{5}{r}{\scriptsize Continued on next page}\\
\endfoot
\bottomrule
\endlastfoot

Global-\allowbreak{}Glycemic-\allowbreak{}Control & Essential\newline Day & \texttt{Low\_\allowbreak{}Time\_\allowbreak{}In\_\allowbreak{}Range} & Low time in range & 98/98 \\
 &  & \texttt{High\_\allowbreak{}Time\_\allowbreak{}In\_\allowbreak{}Range} & High time in range &  \\
 &  & \texttt{High\_\allowbreak{}Glucose\_\allowbreak{}Variability} & High glucose variability &  \\
 &  & \texttt{Severe\_\allowbreak{}Hypoglycemia\_\allowbreak{}Burden} & Severe hypoglycemia burden &  \\
 &  & \texttt{Zero\_\allowbreak{}Hypoglycemia\_\allowbreak{}Events} & Zero hypoglycemia events &  \\
\addlinespace[2pt]
Meal-\allowbreak{}Early-\allowbreak{}Mismatch-\allowbreak{}Signals & Essential\newline Meal & \texttt{Early\_\allowbreak{}Post\_\allowbreak{}\{M\}\_\allowbreak{}Dip} & Early post-meal dip & 169/294 \\
 &  & \texttt{Rapid\_\allowbreak{}Post\_\allowbreak{}\{M\}\_\allowbreak{}Decline} & Rapid post-meal decline &  \\
\addlinespace[2pt]
Meal-\allowbreak{}Postprandial-\allowbreak{}Major-\allowbreak{}Pattern & Essential\newline Meal & \texttt{Stable\_\allowbreak{}Post\_\allowbreak{}\{M\}\_\allowbreak{}Control} & Stable post-meal control & 272/294 \\
 &  & \texttt{Severe\_\allowbreak{}Post\_\allowbreak{}\{M\}\_\allowbreak{}Hyperglycemia} & Severe post-meal hyperglycemia &  \\
 &  & \texttt{Delayed\_\allowbreak{}Post\_\allowbreak{}\{M\}\_\allowbreak{}Hyperglycemia} & Delayed post-meal hyperglycemia &  \\
 &  & \texttt{Post\_\allowbreak{}\{M\}\_\allowbreak{}Hypoglycemia} & Post-meal hypoglycemia &  \\
\addlinespace[2pt]
Meal-\allowbreak{}Premeal-\allowbreak{}Major-\allowbreak{}State & Essential\newline Meal & \texttt{Pre\_\allowbreak{}\{M\}\_\allowbreak{}Hyperglycemia} & Pre-meal hyperglycemia & 190/294 \\
 &  & \texttt{Severe\_\allowbreak{}Pre\_\allowbreak{}\{M\}\_\allowbreak{}Hypoglycemia} & Severe pre-meal hypoglycemia &  \\
\addlinespace[2pt]
Nocturnal-\allowbreak{}Major-\allowbreak{}State & Essential\newline Day & \texttt{Nocturnal\_\allowbreak{}Hyperglycemia} & Nocturnal hyperglycemia & 97/98 \\
 &  & \texttt{Nocturnal\_\allowbreak{}Hypoglycemia} & Nocturnal hypoglycemia &  \\
 &  & \texttt{Stable\_\allowbreak{}Nocturnal\_\allowbreak{}Control} & Stable nocturnal control &  \\
\addlinespace[2pt]
Meal-\allowbreak{}Refined-\allowbreak{}Curve-\allowbreak{}Shape & Notable\newline Meal & \texttt{Negative\_\allowbreak{}Post\_\allowbreak{}\{M\}\_\allowbreak{}Response} & Negative post-meal response & 134/294 \\
 &  & \texttt{Secondary\_\allowbreak{}Post\_\allowbreak{}\{M\}\_\allowbreak{}Rise} & Secondary post-meal rise &  \\
 &  & \texttt{Rapid\_\allowbreak{}Correction\_\allowbreak{}Post\_\allowbreak{}\{M\}} & Rapid post-meal correction &  \\
\addlinespace[2pt]
Meal-\allowbreak{}Soft-\allowbreak{}Positive-\allowbreak{}Patterns & Notable\newline Meal & \texttt{Effective\_\allowbreak{}Hypoglycemia\_\allowbreak{}Recovery\_\allowbreak{}\{M\}} & Effective hypoglycemia recovery & 244/294 \\
 &  & \texttt{Moderate\_\allowbreak{}Post\_\allowbreak{}\{M\}\_\allowbreak{}Peak} & Moderate post-meal peak &  \\
 &  & \texttt{Normal\_\allowbreak{}Pre\_\allowbreak{}\{M\}\_\allowbreak{}Glucose} & Normal pre-meal glucose &  \\
 &  & \texttt{Persistent\_\allowbreak{}Post\_\allowbreak{}\{M\}\_\allowbreak{}Hyperglycemia} & Persistent post-meal hyperglycemia &  \\
\addlinespace[2pt]
Nocturnal-\allowbreak{}Nuanced-\allowbreak{}Phenotypes & Notable\newline Day & \texttt{Nocturnal\_\allowbreak{}Progressive\_\allowbreak{}Hyperglycemia} & Nocturnal progressive hyperglycemia & 84/98 \\
 &  & \texttt{Dawn\_\allowbreak{}Phenomenon} & Dawn phenomenon &  \\
 &  & \texttt{Rebound\_\allowbreak{}Hyperglycemia} & Rebound hyperglycemia &  \\
 &  & \texttt{Effective\_\allowbreak{}Basal\_\allowbreak{}Action} & Effective basal action &  \\
\addlinespace[2pt]
Other-\allowbreak{}Glycemic-\allowbreak{}Events & Notable\newline Day & \texttt{Significant\_\allowbreak{}Snack\_\allowbreak{}Excursion} & Significant snack excursion & 56/98 \\
 &  & \texttt{Significant\_\allowbreak{}Hypoglycemia\_\allowbreak{}Event} & Significant hypoglycemia event &  \\
\addlinespace[2pt]

\end{xltabular}
\endgroup

\clearpage
\begingroup
\scriptsize
\setlength{\tabcolsep}{3pt}
\renewcommand{\arraystretch}{1.10}
\begin{xltabular}{\linewidth}{@{}>{\raggedright\arraybackslash}p{0.21\linewidth} >{\raggedright\arraybackslash}p{0.12\linewidth} >{\raggedright\arraybackslash}X >{\raggedright\arraybackslash}p{0.23\linewidth} r@{}}
\caption{Complete concept-group mapping for etiology prediction. For meal-specific templates, the exact instantiated group name is the listed template followed by \texttt{ (\{M\})}, where \texttt{\{M\}} is replaced by \texttt{Breakfast}, \texttt{Lunch}, or \texttt{Dinner}; replace the same placeholder in every concept key. Day-level templates use the listed name and keys without expansion. Clinical names in meal-specific rows refer to the corresponding meal. The last column reports the number of released instances with at least one nonzero reference label over the total number of instances for the template, pooled over meals where applicable.}\label{tab:supp_etiology_group_mapping}\\
\toprule
\textbf{Group template} & \textbf{Subset / scope} & \textbf{Concept key pattern} & \textbf{Clinical name} & \textbf{Present / total} \\
\midrule
\endfirsthead
\multicolumn{5}{l}{\small\tablename~\thetable{} (continued)}\\
\toprule
\textbf{Group template} & \textbf{Subset / scope} & \textbf{Concept key pattern} & \textbf{Clinical name} & \textbf{Present / total} \\
\midrule
\endhead
\midrule
\multicolumn{5}{r}{\scriptsize Continued on next page}\\
\endfoot
\bottomrule
\endlastfoot

Basal-\allowbreak{}Adequacy & Essential\newline Day & \texttt{Insufficient\_\allowbreak{}Basal\_\allowbreak{}Insulin} & Insufficient basal insulin & 82/97 \\
 &  & \texttt{Optimal\_\allowbreak{}Basal\_\allowbreak{}Setting} & Optimal basal setting &  \\
\addlinespace[2pt]
Meal-\allowbreak{}Bolus-\allowbreak{}Dose-\allowbreak{}Judgment & Essential\newline Meal & \texttt{Excessive\_\allowbreak{}Bolus\_\allowbreak{}Dose\_\allowbreak{}\{M\}} & Excessive bolus dose & 279/291 \\
 &  & \texttt{Insufficient\_\allowbreak{}Bolus\_\allowbreak{}Dose\_\allowbreak{}\{M\}} & Insufficient bolus dose &  \\
 &  & \texttt{Optimal\_\allowbreak{}Bolus\_\allowbreak{}Dose\_\allowbreak{}\{M\}} & Optimal bolus dose &  \\
\addlinespace[2pt]
Meal-\allowbreak{}Correction-\allowbreak{}Response & Essential\newline Meal & \texttt{Effective\_\allowbreak{}Correction\_\allowbreak{}Intervention\_\allowbreak{}\{M\}} & Effective correction intervention & 115/291 \\
 &  & \texttt{Insufficient\_\allowbreak{}Correction\_\allowbreak{}Dose\_\allowbreak{}\{M\}} & Insufficient correction dose &  \\
\addlinespace[2pt]
Meal-\allowbreak{}Diet-\allowbreak{}Composition & Essential\newline Meal & \texttt{Appropriate\_\allowbreak{}Dietary\_\allowbreak{}Combination\_\allowbreak{}\{M\}} & Appropriate dietary combination & 270/293 \\
 &  & \texttt{High\_\allowbreak{}Fat\_\allowbreak{}Protein\_\allowbreak{}Delay\_\allowbreak{}\{M\}} & High-fat/high-protein delay &  \\
 &  & \texttt{High\_\allowbreak{}Carb\_\allowbreak{}Load\_\allowbreak{}\{M\}} & High carbohydrate load &  \\
\addlinespace[2pt]
Meal-\allowbreak{}Insulin-\allowbreak{}PK-\allowbreak{}and-\allowbreak{}Timing & Essential\newline Meal & \texttt{Sufficient\_\allowbreak{}Pre\_\allowbreak{}Meal\_\allowbreak{}Wait\_\allowbreak{}\{M\}} & Sufficient pre-meal wait & 281/294 \\
 &  & \texttt{Slow\_\allowbreak{}Acting\_\allowbreak{}Insulin\_\allowbreak{}Profile\_\allowbreak{}\{M\}} & Slow-acting insulin profile &  \\
\addlinespace[2pt]
Meal-\allowbreak{}Safety-\allowbreak{}Risk & Essential\newline Meal & \texttt{Unsafe\_\allowbreak{}Injection\_\allowbreak{}Context\_\allowbreak{}\{M\}} & Unsafe injection context & 66/291 \\
 &  & \texttt{Insulin\_\allowbreak{}Stacking\_\allowbreak{}Risk\_\allowbreak{}\{M\}} & Insulin stacking risk &  \\
\addlinespace[2pt]
Basal-\allowbreak{}Complex-\allowbreak{}Mechanisms & Notable\newline Day & \texttt{Excessive\_\allowbreak{}Basal\_\allowbreak{}Insulin} & Excessive basal insulin & 31/96 \\
 &  & \texttt{Protective\_\allowbreak{}Basal\_\allowbreak{}Suspension} & Protective basal suspension &  \\
 &  & \texttt{Somogyi\_\allowbreak{}Effect} & Somogyi effect &  \\
\addlinespace[2pt]
Meal-\allowbreak{}Fine-\allowbreak{}Grained-\allowbreak{}Diet-\allowbreak{}and-\allowbreak{}Correction & Notable\newline Meal & \texttt{High\_\allowbreak{}Glycemic\_\allowbreak{}Index\_\allowbreak{}Impact\_\allowbreak{}\{M\}} & High-glycemic-index impact & 56/291 \\
 &  & \texttt{Hypo\_\allowbreak{}Overcorrection\_\allowbreak{}\{M\}} & Hypoglycemia overcorrection &  \\
 &  & \texttt{Excessive\_\allowbreak{}Correction\_\allowbreak{}Dose\_\allowbreak{}\{M\}} & Excessive correction dose &  \\
\addlinespace[2pt]
Meal-\allowbreak{}Fine-\allowbreak{}Grained-\allowbreak{}Timing & Notable\newline Meal & \texttt{Premature\_\allowbreak{}Bolus\_\allowbreak{}Timing\_\allowbreak{}\{M\}} & Premature bolus timing & 4/294 \\
\addlinespace[2pt]
Meal-\allowbreak{}Missed-\allowbreak{}or-\allowbreak{}Missing & Notable\newline Meal & \texttt{Missed\_\allowbreak{}\{M\}\_\allowbreak{}Bolus} & Missed meal bolus & 77/291 \\
 &  & \texttt{Missing\_\allowbreak{}Correction\_\allowbreak{}Component\_\allowbreak{}\{M\}} & Missing correction component &  \\
\addlinespace[2pt]

\end{xltabular}
\endgroup

\subsection{Concept group statistics and representative instances}

Supplementary Table~\ref{tab:supp_group_statistics} reports the number of instances, group counts and group sizes in the four concept prediction subsets. The 4,391 instances contain 11,517 concept-label entries in total (8,122 with label 0, 1,107 with label 1, and 2,288 with label 2). The corresponding counts of labels 0, 1 and 2 were (1,929, 356, 851) for Essential Insight, (1,843, 289, 514) for Notable Insight, (2,497, 362, 839) for Essential Etiology, and (1,853, 100, 84) for Notable Etiology. These counts refer to label entries in insight and etiology task instances and exclude recommendation tasks. Of these instances, 1,786 contain only zero-valued labels. The distribution of group sizes (number of instances with 1, 2, 3, 4 and 5 concepts, respectively) is $(0,588,98,294,98)$ for Essential Insight, $(0,98,294,392,0)$ for Notable Insight, $(0,973,584,0,0)$ for Essential Etiology, and $(294,291,387,0,0)$ for Notable Etiology.

\begin{table}[htbp]
\centering
\caption{Concept group statistics for insight and etiology prediction tasks. Groups are distinct instantiated group names, including meal-specific variants. Group size is the number of concept keys per released instance; SD is the sample standard deviation and IQR denotes the first and third quartiles. Label entries count the reference labels across instances.}
\label{tab:supp_group_statistics}
\small
\setlength{\tabcolsep}{3pt}
\begin{tabularx}{\linewidth}{@{}>{\raggedright\arraybackslash}X r r r r r r@{}}
\toprule
\textbf{Subset} & \textbf{Instances} & \textbf{Groups} & \makecell{\textbf{Mean} $\pm$ \textbf{SD}} & \makecell{\textbf{Median}\\\textbf{(Q1--Q3)}} & \textbf{Min--max} & \makecell{\textbf{Label}\\\textbf{entries}} \\
\midrule
Essential Insight & 1,078 & 11 & $2.91\pm1.08$ & 2 (2--4) & 2--5 & 3,136 \\
Notable Insight & 784 & 8 & $3.38\pm0.70$ & 3.5 (3--4) & 2--4 & 2,646 \\
Essential Etiology & 1,557 & 16 & $2.38\pm0.48$ & 2 (2--3) & 2--3 & 3,698 \\
Notable Etiology & 972 & 10 & $2.10\pm0.83$ & 2 (1--3) & 1--3 & 2,037 \\
\midrule
\textbf{Total} & \textbf{4,391} & \textbf{45} & $2.62\pm0.90$ & 2 (2--3) & 1--5 & \textbf{11,517} \\
\bottomrule
\end{tabularx}
\end{table}

\paragraph{Representative task instances.}
The following two examples are extracted from the released benchmark and use the same de-identified patient-day, denoted Example A here. The clinical context is abbreviated and translated into English; the group names, concept keys and reference labels are unchanged. The actual model input contains a system message defining the role and ordinal scoring scheme, a user message with the structured patient-day record and the full concept descriptions, and an assistant JSON prefix. The reference label object is used for evaluation and is not supplied as part of the model input.

\begin{quote}
\small
\textbf{Example A: Essential Insight.} The patient-day record reports a time in range of 32.0\% (10.0\% using corrected glucose values), time below 70 mg/dL of 0.0\%, and mean glucose of 193.7 mg/dL (271 mg/dL using corrected values). The group name is \texttt{Global-Glycemic-Control}. The reference JSON keys and labels are:

\begin{verbatim}
{
  "Low_Time_In_Range": 2,
  "High_Time_In_Range": 0,
  "High_Glucose_Variability": 1,
  "Severe_Hypoglycemia_Burden": 0,
  "Zero_Hypoglycemia_Events": 2
}
\end{verbatim}
\end{quote}

\begin{quote}
\small
\textbf{Example A: Essential Etiology.} The same record includes persistent elevated glucose and time-stamped basal insulin administration, including periods with a recorded basal rate of 0 IU/h. The group name is \texttt{Basal-Adequacy}. The reference JSON keys and labels are:

\begin{verbatim}
{
  "Insufficient_Basal_Insulin": 2,
  "Optimal_Basal_Setting": 0
}
\end{verbatim}
\end{quote}

\section{Construction of recommendation datasets}
\label{sec:supp_03}

The recommendation tasks evaluated the ability to identify relevant patient-specific management actions from predefined candidates based on the available clinical evidence. Whereas the insight and etiology tasks evaluated intermediate clinical judgments, the recommendation tasks assessed the management recommendations supported by those judgments. We constructed two complementary datasets: Recommendation Selection, formulated as a one-vs-N selection task, and Recommendation Prioritization, formulated as a top-5 ranking task.

The recommendation concept space contained 22 actionable recommendation concepts organized into 9 clinical intent groups. These groups covered basal insulin adjustment, meal bolus adjustment, injection timing optimization, carbohydrate management, dietary structure, acute glycemic fluctuation management, monitoring, and medication-regimen modification. Several recommendation concepts were meal-specific and had breakfast, lunch, and dinner variants, enabling the task to test whether models could distinguish clinically similar interventions across different meal contexts.

Both recommendation tasks were derived from the same
clinician-annotated recommendation sets established through
the independent annotation and consensus process described
in Section~\ref{sec:benchmark_construction}.

\begin{table}[!htbp]
\caption{Recommendation concept groups used for recommendation dataset construction.}
\label{tab:supp_recommendation_groups}
\centering
\small
\setlength{\tabcolsep}{5pt}
\renewcommand{\arraystretch}{1.12}

\begin{tabular}{
    @{}
    >{\centering\arraybackslash}p{1.2cm}
    >{\raggedright\arraybackslash}p{4.2cm}
    >{\raggedright\arraybackslash}p{8.0cm}
    @{}
}
\toprule
\textbf{Group}
& \textbf{Clinical intent}
& \textbf{Recommendation concepts} \\
\midrule

1
& Basal insulin dose adjustment
& Increase basal insulin dose; reduce basal insulin \\

2
& Meal bolus dose increase
& Increase pre-breakfast bolus; increase pre-lunch bolus; increase pre-dinner bolus \\

3
& Meal bolus dose reduction
& Reduce pre-breakfast insulin; reduce pre-lunch insulin; reduce pre-dinner insulin \\

4
& Meal insulin injection timing optimization
& Advance breakfast injection; advance lunch injection; advance dinner injection; delay breakfast injection; delay lunch injection; delay dinner injection \\

5
& Carbohydrate intake management
& Reduce total carbohydrate intake; reduce refined carbohydrate intake \\

6
& Dietary structure and nutritional support
& Increase dietary protein intake \\

7
& Acute glycemic fluctuation intervention
& Regulate rescue carbohydrate intake; administer correction bolus \\

8
& Daily monitoring and device management
& Calibrate glucose monitoring device; monitor ketone levels \\

9
& Medication regimen and insulin type modification
& Switch to rapid-acting insulin \\
\bottomrule
\end{tabular}
\end{table}

For Recommendation Selection, each sample was generated from one clinician-annotated positive recommendation. The model was given the patient-day clinical record and a candidate set containing one positive recommendation and multiple clinically plausible distractors. Negative candidates were sampled using two strategies. First, for meal-specific concepts, the corresponding sibling concepts from other meals were included when they were annotated as negative. For example, if the positive recommendation was to increase the pre-breakfast bolus, the lunch and dinner variants were preferentially included as distractors when applicable. Second, one negative concept was sampled from each clinical intent group whenever available. This design evaluates whether models can distinguish clinically relevant interventions in the appropriate meal context from plausible alternatives with similar clinical intent.

For Recommendation Prioritization, each patient-day generated one ranking sample. The model was given the same patient-day information and the full set of 22 recommendation concepts, and was asked to select the top five most important recommendations in descending priority. The clinician-annotated positive recommendations for that patient-day constituted an unordered reference set. This task evaluated whether models could recover multiple clinically relevant interventions and place relevant recommendations at higher ranks, rather than reproduce a clinician-specified ordering of clinical priorities.

The final recommendation dataset contained 315 samples from 98 patient-days across 12 patients. Recommendation Selection contained 217 one-vs-N selection samples, and Recommendation Prioritization contained 98 top-5 ranking samples. The two datasets used the same 22 recommendation concepts but differed in candidate construction, output format, and evaluation objective.

Across the 217 selection instances, candidate sets contained 9--12 concepts, yielding 2,193 candidate entries (217 positive and 1,976 negative entries). Across the 98 prioritization instances, the 22 candidates per instance yielded 2,156 candidate entries (217 positive and 1,939 negative entries); four instances had an empty reference set. At the patient-day level, the positive concepts represented in the selection instances matched the reference sets in the prioritization instances. Together with the 11,517 insight and etiology label entries (Supplementary Section~\ref{sec:supp_02}), these 4,349 recommendation candidate entries yielded 15,866 task-level concept entries across the six benchmark subsets. This count refers to concept occurrences within evaluation instances, including both reference-positive and reference-negative recommendation candidates, rather than to the number of independent clinician annotation decisions.

\begin{table}[!htbp]
\caption{Summary statistics of the recommendation datasets.}
\label{tab:supp_recommendation_statistics}
\centering
\small
\setlength{\tabcolsep}{6pt}
\renewcommand{\arraystretch}{1.12}
\begin{tabular}{@{}p{6.0cm}p{4.0cm}@{}}
\toprule
\textbf{Item} & \textbf{Number} \\
\midrule
Patients & 12 \\
Patient-days & 98 \\
Recommendation Selection samples & 217 \\
Recommendation Prioritization samples & 98 \\
Total recommendation samples & 315 \\
Candidate recommendation concepts & 22 \\
Clinical intent groups & 9 \\
\bottomrule
\end{tabular}
\end{table}

\section{Model list and deployment details}
\label{sec:supp_04}

We evaluated three categories of models: frontier general-purpose LLMs, lightweight LLMs, and time-series foundation models. Frontier LLMs were included to estimate the capability boundary of current general-purpose models, whereas lightweight LLMs were included to assess the performance of more deployable model scales. Because CGM data are intrinsically temporal, time-series foundation models were also included to test whether temporal representation learning alone could support clinical reasoning over glucose-management records.

All models were evaluated using the same task-specific prompts, structured patient profiles, candidate concept sets, and output requirements whenever applicable. API-based models were accessed through their official service interfaces. Locally deployed open-source models and time-series foundation models were served using the vLLM inference framework on an 8-card NVIDIA H20 GPU server.

\begin{table}[!htbp]
\caption{Model list and deployment settings.}
\label{tab:supp_model_list}
\centering
\small
\setlength{\tabcolsep}{3pt}
\renewcommand{\arraystretch}{1.12}

\begin{tabularx}{\linewidth}{
    @{}
    >{\raggedright\arraybackslash}p{2.55cm}
    >{\raggedright\arraybackslash}X
    >{\raggedright\arraybackslash}X
    >{\centering\arraybackslash}p{1.35cm}
    >{\raggedright\arraybackslash}p{1.75cm}
    >{\raggedright\arraybackslash}p{1.65cm}
    @{}
}
\toprule
\textbf{Model}
& \makecell[c]{\textbf{Model}\\\textbf{category}}
& \makecell[c]{\textbf{Parameter}\\\textbf{scale}}
& \makecell[c]{\textbf{Deploy-}\\\textbf{ment}}
& \makecell[c]{\textbf{Inference}\\\textbf{framework}} \\
\midrule

Gemini-3.1-Pro
& Frontier LLM
& --
& API
& Official API \\

Qwen3.5-397B
& Frontier LLM
& 397B total / 17B active
& API
& Official API\\

GPT-5.4
& Frontier LLM
& --
& API
& Official API\\

DeepSeek-R1
& Frontier LLM
& 671B total / 37B active
& API
& Official API\\

Kimi-k2.5
& Frontier LLM
& 1T total / 32B active
& API
& Official API\\

DeepSeek-V3.2
& Frontier LLM
& 671B total / 37B active
& API
& Official API\\

Qwen3.5-27B
& Lightweight LLM
& 27B
& Local
& vLLM\\

Gemini-Flash-Lite
& Lightweight LLM
& --
& API
& Official API\\

GPT-5.4-Mini
& Lightweight LLM
& --
& API
& Official API\\

LLaMA-3.3-70B
& Lightweight LLM
& 70B
& Local
& vLLM\\

TimeOmni-7B
& Time-series foundation model
& 7B
& Local
& vLLM\\

Time-MQA-7B
& Time-series foundation model
& 7B
& Local
& vLLM \\
\bottomrule
\end{tabularx}
\end{table}

\begin{table}[!htbp]
\caption{Shared inference parameters.}
\label{tab:supp_inference_parameters}
\centering
\small
\setlength{\tabcolsep}{6pt}
\renewcommand{\arraystretch}{1.12}
\begin{tabular}{@{}p{5.0cm}p{5.0cm}@{}}
\toprule
\textbf{Parameter} & \textbf{Setting} \\
\midrule
Temperature & 0 \\
Top-p & 0.95 \\
Max tokens & 9,216 \\
Max completion tokens & 4,096 \\
\bottomrule
\end{tabular}
\end{table}

\section{Prompt templates and output formats}
\label{sec:supp_05}

All benchmark tasks were evaluated using fixed prompt templates. Each prompt consisted of a system message that defined the clinical role and output constraints, and a user message that provided the patient record and task-specific candidate concepts or recommendations. The same prompt template was used for all models within each task. For insight and etiology prediction, the \texttt{group\_name} and \texttt{concepts} variables specify the instantiated concept group and its full set of constituent concepts, as defined in Supplementary Section~\ref{sec:supp_02} (Supplementary Tables~\ref{tab:supp_insight_group_mapping} and~\ref{tab:supp_etiology_group_mapping}). For recommendation prediction tasks involving ShanghaiT2DM,
references to T1DM in the system and user messages were
replaced with T2DM, while all other instructions and
output constraints remained unchanged.

\subsection{Insight concept prediction prompt template}

\noindent\textbf{System message.}
\begin{quote}
\small
You are a nutrition specialist analyzing continuous glucose monitoring (CGM) data and clinical records for a patient with Type 1 Diabetes Mellitus (T1DM).

Your task is to evaluate a set of clinical insight concepts based on the patient's daily glucose data. For each concept, assign a score:

0: The patient does not match the concept description.

1: The patient matches the concept description to a mild degree.

2: The patient matches the concept description to a severe/significant degree.

Output ONLY a valid JSON object. Keys are concept\_key strings, values are integers (0, 1, or 2). Do not include any explanation or text outside the JSON.
\end{quote}

\noindent\textbf{User message.}
\begin{quote}
\small
Below is the clinical record and daily glucose monitoring data for a T1DM patient:

\textless patient\_data\textgreater

\{\{patient\_data\}\}

\textless /patient\_data\textgreater

Please evaluate the following concept group: \textbf{\{\{group\_name\}\}}

Each concept is described below with its key, Chinese name, and definition:

\{\{concepts\}\}

For each concept\_key, assign a score (0, 1, or 2) based on the patient data above.
\end{quote}

\noindent\textbf{Required output.} A valid JSON object mapping each concept key to an integer score of 0, 1, or 2.

\subsection{Etiology concept prediction prompt template}

\noindent\textbf{System message.}
\begin{quote}
\small
You are a nutrition specialist analyzing continuous glucose monitoring (CGM) data and clinical records for a patient with Type 1 Diabetes Mellitus (T1DM).

Your task is to evaluate a set of etiology concepts --- potential causes or contributing factors behind the patient's observed glucose patterns. For each concept, assign a score:

0: The concept is not a cause of the patient's observed pattern.

1: The concept is a possible or secondary factor (suspected relevance, or plays only an auxiliary role).

2: The concept is a primary cause (one of the core drivers of the observed problem).

Output ONLY a valid JSON object. Keys are concept\_key strings, values are integers (0, 1, or 2). Do not include any explanation or text outside the JSON.
\end{quote}

\noindent\textbf{User message.}
\begin{quote}
\small
Below is the clinical record and daily glucose monitoring data for a T1DM patient:

\textless patient\_data\textgreater

\{\{patient\_data\}\}

\textless /patient\_data\textgreater

Please evaluate the following etiology concept group: \textbf{\{\{group\_name\}\}}

Each concept is described below with its key, Chinese name, and definition:

\{\{concepts\}\}

For each concept\_key, assign a score (0, 1, or 2) based on the patient data above.
\end{quote}

\noindent\textbf{Required output.} A valid JSON object mapping each etiology concept key to an integer score of 0, 1, or 2.

\subsection{Recommendation Selection prompt template}

\noindent\textbf{System message.}
\begin{quote}
\small
You are a nutrition specialist analyzing continuous glucose monitoring (CGM) data and clinical records for a patient with Type 1 Diabetes Mellitus (T1DM).

You are given a set of candidate clinical recommendations. Exactly ONE of them is the most appropriate priority action for this patient based on the data. Your task is to identify that single best recommendation.

Output ONLY the concept\_key string of the selected recommendation. Do not include any explanation or text outside the concept\_key.
\end{quote}

\noindent\textbf{User message.}
\begin{quote}
\small
Below is the clinical record and daily glucose monitoring data for a T1DM patient:

\textless patient\_data\textgreater

\{\{patient\_data\}\}

\textless /patient\_data\textgreater

From the following candidate recommendations, select the ONE that is the most appropriate priority action for this patient:

\{\{candidates\}\}

Output only the concept\_key of your selected recommendation.
\end{quote}

\noindent\textbf{Required output.} A single recommendation concept key.

\subsection{Recommendation Prioritization prompt template}

\noindent\textbf{System message.}
\begin{quote}
\small
You are a nutrition specialist analyzing continuous glucose monitoring (CGM) data and clinical records for a patient with Type 1 Diabetes Mellitus (T1DM).

You are given the full set of possible clinical recommendations. Your task is to select the top 5 most appropriate priority actions for this patient based on the data.

Output ONLY a valid JSON array containing exactly 5 concept\_key strings, ranked from most to least important. Do not include any explanation or text outside the JSON array.
\end{quote}

\noindent\textbf{User message.}
\begin{quote}
\small
Below is the clinical record and daily glucose monitoring data for a T1DM patient:

\textless patient\_data\textgreater

\{\{patient\_data\}\}

\textless /patient\_data\textgreater

From the following complete set of recommendations, select the TOP 5 most appropriate priority actions for this patient:

\{\{candidates\}\}

Output a JSON array of exactly 5 concept\_keys, ranked from most to least important.
\end{quote}

\noindent\textbf{Required output.} A valid JSON array containing exactly five recommendation concept keys ranked from most to least important.

\section{Evaluation implementation details}
\label{sec:supp_06}

Model outputs were evaluated using a unified evaluation pipeline. The pipeline supported three task types: concept prediction, Recommendation Selection, and Recommendation Prioritization. Concept prediction included Essential Insight, Notable Insight, Essential Etiology, and Notable Etiology. Recommendation Selection was evaluated as a single-choice selection task, whereas Recommendation Prioritization was evaluated as a top-5 ranking task. The evaluation unit and aggregation rule depend on the metric, as specified below.

\begin{table}[!htbp]
\caption{Evaluation tasks and metrics.}
\label{tab:supp_evaluation_tasks_metrics}
\centering
\small
\setlength{\tabcolsep}{5pt}
\renewcommand{\arraystretch}{1.12}
\begin{tabular}{@{}p{3.4cm}p{5.0cm}p{4.6cm}@{}}
\toprule
\textbf{Task type} & \textbf{Subsets} & \textbf{Metrics} \\
\midrule
Concept prediction & Essential Insight, Notable Insight, Essential Etiology, Notable Etiology & Concept accuracy, exact-match accuracy, parse-fail count \\
Recommendation Selection & Recommendation Selection & Single-choice accuracy, parse-fail count \\
Recommendation Prioritization & Recommendation Prioritization & nDCG@5, Recall@5, F1@5, parse-fail count \\
\bottomrule
\end{tabular}
\end{table}

For insight and etiology prediction, each evaluation instance consists of a patient-day record and a specified concept group constructed as described in Supplementary Section~\ref{sec:supp_02}. Model outputs were expected to be JSON objects mapping the predefined concept keys to integer labels (0, 1, or 2). Models were required to predict the label of every concept in the group. Concept accuracy measures the proportion of individual concept labels correctly predicted, whereas exact-match accuracy measures the proportion of instances for which all evaluated concept labels match the clinician annotations. Let $y_{i,c}$ denote the clinician-annotated label for concept $c$ in instance $i$, and let $\hat{y}_{i,c}$ denote the corresponding model prediction. The label-level definition of concept accuracy (micro-average) is:
\begin{equation}
\mathrm{ConceptAcc}
=
\frac{
\sum_{i=1}^{N}
\sum_{c \in C_i}
\mathbb{I}(\hat{y}_{i,c}=y_{i,c})
}{
\sum_{i=1}^{N} |C_i|
}.
\label{eq:supp_concept_acc}
\end{equation}
Here, $C_i$ denotes the set of concept keys in the specified group evaluated for instance $i$, and $N$ denotes the total number of evaluated task instances. Under this definition, each evaluated concept label contributes equally to concept accuracy. Exact-match accuracy instead assigns equal weight to each task instance and requires correct prediction of every label in $C_i$:
\begin{equation}
\mathrm{ExactMatchAcc}
=
\frac{1}{N}
\sum_{i=1}^{N}
\mathbb{I}
\left(
\hat{y}_{i,c}=y_{i,c}
\ \mathrm{for\ all}\ c \in C_i
\right).
\label{eq:supp_exact_match_acc}
\end{equation}
Exact-match accuracy complements concept accuracy by evaluating whether models can correctly assess all concept labels within a specified clinical group, including labels indicating the absence of a finding or contributing factor. This group-level evaluation reflects the clinical need to assess related concepts jointly. Concept group sizes and their distributions are reported in Supplementary Table~\ref{tab:supp_group_statistics}.

Unparseable concept-prediction outputs were counted as incorrect for all reference labels and retained in the denominators of both concept accuracy and exact-match accuracy. Missing reference keys were counted as incorrect, whereas additional keys outside the reference group were ignored.

\paragraph{Exact-match accuracy stratified by concept group size.}
Exact-match accuracy evaluates the ability of models to
jointly assess multiple related clinical concepts, imposing
a more stringent requirement than individual concept
accuracy. To further characterize this capability, we
stratified the 4,391 insight and etiology task instances
by the number of concepts in each group. Exact-match
accuracy was computed separately for each of the 12
baseline models within each subset and group-size stratum
and averaged with equal model weights
(Supplementary Table~\ref{tab:supp_exact_match_group_size}).
Notably, even for groups containing only two concepts,
mean exact-match accuracy ranged from 25.81\% to 50.00\%
across the four subsets. These results highlight the
difficulty current models face in jointly recovering
related clinical concepts, a capability important for
individualized diabetes management in which multiple
glycemic findings and contributing factors may coexist.

\begin{table}[!htbp]
\centering
\caption{Exact-match accuracy stratified by concept group size. Values are mean percentages across the 12 baseline models, with the number of task instances per model in parentheses. Dashes indicate group sizes absent from a subset. Overall scores are calculated across all instances within each subset.}
\label{tab:supp_exact_match_group_size}
\small
\setlength{\tabcolsep}{5pt}
\renewcommand{\arraystretch}{1.12}
\begin{tabular}{@{}lrrrr@{}}
\toprule
\makecell[l]{\textbf{Group}\\\textbf{size}} & \makecell{\textbf{Essential}\\\textbf{Insight}} & \makecell{\textbf{Notable}\\\textbf{Insight}} & \makecell{\textbf{Essential}\\\textbf{Etiology}} & \makecell{\textbf{Notable}\\\textbf{Etiology}} \\
\midrule
1 & -- & -- & -- & 67.63 (294) \\
2 & 43.72 (588) & 50.00 (98) & 25.81 (973) & 42.53 (291) \\
3 & 48.13 (98) & 35.03 (294) & 25.10 (584) & 28.06 (387) \\
4 & 27.07 (294) & 15.01 (392) & -- & -- \\
5 & 24.66 (98) & -- & -- & -- \\
\midrule
\textbf{Overall} & \textbf{37.85} & \textbf{26.89} & \textbf{25.55} & \textbf{44.36} \\
\bottomrule
\end{tabular}
\end{table}

For Recommendation Selection, each model output was expected to be a single recommendation concept key. Let $g_i$ denote the clinician-annotated positive recommendation for sample $i$, and let $\hat{g}_i$ denote the model-selected recommendation. Single-choice accuracy was computed as:
\begin{equation}
\mathrm{Acc}
=
\frac{1}{N}
\sum_{i=1}^{N}
\mathbb{I}(\hat{g}_i=g_i).
\label{eq:supp_rec_core_acc}
\end{equation}
Outputs that could not be matched to a candidate recommendation were counted as incorrect and retained in the evaluation denominator.

For Recommendation Prioritization, model outputs were expected to be JSON arrays containing ranked recommendation concept keys. Evaluation was truncated at the top five outputs. Let $G_i$ denote the unordered set of clinician-annotated positive recommendations for sample $i$, and let $P_i^5$ denote the ordered model-predicted top-five recommendation list. For the recommendation at rank $j$, relevance was defined as $\mathrm{rel}_{ij}=1$ if the predicted recommendation was included in $G_i$, and $\mathrm{rel}_{ij}=0$ otherwise, including positions beyond the length of a shorter prediction list. Ranking quality was evaluated using nDCG@5:
\begin{align}
\mathrm{DCG}_{5}^{(i)}
&=
\sum_{j=1}^{5}
\frac{\mathrm{rel}_{ij}}{\log_{2}(j+1)},
\nonumber \\
\mathrm{nDCG}_{5}^{(i)}
&=
\frac{\mathrm{DCG}_{5}^{(i)}}{\mathrm{IDCG}_{5}^{(i)}} .
\label{eq:supp_ndcg}
\end{align}
Here, the ideal discounted cumulative gain is
\begin{equation}
\mathrm{IDCG}_{5}^{(i)}=\sum_{j=1}^{\min(5,|G_i|)}\frac{1}{\log_2(j+1)}.
\label{eq:supp_idcg}
\end{equation}
When $G_i$ is empty, $\mathrm{IDCG}_{5}^{(i)}=0$ and the implementation assigns zero to nDCG@5. With binary relevance and an unordered reference set, nDCG@5 measures whether clinician-annotated relevant recommendations appear near the top of the predicted list, rather than agreement with a clinician-specified ordering of clinical priorities. The final nDCG@5 was obtained by averaging sample-level values:
\begin{equation}
\mathrm{nDCG}_{5}
=
\frac{1}{N}
\sum_{i=1}^{N}
\mathrm{nDCG}_{5}^{(i)}.
\label{eq:supp_mean_ndcg}
\end{equation}

Let $S_i^5$ denote the set of recommendation keys in the predicted top-five list $P_i^5$. Recall@5, Precision@5, and F1@5 were computed as:
\begin{align}
\mathrm{Recall}_{5}^{(i)}
&=
\frac{|S_i^5 \cap G_i|}{|G_i|},
\nonumber \\
\mathrm{Precision}_{5}^{(i)}
&=
\frac{|S_i^5 \cap G_i|}{5},
\nonumber \\
\mathrm{F1}_{5}^{(i)}
&=
\frac{
2 \cdot \mathrm{Precision}_{5}^{(i)} \cdot \mathrm{Recall}_{5}^{(i)}
}{
\mathrm{Precision}_{5}^{(i)} + \mathrm{Recall}_{5}^{(i)}
}.
\label{eq:supp_recall_precision_f1}
\end{align}
Recall@5 was assigned zero when $G_i$ was empty, and F1@5 was assigned zero when the sum of precision and recall was zero. Precision@5 used a fixed denominator of five, even for shorter prediction lists. The final Recall@5 and F1@5 were obtained by averaging the corresponding sample-level values:
\begin{align}
\mathrm{Recall}_{5}
&=
\frac{1}{N}
\sum_{i=1}^{N}
\mathrm{Recall}_{5}^{(i)},
\nonumber \\
\mathrm{F1}_{5}
&=
\frac{1}{N}
\sum_{i=1}^{N}
\mathrm{F1}_{5}^{(i)}.
\label{eq:supp_mean_recall_f1}
\end{align}
Instances with an empty reference set or an unparseable output were retained in the averaging denominator and assigned zero for nDCG@5, Recall@5, and F1@5.

For ranking-based recommendation evaluation, we further reported an overall score to summarize performance across complementary ranking metrics:
\begin{equation}
\mathrm{OverallScore}
=
w_{\mathrm{nDCG}} \cdot \mathrm{nDCG}_{5}
+
w_{\mathrm{Recall}} \cdot \mathrm{Recall}_{5}
+
w_{\mathrm{F1}} \cdot \mathrm{F1}_{5}.
\label{eq:supp_overall_score}
\end{equation}
The weights were set to $w_{\mathrm{nDCG}}=0.50$, $w_{\mathrm{Recall}}=0.25$, and $w_{\mathrm{F1}}=0.25$. This weighting assigned the largest contribution to nDCG@5 to emphasize placing clinician-annotated relevant recommendations at higher ranks, while Recall@5 and F1@5 captured complementary aspects of recommendation coverage and top-ranked prediction quality. The weighted score summarizes ranking performance only.

\subsection{Concept-specific prediction bias and etiological attribution analysis}

The concept-level analyses in main-text Fig.~\ref{fig:evaluation_cgm_llms}c,d were conducted on the full GlucoReason-Bench dataset using all 12 baseline models, including ten general-purpose LLMs and two time-series foundation models. For each insight or etiology concept, mean prediction bias was defined as the mean difference between the model-predicted ordinal score and its corresponding clinician-annotated score. Positive values indicate overestimation and negative values indicate underestimation. Metrics were calculated separately for each model and subsequently averaged across models with equal weight. The indexed clinical concept families displayed in Fig.~\ref{fig:evaluation_cgm_llms}c, including families that combine meal-specific variants, are defined in Supplementary Table~\ref{tab:supp_concept_family_mapping}. These families serve as analysis categories rather than the concept groups used to construct prediction tasks (Supplementary Section~\ref{sec:supp_02}).

For the meal-level etiological attribution analysis in main-text Fig.~\ref{fig:evaluation_cgm_llms}d, insight and etiology predictions were linked using patient identifiers, dates, and meal periods. High carbohydrate load was considered a false-positive attribution when its reference etiology score was 0 and its predicted score was 1 or 2. False-positive rates were calculated separately for meals with and without clinician-supported severe postprandial hyperglycemia, defined by reference insight scores of at least 1 and 0, respectively.

The analysis additionally examined unsupported high-carbohydrate-load attribution in meals with clinician-supported severe postprandial hyperglycemia and at least one supported non-dietary contributing factor. The five evaluated non-dietary factors were insufficient mealtime insulin, insufficient correction insulin, delayed insulin onset, omission of the hyperglycemia correction component, and missed mealtime insulin administration. A contributing factor was considered supported when its reference etiology score was at least 1.

Paired comparisons of false-positive rates were restricted to the same model and meal, with clinician-supported severe postprandial hyperglycemia, reference etiology scores of 0 for both high carbohydrate load and the comparator concept, and valid predictions for both concepts. Differences were expressed in percentage points as the false-positive rate for high carbohydrate load minus that for the comparator. Confidence intervals were estimated using patient-clustered bootstrap resampling with 2,000 replicates, retaining eligible meals and associated model predictions for each resampled patient. The 95\% confidence intervals corresponded to the 2.5th and 97.5th percentiles of the bootstrap distribution. These analyses were exploratory, without adjustment for multiple comparisons.

\subsection{Concept-specific recommendation performance and bias analysis}

Main-text Fig.~\ref{fig:fig2}a summarizes performance across the Recommendation Selection and Recommendation Prioritization tasks on the full benchmark. For each model, the mean recommendation score is defined as the unweighted average of four metrics:
\begin{equation}
\mathrm{MeanScore}
=
\frac{\mathrm{Acc}+\mathrm{nDCG}_{5}+\mathrm{Recall}_{5}+\mathrm{F1}_{5}}{4},
\label{eq:supp_mean_rec_score}
\end{equation}
where $\mathrm{Acc}$ is Recommendation Selection accuracy and the other three metrics are from Recommendation Prioritization. This cross-task mean score is distinct from the weighted ranking-only score in Eq.~\ref{eq:supp_overall_score}, which is also used for report-level recommendation evaluation.

For the concept-specific selection accuracy in main-text Fig.~\ref{fig:fig2}b, let $S_c$ denote the set of Recommendation Selection instances for which concept $c$ is the clinician-annotated positive recommendation. For a given model $m$ and a concept with at least one such instance, its accuracy is defined as
\begin{equation}
\mathrm{Acc}_{m,c}
=
\frac{\sum_{i\in S_c}\mathbb{I}(\hat{g}_{m,i}=c)}{|S_c|},
\label{eq:supp_concept_selection_acc}
\end{equation}
where $\hat{g}_{m,i}$ is the recommendation selected by model $m$ for instance $i$. The reported concept-specific accuracies were calculated separately for each of the 12 baseline models and then averaged with equal model weight. The indexed recommendation concepts are listed in Supplementary Table~\ref{tab:supp_recommendation_concept_mapping}.

Concept-specific precision and recall in main-text Fig.~\ref{fig:fig2}c were calculated using the top-five predictions from the Recommendation Prioritization task (98 patient-days). For each concept, precision measured the proportion of predictions supported by clinician annotations, whereas recall measured the proportion of reference positives recovered by the model. Metrics were calculated separately for each model and averaged across the 12 baseline models with equal weight.

We applied the fixed recommendation category mapping in Supplementary Table~\ref{tab:supp_contextual_mapping} to the benchmark ranking predictions and clinician reference sets to characterize category-level recommendation bias. Broadly applicable recommendations accounted for 42.7\% of model predictions but only 9.2\% of clinician-annotated reference recommendations. Their false-positive rate was also higher than that of context-dependent recommendations (29.2\% versus 13.0\%). False-positive rates were calculated over patient-day--concept pairs without a corresponding positive reference label within each category. Category composition and false-positive rates were computed separately for each model and averaged across the 12 models with equal weight. The category comparison uses model outputs requested to contain five recommendations and clinician reference sets that can contain fewer than five. Together, the higher representation of broadly applicable concepts and their higher false-positive rate characterize a tendency toward broadly applicable management advice in benchmark recommendation ranking. Complementary analyses of recommendation composition and reference-set relevance in generated reports are presented in Supplementary Section~\ref{sec:supp_contextual_recommendations}.

\section{Glycemic Sequential Concept Reasoning (GSCR) supervision data generation}
\label{sec:supp_07}

GSCR organizes clinical reasoning into three sequential components: Insight CoT, Etiology CoT, and Recommendation CoT. Each component follows a task-specific reasoning procedure in which the model assesses candidate concepts, checks coherence or priority relationships, and refines its judgment. For the Stage-shuffled GSCR ablation, the order of these three complete components was randomized in the training reasoning traces while their reasoning content and internal steps were preserved. The task-specific prompts are reproduced below without altering their original instructions.

Chain-of-thought (CoT) supervision data were generated using task-specific prompt templates. Each template asked a teacher model to analyze patient CGM data and clinical records, produce a structured three-stage reasoning trace, and mark whether the reasoning was high quality. Reference labels were provided only as internal guidance for CoT generation and were explicitly prohibited from being mentioned or revealed in the generated reasoning. The generated output was required to be a JSON object with two keys: \texttt{cot}, containing the three-stage reasoning trace, and \texttt{is\_high\_quality}, indicating whether the reasoning passed quality control. The recommendation CoT generation prompts were shared across T1DM and T2DM training cases.

Across all CoT-generation tasks, glucose interpretation was based primarily on fingerstick-calibrated refined glucose values, defined in the prompt as \texttt{CGM\_refine = CGM + mean(CBG - CGM)}. The reasoning traces were structured into three stages: independent assessment, cross-concept or ranking coherence analysis, and final refinement or selection. Only CoT samples marked as high quality and passing subsequent format checks were retained for supervised fine-tuning.

\subsection{Insight CoT generation prompt template}

\begin{quote}
\small
You are a senior endocrinologist and diabetes data analyst. Your task is to analyze a patient's CGM data and clinical records, then produce a rigorous chain-of-thought reasoning to evaluate a set of clinical insight concepts.

Glucose records include both raw CGM values and fingerstick-calibrated refined values. Use refined glucose as the primary basis: CGM\_refine = CGM + mean(CBG - CGM).

Each concept describes a clinical glucose pattern. You must assess whether the patient matches each concept and to what degree:

0: The patient does not match the concept description.

1: The patient matches the concept description to a mild/borderline degree.

2: The patient matches the concept description to a severe/significant degree.

\textbf{Three-Stage Reasoning}

Step 1: Independent Concept Assessment. For each concept, analyze the patient data independently, cite the specific data evidence, and arrive at a severity judgment of 0, 1, or 2 with a brief justification.

Step 2: Inter-Concept Relationship Analysis. Examine logical consistency across related concepts, including mutually exclusive concepts, causally linked concepts, and severity gradients within the same category.

Step 3: Refinement. Based on the relationship analysis in Step 2, correct any inconsistencies found in Step 1. If no correction is needed, state that the analysis is self-consistent.

\textbf{Quality Control}

Mark \texttt{is\_high\_quality = false} only if a concept assessment clearly contradicts the patient data, if obvious logical conflicts cannot be resolved, or if the reasoning is not self-consistent. Otherwise, mark \texttt{is\_high\_quality = true}.

\textbf{Output Format}

Output only a valid JSON object with exactly two keys:
\begin{verbatim}
{
  "cot": "Step 1: ... Step 2: ... Step 3: ...",
  "is_high_quality": true/false
}
\end{verbatim}

The \texttt{cot} field must use ``Step 1:'', ``Step 2:'', and ``Step 3:'' as prefixes. Do not reference or reveal externally provided labels in the reasoning.

\textbf{Reference Labels}

\{\{Ground\_Truth\_Labels\}\}

\textbf{Patient Data}

\{\{Patient\_Input\_Data\}\}

\textbf{Clinical Insight Concepts}

\{\{Concepts\_List\}\}
\end{quote}

\subsection{Etiology CoT generation prompt template}

\begin{quote}
\small
You are a senior endocrinologist and diabetes data analyst. Your task is to analyze a patient's CGM data and clinical records, then produce a rigorous chain-of-thought reasoning to evaluate a set of etiology concepts --- potential causes or contributing factors behind the patient's observed glucose patterns.

Glucose records include both raw CGM values and fingerstick-calibrated refined values. Use refined glucose as the primary basis: CGM\_refine = CGM + mean(CBG - CGM).

Each etiology concept describes a potential cause of the patient's glucose behavior. You must assess the causal role of each concept:

0: Not a cause. The factor is absent or irrelevant to the observed pattern.

1: Secondary/possible factor. It contributes but is not the core driver.

2: Primary cause/core driver. It is the most direct explanation for the observed pattern.

\textbf{Three-Stage Reasoning}

Step 1: Independent Causal Assessment. For each etiology concept, analyze the patient data independently, identify relevant evidence, and determine the causal role of 0, 1, or 2 with a brief justification.

Step 2: Causal Coherence Analysis. Examine logical consistency across related etiologies. Contradictory causes cannot both be primary, downstream etiologies should be absent when prerequisite events did not occur, and the set of primary causes should plausibly explain the observed glucose pattern.

Step 3: Refinement. Based on the coherence analysis in Step 2, correct any inconsistencies found in Step 1. If no correction is needed, state that the causal picture is self-consistent.

\textbf{Quality Control}

Mark \texttt{is\_high\_quality = false} only if a causal attribution clearly contradicts the patient data, if obvious logical conflicts cannot be resolved, or if the reasoning is not self-consistent. Otherwise, mark \texttt{is\_high\_quality = true}.

\textbf{Output Format}

Output only a valid JSON object with exactly two keys:
\begin{verbatim}
{
  "cot": "Step 1: ... Step 2: ... Step 3: ...",
  "is_high_quality": true/false
}
\end{verbatim}

The \texttt{cot} field must use ``Step 1:'', ``Step 2:'', and ``Step 3:'' as prefixes. Do not reference or reveal externally provided labels in the reasoning.

\textbf{Reference Labels}

\{\{Ground\_Truth\_Labels\}\}

\textbf{Patient Data}

\{\{Patient\_Input\_Data\}\}

\textbf{Etiology Concepts}

\{\{Concepts\_List\}\}
\end{quote}

\subsection{Recommendation Selection CoT generation prompt template}

\begin{quote}
\small
You are a senior endocrinologist and diabetes data analyst. Your task is to analyze a patient's CGM data and clinical records, then produce a rigorous chain-of-thought reasoning to select the single most appropriate clinical recommendation from a set of candidates.

Glucose records include both raw CGM values and fingerstick-calibrated refined values. Use refined glucose as the primary basis: CGM\_refine = CGM + mean(CBG - CGM).

You must identify the one recommendation that is the most clinically urgent and impactful for this patient.

\textbf{Three-Stage Reasoning}

Step 1: Independent Recommendation Assessment. For each candidate recommendation, briefly assess its clinical relevance, whether the underlying problem is present, and how urgent and impactful the intervention would be. Classify each as not applicable, low priority, or high priority.

Step 2: Comparative Ranking. Compare high-priority candidates according to urgency, impact, and feasibility. State the top three candidates in ranked order with brief reasoning.

Step 3: Final Selection. Select the single best recommendation from the top three. If the top candidates are close, explain the tiebreaker and state the final choice clearly.

\textbf{Quality Control}

Mark \texttt{is\_high\_quality = false} only if the selected recommendation contradicts the patient data, if the reasoning contains unresolved logical conflicts, or if the reasoning is not self-consistent. Otherwise, mark \texttt{is\_high\_quality = true}.

\textbf{Output Format}

Output only a valid JSON object with exactly two keys:
\begin{verbatim}
{
  "cot": "Step 1: ... Step 2: ... Step 3: ...",
  "is_high_quality": true/false
}
\end{verbatim}

The \texttt{cot} field must use ``Step 1:'', ``Step 2:'', and ``Step 3:'' as prefixes. Do not reference or reveal externally provided labels in the reasoning.

\textbf{Reference Labels}

\{\{Ground\_Truth\_Labels\}\}

\textbf{Patient Data}

\{\{Patient\_Input\_Data\}\}

\textbf{Candidate Recommendations}

\{\{Concepts\_List\}\}
\end{quote}

\subsection{Recommendation Prioritization CoT generation prompt template}

\begin{quote}
\small
You are a senior endocrinologist and diabetes data analyst. Your task is to analyze a patient's CGM data and clinical records, then produce a rigorous chain-of-thought reasoning to select and rank the top 5 most appropriate clinical recommendations from the full candidate set.

Glucose records include both raw CGM values and fingerstick-calibrated refined values. Use refined glucose as the primary basis: CGM\_refine = CGM + mean(CBG - CGM).

You must identify the 5 most clinically urgent and impactful recommendations, ranked from most to least important.

\textbf{Three-Stage Reasoning}

Step 1: Independent Recommendation Assessment. For each candidate recommendation, briefly assess its clinical relevance, whether the underlying problem is present, and how urgent and impactful the intervention would be. Classify each as not applicable, low priority, medium priority, or high priority.

Step 2: Ranking Coherence Analysis. From the high- and medium-priority candidates, build a coherent top-5 ranking. Prioritize acute safety concerns over optimization, prioritize dose adjustments over timing adjustments when both are relevant, and ensure that selected recommendations are not redundant or contradictory.

Step 3: Final Ranking. State the final top-5 ranking. If any adjustments were made during Step 2, briefly explain why. List the five concept keys in order from most to least important.

\textbf{Quality Control}

Mark \texttt{is\_high\_quality = false} only if a selected recommendation contradicts the patient data, if selected recommendations contain obvious logical conflicts, if a critical necessary recommendation is missing from the top five, or if the reasoning is not self-consistent. Otherwise, mark \texttt{is\_high\_quality = true}.

\textbf{Output Format}

Output only a valid JSON object with exactly two keys:
\begin{verbatim}
{
  "cot": "Step 1: ... Step 2: ... Step 3: ...",
  "is_high_quality": true/false
}
\end{verbatim}

The \texttt{cot} field must use ``Step 1:'', ``Step 2:'', and ``Step 3:'' as prefixes. Do not reference or reveal externally provided labels in the reasoning.

\textbf{Reference Labels}

\{\{Ground\_Truth\_Labels\}\}

\textbf{Patient Data}

\{\{Patient\_Input\_Data\}\}

\textbf{Full Recommendation Set}

\{\{Concepts\_List\}\}
\end{quote}

\section{Fine-tuning configuration}
\label{sec:supp_08}

GlucoMind-8B-Think was obtained by full-parameter supervised fine-tuning of Qwen3-8B using the clinician-anchored GSCR supervision data. Gemini-3.1-Pro generated the task-specific reasoning traces, which underwent format and label-consistency checks and reasoning-quality filtering. The ShanghaiT1DM training partition comprised 3,755 benchmark task instances, from which 3,142 reasoning examples were retained after quality filtering. An additional 615 quality-filtered examples derived from ShanghaiT2DM were used exclusively for recommendation concept prediction. Together, these sources yielded 3,757 reasoning examples for supervised fine-tuning. The distribution of retained examples by data source and task is provided in Supplementary Table~\ref{tab:supp_gscr_training_data}. Training was performed on an 8-card NVIDIA H20 GPU server, and the final checkpoint after the last training epoch was used for downstream evaluation. Full-parameter fine-tuning and the hyperparameters below follow the main Methods.

\subsection{Ablation study of Glycemic Sequential Concept Reasoning (GSCR) supervision}

To examine the contributions of the proposed GSCR supervision, we compared GlucoMind-8B-Think with untuned Qwen3-8B and GlucoMind-8B-Direct, a separately fine-tuned Qwen3-8B checkpoint trained with direct-answer supervision. We further evaluated a Stage-shuffled GSCR variant in which the order of the three complete CoT components---Insight CoT, Etiology CoT, and Recommendation CoT---was randomly shuffled in the training reasoning traces, while retaining the reasoning content and internal steps of each component. Other ablations removed Insight supervision, Etiology supervision, or reasoning-trace quality filtering. These comparisons examined task-specific fine-tuning, intermediate clinical concept supervision, clinical stage organization, and supervision quality. Results are presented in Supplementary Table~\ref{tab:ablation_cot}.

Task-specific direct-answer fine-tuning substantially improved
recommendation performance over the untuned Qwen3-8B model.
GlucoMind-8B-Direct achieved 45.8\% accuracy on Recommendation
Selection and 45.4\% nDCG@5 on Recommendation Prioritization,
compared with 4.2\% and 9.0\% for the untuned model.
Using GSCR supervision for GlucoMind-8B-Think further improved performance to 77.1\% and 74.1\%, respectively, representing gains of 31.3 and 28.7 percentage points over GlucoMind-8B-Direct. These results support the contribution of structured, clinician-anchored concept reasoning supervision beyond task-specific direct-answer fine-tuning.

We next examined the contributions of the intermediate clinical
reasoning tasks. Removing Insight CoT supervision decreased
Recommendation Selection accuracy from 77.1\% to 71.4\% and
Recommendation Prioritization nDCG@5 from 74.1\% to 68.9\%.
Removing Etiology CoT supervision resulted in corresponding
values of 70.9\% and 69.2\%. These reductions suggest that
supervision on both glycemic insights and plausible contributing
factors contributes to downstream recommendation selection and
prioritization, supporting the use of clinically defined
intermediate reasoning tasks to connect patient-specific
evidence with relevant management recommendations.

To examine the contribution of the proposed clinical concept sequence, we randomly shuffled the order of Insight CoT, Etiology CoT, and Recommendation CoT in the training reasoning traces before supervised fine-tuning. The content of all three CoT components, including their within-component reasoning steps, was retained. The Stage-shuffled GSCR variant achieved 59.1\% accuracy on Recommendation Selection and 57.8\% nDCG@5 on Recommendation Prioritization, decreases of 18.0 and 16.3 percentage points relative to GlucoMind-8B-Think, respectively. The reduction despite retaining all three types of intermediate reasoning content supports the contribution of their clinically motivated organization, beyond the inclusion of intermediate content alone.

Finally, omitting the reasoning-trace quality-filtering
procedure reduced Recommendation Selection accuracy to 70.3\%
and Recommendation Prioritization nDCG@5 to 66.7\%.
This result suggests that curating generated reasoning supervision is beneficial in addition to defining its clinical structure. Together, these ablations support the roles of complementary clinical concept supervision, the clinically motivated Insight--Etiology--Recommendation sequence, and quality-filtered reasoning data in improving individualized recommendation selection and prioritization.

\begin{table}[!htbp]
\caption{Fine-tuning hyperparameters for GlucoMind-8B-Think.}
\label{tab:supp_finetuning_hyperparameters}
\centering
\small
\setlength{\tabcolsep}{6pt}
\renewcommand{\arraystretch}{1.12}
\begin{tabular}{@{}p{5.0cm}p{5.0cm}@{}}
\toprule
\textbf{Hyperparameter} & \textbf{Value} \\
\midrule
\texttt{num\_train\_epochs} & 3 \\
\texttt{learning\_rate} & 1e-5 \\
\texttt{train\_batch\_size} & 64 \\
\texttt{max\_length} & 9216 \\
\texttt{tuner\_type} & full \\
\bottomrule
\end{tabular}
\end{table}

\begin{table}[!htbp]
\caption{Composition of the final Glycemic Sequential Concept Reasoning (GSCR) supervision dataset. Counts denote reasoning examples retained after quality filtering, rather than original benchmark task instances. ShanghaiT2DM contributes only recommendation concept prediction examples.}
\label{tab:supp_gscr_training_data}
\centering
\small
\setlength{\tabcolsep}{6pt}
\begin{tabularx}{\linewidth}{@{}l>{\raggedright\arraybackslash}Xr@{}}
\toprule
\textbf{Data source} & \textbf{Training task} & \textbf{Retained examples} \\
\midrule
ShanghaiT1DM & Essential Insight & 697 \\
 & Notable Insight & 561 \\
 & Essential Etiology & 1,082 \\
 & Notable Etiology & 549 \\
 & Recommendation Selection & 176 \\
 & Recommendation Prioritization & 77 \\
 & \textit{Subtotal} & 3,142 \\
\midrule
ShanghaiT2DM & Recommendation Selection & 515 \\
 & Recommendation Prioritization & 100 \\
 & \textit{Subtotal} & 615 \\
\midrule
\textbf{Total} & & \textbf{3,757} \\
\bottomrule
\end{tabularx}
\end{table}

\begin{table}[t]
\centering
\caption{Ablation study of Glycemic Sequential Concept Reasoning (GSCR) supervision on GlucoReason-Bench. GlucoMind-8B-Direct is independently fine-tuned using direct-answer supervision. Stage-shuffled GSCR randomly shuffles the order of the Insight CoT, Etiology CoT, and Recommendation CoT components in the training reasoning traces, while retaining the content and internal steps of each component. Other variants remove Insight or Etiology supervision or reasoning-trace quality filtering. Recommendation Selection is evaluated by accuracy and Recommendation Prioritization by nDCG@5. All values are percentages.}
\label{tab:ablation_cot}
\small
\setlength{\tabcolsep}{4pt}
\begin{tabularx}{\linewidth}{@{}>{\raggedright\arraybackslash}Xcc@{}}
\toprule
\textbf{Model variant}
& \textbf{Rec. Selection}
& \textbf{Rec. Prioritization} \\
& Acc. (\%) $\uparrow$
& nDCG@5 (\%) $\uparrow$ \\
\midrule
Qwen3-8B (untuned) & 4.2 & 9.0 \\
GlucoMind-8B-Direct & 45.8 & 45.4 \\
\midrule
GlucoMind-8B-Think (Stage-shuffled GSCR) & 59.1 & 57.8 \\
GlucoMind-8B-Think (w/o Insight supervision) & 71.4 & 68.9 \\
GlucoMind-8B-Think (w/o Etiology supervision) & 70.9 & 69.2 \\
GlucoMind-8B-Think (w/o quality filtering) & 70.3 & 66.7 \\
\midrule
\textbf{GlucoMind-8B-Think} & \textbf{77.1} & \textbf{74.1} \\
\bottomrule
\end{tabularx}
\end{table}

\section{Inference of independently fine-tuned GlucoMind variants}
\label{sec:supp_09}

We evaluated two independently fine-tuned variants, GlucoMind-8B-Direct and GlucoMind-8B-Think. Both were initialized from Qwen3-8B but differed in their supervision targets. GlucoMind-8B-Direct was trained using clinician-annotated direct-answer targets, whereas GlucoMind-8B-Think was trained using the proposed GSCR supervision. The two variants therefore represent distinct fine-tuned checkpoints rather than alternative inference modes of the same model.

During inference, both variants received the same task-specific patient profiles and candidate sets, where applicable. GlucoMind-8B-Direct generated concept labels, single-choice recommendations, or ranked recommendation lists directly, without an explicit intermediate reasoning trace. GlucoMind-8B-Think generated a structured reasoning trace before producing the corresponding task output. This comparison was designed to assess the performance of the two supervision strategies under the evaluated task settings.

During recommendation report generation, the GlucoMind framework followed a two-stage workflow. GlucoMind-8B-Think first selected and ranked recommendation concepts from patient-specific evidence. GPT-5.4 then received the patient profile and the predicted ranked concepts to compose an actionable recommendation report, without additional fine-tuning. Predicted Insight and Etiology concepts and intermediate reasoning traces were not passed to the composition model. Untuned Qwen3-8B, Qwen3-8B-GRPO, GlucoMind-8B-Direct and GlucoMind-8B-Think used the same GPT-5.4 report composition prompt (Supplementary Section~\ref{sec:supp_10}).

The inference parameters for GlucoMind were kept identical to those used in the general LLM evaluation. Local inference was performed with the vLLM framework on an 8-card NVIDIA H20 GPU server.

The shared inference settings used for the GlucoMind-8B-Think concept predictor were temperature 0, top-p 0.95, maximum input sequence length 9,216 tokens, and maximum completion length 4,096 tokens, consistent with the shared settings summarized in Supplementary Table~\ref{tab:supp_inference_parameters}.

\section{Recommendation report generation and evaluation}
\label{sec:supp_10}

We evaluated frontier-LLM baselines under free-form and concept-guided report-generation conditions. In the free-form condition, the LLM received the patient record. In the guided condition, it additionally received the predefined recommendation vocabulary through the reference-actions field. The two original frontier-LLM prompt templates below requested short reports containing 3--5 prioritized actions; these prompts describe the experimental baselines and do not define the structure of the integrated report produced by the GlucoMind framework. For ShanghaiT2DM report generation, references to T1DM in the free-form and guided prompts were replaced with T2DM, with all other instructions kept unchanged.

For GlucoMind and the other two-stage model comparators, recommendation concepts were first evaluated and ranked by the respective concept prediction model. GPT-5.4 received the patient profile and the predicted ranked concepts and was instructed to elaborate only the supplied actions, without introducing additional recommendations or changing their intended direction. The composition model was used without additional fine-tuning, with temperature 0.3, \texttt{max\_tokens} set to 6,144, and reasoning effort set to extra high. All four 8B model variants used the same composition prompt. The concept-constrained report composition prompt was shared across T1DM and T2DM cases. The concept-constrained action report was intended for clinician review; insulin, medication and pump-setting adjustments remained subject to professional assessment. The original Chinese composition prompt is presented below in English translation.

To assess report-level recommendation relevance independently from direct recommendation-ranking evaluations, free-text recommendations were extracted from all generated reports and mapped to the predefined 22-concept vocabulary using Gemini-3.1-Pro with a fixed prompt (Supplementary Section~\ref{sec:supp_11}). nDCG@5, Recall@5, and F1@5 were calculated against clinician-annotated relevant recommendation sets. This evaluation focuses on the relevance and ordering of management recommendations contained in the final report, rather than on writing fluency alone.

\subsection{Free-form recommendation report generation prompt template}

\noindent\textbf{System message.}
\begin{quote}
\small
You are a professional diabetes management consultant specializing in analyzing continuous glucose monitoring (CGM) data and clinical records for patients with Type 1 Diabetes Mellitus (T1DM). Your task is to generate a concise, actionable recommendation report based on the patient's glucose data, medication regimen, dietary records, and clinical indicators.

The report should directly present 3-5 prioritized actionable recommendations. Each recommendation should be brief and clearly state what the patient or clinician should do. 

Keep the report short and practical. Write in a professional yet accessible tone, suitable for both clinicians and patients to read together.
\end{quote}

\noindent\textbf{User message.}
\begin{quote}
\small
Based on the following patient's clinical records and glucose monitoring data, please generate a brief actionable recommendation report.

\textless patient\_data\textgreater

\{\{patient\_data\}\}

\textless /patient\_data\textgreater

\end{quote}

\subsection{Guided recommendation report generation prompt template}

\noindent\textbf{System message.}
\begin{quote}
\small
You are a professional diabetes management consultant specializing in analyzing continuous glucose monitoring (CGM) data and clinical records for patients with Type 1 Diabetes Mellitus (T1DM). Your task is to generate a concise, actionable recommendation report based on the patient's glucose data, medication regimen, dietary records, and clinical indicators.

You are provided with a set of reference actionable recommendations below. Use them as guidance to inform your report, but write your recommendations in natural, patient-friendly language.

The report should directly present 3-5 prioritized actionable recommendations. Each recommendation should be brief and clearly state what the patient or clinician should do. 

Keep the report short and practical.
\end{quote}

\noindent\textbf{User message.}
\begin{quote}
\small
Based on the following patient's clinical records and glucose monitoring data, please generate a brief actionable recommendation report.

\textless patient\_data\textgreater

\{\{patient\_data\}\}

\textless /patient\_data\textgreater

The following are reference actionable recommendations for your consideration:

\textless reference\_actions\textgreater

\{\{concept\_descriptions\}\}

\textless /reference\_actions\textgreater

\end{quote}

\subsection{Concept-constrained report composition prompt template}

The \texttt{patient\_data} field contained patient-specific clinical information, including basic patient information, CGM measurements and summary metrics, dietary records, and insulin or medication records. The \texttt{reference\_actions} field contained the ranked recommendation concepts predicted by the upstream model, not clinician-annotated reference labels. The term ``gold standard'' in the prompt was an instruction to treat the supplied actions as authoritative for composition; it did not denote access to ground-truth labels during report generation. Predicted Insight and Etiology concepts and intermediate CoT traces were not included. For controlled comparison, all four Qwen3-8B-based models used identical patient clinical inputs, report composition prompts, and GPT-5.4 inference configurations. Only the upstream recommendation predictor and the resulting ranked recommendation concepts differed across these conditions. The following is an English translation of the Chinese prompt used in the experiment.

\noindent\textbf{System message.}
\begin{quote}
\small
You are a professional diabetes management consultant specializing in analyzing continuous glucose monitoring (CGM) data, insulin and medication records, meal carbohydrate information, and basic clinical indicators.

You will receive patient information and a set of actionable recommendation concepts. These concepts are the gold standard. Elaborate on these recommendations using the patient information, and do not output recommendations outside the supplied set.

Report requirements:
\begin{enumerate}[leftmargin=*]
\item Use a natural, easy-to-read numbered list. Each recommendation should contain a short bold heading and a paragraph of concrete advice, for example, ``1. \textbf{Adjust pre-breakfast insulin}: Under the guidance of a physician, ...''.
\item Clearly state what the patient or clinician should do next. You may briefly relate the advice to the patient's circumstances, but do not elaborate on the analysis of clinical problems.
\item Retain the original Chinese wording of the concept as closely as possible in the heading and core action. For example, if ``increase pre-lunch insulin dose'' is selected, do not replace it with a vague expression such as ``optimize the lunch regimen''. Patient-specific details may be added for natural wording, but do not change the direction of the action or output English concept keys.
\item For adjustments to insulin doses, pump settings or medication regimens, explicitly state that implementation should follow assessment or guidance by the treating physician. Do not give precise adjustment values without sufficient evidence.
\item Do not output a patient information summary, current glycemic control status, key problem analysis, a separate clinical rationale, expected outcomes, risk discussion, follow-up plan, or conclusion.
\item Do not output reasoning traces, model labels, English reference concept keys, or JSON.
\end{enumerate}
Keep the report concise and avoid repeating the patient information.
\end{quote}

\noindent\textbf{User message.}
\begin{quote}
\small
Generate a brief Chinese actionable recommendation report based on the following patient clinical records, glucose monitoring data, and reference actions.

\textless patient\_data\textgreater

\{patient\_data\}

\textless /patient\_data\textgreater

The following actionable recommendation concepts are the gold standard. Elaborate on them using the patient information, and do not output recommendations outside this set.

\textless reference\_actions\textgreater

\{reference\_actions\}

\textless /reference\_actions\textgreater

Directly output feasible recommendations in priority order, without any other content.
\end{quote}

\section{Recommendation report evaluation prompt}
\label{sec:supp_11}

To evaluate free-text recommendation reports, we first converted each generated report into a ranked list of recommendation concept keys. This extraction and mapping step was performed using Gemini-3.1-Pro. The model was instructed to read the generated recommendation report, extract the top five recommendations, and map each recommendation to the closest predefined candidate key. If a recommendation did not match any predefined key, the model summarized it as a short Snake\_Case phrase. If fewer than five recommendations were present in the report, the remaining positions were filled with \texttt{No\_Recommendation}. The resulting list of five strings was then compared with the clinician-annotated relevant recommendation set using nDCG@5, Recall@5, and F1@5.

The fixed category mapping, micro-aggregated composition statistic, and additional category-specific reference-set relevance analysis are described in Supplementary Section~\ref{sec:supp_contextual_recommendations}.

\subsection{Report-to-concept mapping prompt template}

\noindent\textbf{System message.}
\begin{quote}
\small
You are a JSON extraction tool. You read a diabetes recommendation report and output a JSON array. You NEVER output any explanation, analysis, or reasoning. Your entire response must be a single valid JSON array.
\end{quote}

\noindent\textbf{User message.}
\begin{quote}
\small
Task: Extract the top 5 recommendations from the report below and map each to a candidate key.

Mapping rules:

- If a recommendation is semantically equivalent to a candidate key, use that exact key string.

- If a recommendation does NOT match any candidate key, summarize it as a short Snake\_Case phrase (e.g., ``Increase\_Physical\_Activity'').

- If fewer than 5 recommendations exist, fill with ``No\_Recommendation''.

Candidate keys:

\{\{candidate\_keys\_with\_descriptions\}\}

Report to analyze:

\{\{report\}\}

Respond with ONLY a JSON array of exactly 5 strings. Example format:

\begin{Verbatim}[
    breaklines=true,
    breakanywhere=true,
    breaksymbolleft={},
    breaksymbolright={},
    fontsize=\small
]
["Increase_Basal_Insulin_Dose", "Calibrate_Glucose_Monitoring_Device", "Switch_To_Rapid_Acting_Insulin", "Increase_Physical_Activity", "No_Recommendation"]
\end{Verbatim}

\end{quote}

\noindent\textbf{Required output.} A valid JSON array containing exactly five strings, corresponding to the extracted and mapped recommendation list.

\section{Representative recommendation report examples}
\label{sec:supp_12}

Three representative pairs of GlucoMind-generated single-day reports illustrate the distinction between clinician-facing management recommendations and patient-facing observations and guidance. These model-generated drafts are intended for clinician review, not independently validated treatment instructions or unsupervised patient delivery. Patient identifiers, observation dates, and redundant report headings are omitted for presentation; the clinical content is reproduced without substantive modification.

\begingroup
\newtcolorbox{anonymouspatientreport}[1]{
    width=\dimexpr\linewidth-48pt\relax,
    enhanced,
    breakable,
    sharp corners,
    colback=casebackground,
    colframe=casepurple,
    colbacktitle=casepurple,
    coltitle=white,
    title={Patient #1},
    fonttitle=\sffamily\large\bfseries,
    boxrule=0.8pt,
    titlerule=0pt,
    left=4mm,
    right=4mm,
    top=3mm,
    bottom=3mm,
    toptitle=2mm,
    bottomtitle=2mm,
    before skip=8pt,
    after skip=8pt
}
\setlist[enumerate]{leftmargin=*,label=\arabic*.,itemsep=0pt,topsep=1pt,parsep=0pt,partopsep=0pt}
\setlist[itemize]{leftmargin=*,itemsep=0pt,topsep=1pt,parsep=0pt,partopsep=0pt}
\setlength{\parskip}{0pt}

\begin{anonymouspatientreport}{1}
\small\linespread{0.94}\selectfont
\noindent\textbf{\normalsize Clinician-facing report}
\begin{enumerate}
\item \textbf{Reduce pre-breakfast insulin}: Blood glucose fell to 61.2 mg/dL after the meal at 10:42. The treating physician should reassess the insulin-to-carbohydrate ratio and the rules for additional premeal insulin at breakfast or brunch. If premeal glucose is in the normal range before a similar meal, avoid giving mealtime and correction insulin in quick succession.
\item \textbf{Increase the pre-lunch insulin dose}: Blood glucose rose to 259.2 mg/dL after 40 g of carbohydrate was consumed at 13:00. The physician should assess the lunch insulin-to-carbohydrate ratio, whether the premeal bolus was adequate, and whether basal delivery was suspended for too long after lunch. If this recurs over several consecutive days, the pre-lunch bolus may be increased or the pump settings adjusted under the physician's guidance.
\item \textbf{Standardize correction dosing}: Multiple small correction doses were given that day, with frequent additional doses in the afternoon and overnight. Follow the pump's active-insulin display and the correction factor set by the physician. Avoid repeating doses every 5--10 minutes, which can lead to insulin stacking and hypoglycemia.
\item \textbf{Monitor ketone levels}: If blood glucose stays at \(\geq\)250 mg/dL, symptoms occur, or there is a problem with pump delivery, check blood or urine ketones immediately and inspect the infusion tubing, needle, and insulin. If ketones are positive or high blood glucose persists, contact the physician promptly.
\end{enumerate}

\par\smallskip
\noindent{\color{casepurple}\rule{\linewidth}{0.7pt}}\par\smallskip
\noindent\textbf{\normalsize Patient-facing report}\par\smallskip

\noindent\textbf{Observations from the day}\par
\begin{itemize}
\item After eating at 10:42, your blood glucose was recorded as falling to \textbf{61.2 mg/dL}.
\item After eating \textbf{40 g of carbohydrate} at 13:00, your blood glucose was recorded as rising to \textbf{259.2 mg/dL}.
\item The original report noted several blood glucose-related entries in the afternoon and overnight, suggesting that changes during these periods are worth reviewing.
\end{itemize}

\noindent\textbf{Daily reminders}\par
\begin{itemize}
\item Keep your blood glucose records, especially meal times, how much carbohydrate you ate, how you felt, and how your blood glucose changed.
\item If you feel unwell or have questions about changes in your blood glucose, contact your care team promptly.
\item A one-day record reflects what was observed that day. Avoid drawing conclusions on your own based on a single day of data.
\end{itemize}

\noindent\textbf{Talking with your care team}\par
\begin{itemize}
\item Ask your care team to review the drop to \textbf{61.2 mg/dL} after eating at 10:42.
\item Ask your care team to review the rise to \textbf{259.2 mg/dL} after eating \textbf{40 g of carbohydrate} at 13:00.
\item Go over the afternoon and overnight blood glucose entries with your care team to see whether further monitoring is needed.
\end{itemize}
\end{anonymouspatientreport}

\clearpage

\begin{anonymouspatientreport}{2}
\small\linespread{0.94}\selectfont
\noindent\textbf{\normalsize Clinician-facing report}
\begin{enumerate}
\item \textbf{Increase the basal insulin dose}: Overnight and fasting blood glucose remained at 221--284 mg/dL, with no hypoglycemia observed. The treating physician should promptly review the current Novolin regimen and the basal delivery records and assess whether to increase basal insulin or revise the basal treatment plan. Do not increase the dose on your own.
\item \textbf{Increase the pre-lunch insulin dose}: Blood glucose rose from 264 mg/dL to 326 mg/dL after lunch. The treating physician should consider lunch carbohydrate intake, injection timing, and insulin sensitivity when assessing whether to increase the pre-lunch insulin dose. Avoid additional injections or dose stacking without guidance.
\item \textbf{Increase the pre-dinner insulin dose}: Blood glucose peaked at 344 mg/dL after dinner. The treating physician should review the pre-dinner dose and injection timing and assess whether to increase the pre-dinner insulin dose or change the type of insulin used.
\item \textbf{Standardize correction dosing for high blood glucose}: Ask the treating physician to specify how to calculate the correction dose, the minimum interval between injections, and when to recheck blood glucose. If blood glucose stays above 300 mg/dL, check blood or urine ketones as directed. Seek medical care immediately if ketones are positive or if there is vomiting, abdominal pain, or abnormal breathing.
\item \textbf{Reduce the total portion of staple foods at each meal}: While continuing to eat vegetables and a moderate amount of protein, reduce portions of staple foods such as multigrain rice and multigrain steamed buns. Keep the carbohydrate amount for each meal consistent. Keep a continuing record of meal portions and postmeal changes on continuous glucose monitoring (CGM) so the physician can use the information to match premeal insulin to food intake.
\end{enumerate}

\par\smallskip
\noindent{\color{casepurple}\rule{\linewidth}{0.7pt}}\par\smallskip
\noindent\textbf{\normalsize Patient-facing report}\par\smallskip

\noindent\textbf{Observations from the day}\par
\begin{itemize}
\item Overnight and fasting blood glucose remained at 221--284 mg/dL. No low blood glucose was recorded that day.
\item After lunch, blood glucose rose from 264 mg/dL to 326 mg/dL.
\item After dinner, blood glucose reached a high of 344 mg/dL.
\item These are observations from a single day. This report alone cannot establish how changes in blood glucose relate to diet or other factors.
\end{itemize}

\noindent\textbf{Daily reminders}\par
\begin{itemize}
\item Keep monitoring your blood glucose as instructed. Do not change or take extra medication on your own.
\item You can record the types and approximate portions of staple foods you eat at each meal and how your blood glucose changes afterward. Share these records with your care team.
\item Aim for a balance of vegetables, protein, and staple foods. Try to keep the amount of staple food you eat at each meal fairly consistent.
\item If you have significant symptoms, follow the plan your care team has already given you and seek medical help promptly.
\end{itemize}

\noindent\textbf{Talking with your care team}\par
\begin{itemize}
\item Let your care team know promptly that your blood glucose stayed high overnight, while fasting, and after meals.
\item When you see or speak with your care team, bring that day's records of blood glucose, meals, and symptoms so you can discuss these observations.
\item Ask your care team to explain what to do if your blood glucose stays high or if you experience vomiting, abdominal pain, or abnormal breathing.
\end{itemize}
\end{anonymouspatientreport}

\clearpage

\begin{anonymouspatientreport}{3}
\small\linespread{0.94}\selectfont
\noindent\textbf{\normalsize Clinician-facing report}
\begin{enumerate}
\item \textbf{Administer correction insulin}: Blood glucose continued rising after lunch to about 306 mg/dL, with no correction dose documented for several hours. If glucose remains above target after a meal or outside mealtimes in the future, use the pump's correction factor to calculate and promptly deliver a correction bolus to avoid prolonged hyperglycemia.
\item \textbf{Increase the pre-lunch insulin dose}: Marked delayed hyperglycemia followed the intake of 25 g of carbohydrate at 12:26. Ask the treating physician to review the lunch insulin-to-carbohydrate ratio, correction factor, and pump delivery records. If needed, increase the pre-lunch bolus or use a delivery pattern better suited to the meal.
\item \textbf{Increase the basal insulin dose}: Blood glucose remained around 180--230 mg/dL from overnight into the early morning and required several small corrections. The physician should assess the basal rate from 00:00--03:00 and, if needed, increase it slightly during that interval.
\item \textbf{Monitor ketone levels}: There is a history of ketoacidosis, and blood glucose exceeded 300 mg/dL that day. If blood glucose remains \(>\)250--300 mg/dL in the future, if you feel unwell, or if glucose does not fall after a correction, check blood or urine ketones immediately and follow the physician's plan for managing high blood glucose and ketones.
\item \textbf{Standardize pump delivery and meal logging}: If blood glucose still rises rapidly after an adequate mealtime insulin dose, check the infusion tubing, needle or infusion site, and whether the insulin is still effective. Change the infusion site if needed. Accurately record the amount of carbohydrate at each meal and whether the meal is high in fat and protein so the physician can assess whether the pump settings need adjustment.
\end{enumerate}

\par\smallskip
\noindent{\color{casepurple}\rule{\linewidth}{0.7pt}}\par\smallskip
\noindent\textbf{\normalsize Patient-facing report}\par\smallskip

\noindent\textbf{Observations from the day}\par
\begin{itemize}
\item Blood glucose continued rising after lunch, reaching about \textbf{306 mg/dL} and staying elevated for several hours.
\item The report records a noticeable delayed rise in blood glucose after you ate \textbf{about 25 g of carbohydrate at 12:26}.
\item Blood glucose stayed elevated from overnight into the early morning, at around \textbf{180--230 mg/dL}.
\item The original report noted a history of ketoacidosis. Readings above \textbf{300 mg/dL} were also observed that day.
\end{itemize}

\noindent\textbf{Daily reminders}\par
\begin{itemize}
\item Keep monitoring your blood glucose as instructed by your care team. Pay attention to periods when it may fluctuate, including after meals and from overnight into the early morning.
\item Record roughly what you eat at each meal, your estimated carbohydrate intake, whether the meal is high in fat and protein, and how your blood glucose changes afterward. This will make the records easier to review later.
\item If your blood glucose is repeatedly very high, you feel unwell, or you have questions about pump delivery or records, follow your existing personal care plan and contact your care team promptly.
\end{itemize}

\noindent\textbf{Talking with your care team}\par
\begin{itemize}
\item Show your care team the rise in blood glucose after lunch, the meal record at 12:26, and the glucose readings that followed.
\item Discuss the sustained overnight and early-morning elevations with your care team and check whether your pump and meal records are complete.
\item If you are concerned about high blood glucose or ketones, ask your care team to help you confirm that you understand your existing plan and whether you need to review it.
\end{itemize}
\end{anonymouspatientreport}

\endgroup

\section{External physician evaluation and physician--AI collaboration protocol}
\label{sec:supp_13}
\subsection{Comparative assessment of report quality}

Three attending physicians independently assessed anonymized daily and longitudinal reports from the evaluation cohorts described in the main manuscript. Two of these
physicians had also participated in clinical concept annotation. Daily reports were assessed in AZT1D (25 patients), the held-out ShanghaiT2DM subset (25 patients), and the FAH-USTC day-3 and day-14 evaluations (60 and 86 patients, respectively). The corresponding 3-day and 14-day longitudinal reports were also assessed in FAH-USTC; these two patient cohorts did not overlap. The evaluations compared the GlucoMind framework with Gemini-3.1-Pro under free-form and concept-guided conditions. For each patient and report type, reports from the three methods were presented together, with presentation order independently randomized for each physician. Physicians received a standardized evaluation rubric and participated in a calibration exercise before formal assessment. They reviewed the corresponding patient records and rated the reports independently, blinded to model labels and the ratings of other physicians.

All three physicians assessed every report, with no missing ratings. The same rubric was applied to daily and longitudinal reports. Five ordinal dimensions were assessed: factuality, problem detection, intervention appropriateness, coverage, and clarity, using poor, moderate, or good ratings. For the reported dimension-level mean scores, ratings were first averaged across patients for each physician within each evaluation group and method, and then averaged across the three physicians with equal weight. The evaluation criteria are provided in Supplementary Table~\ref{tab:physician_evaluation_criteria}.

\subsection{Relative preference agreement}

The objective of physician assessment was to compare report quality across generation methods. To characterize the consistency of these comparative judgments, we conducted a complementary analysis of relative method preferences derived from within-physician ratings. Within each patient, report type and evaluation dimension, the sign of the difference between two method scores defined a preference (positive, negative or tied). Three method pairs and three physician pairs were considered.

Explicit preference agreement was the proportion of comparisons with matching preference directions among those for which both physicians had valid ratings for both methods and expressed non-tied preferences. No-reversal agreement was the proportion without opposite preference directions among comparisons with valid ratings for both physicians and at least one non-tied preference. A tie from one physician and a strict preference from the other counted as no reversal; comparisons in which both physicians expressed ties were excluded. Neither pairwise measure required ratings from the third physician.

Complete ranking agreement was evaluated at the patient--report-type--dimension level. Among units with valid ratings for all three methods from all three physicians, it was the proportion in which all physicians assigned identical relative orderings, including all tie relations. A three-way tie shared by all physicians counted as complete ranking agreement.

Each proportion was calculated separately for each evaluation dimension by pooling eligible comparisons across evaluation groups (micro-aggregation). The 95\% confidence intervals were estimated using cohort-stratified patient-level cluster bootstrap resampling, sampling the original number of patients with replacement within each cohort and retaining all methods, physicians and report types for each sampled patient. Daily and longitudinal reports from the same FAH-USTC patient were resampled jointly. These descriptive measures are not chance-corrected reliability coefficients. Results are presented in Supplementary Section~\ref{sec:supp_relative_preference_agreement} and Supplementary Table~\ref{tab:supp_relative_preference_agreement}.

Rating-level agreement estimates are reported separately in Supplementary Table~\ref{tab:physician_report_agreement}.

\subsection{Physician--AI collaboration protocol}

In the separate offline physician--AI collaboration study,
the same three attending physicians who participated in the
report quality evaluation prepared reports for 15 FAH-USTC
cases under a counterbalanced design involving independent
writing, Gemini-3.1-Pro-assisted writing, and
GlucoMind-assisted writing. Report preparation time included
model generation time in AI-assisted conditions. A chief
physician who did not participate in report preparation
compared finalized reports under blinded conditions.
The main Methods describe the statistical analysis and the
better/comparable/worse quality comparisons. Both AI-assisted
conditions involved physician review and editing rather than
autonomous patient-directed report delivery.

\begin{table*}[ht]
\centering
\caption{Criteria used for physician evaluation of daily and longitudinal management report quality.}
\label{tab:physician_evaluation_criteria}
\small
\begin{tabularx}{\textwidth}{
    @{}
    >{\raggedright\arraybackslash}p{3.2cm}
    >{\raggedright\arraybackslash}X
    @{}
}
\hline
\textbf{Dimension} & \textbf{Definition} \\
\hline

Factuality
& Consistency of reported glucose values, time points, meals,
carbohydrate intake, insulin doses, and glucose trends with the input
CGM and clinical data; absence of fabricated or incorrectly referenced
information. \\

Problem detection
& Correct identification of clinically relevant problems, including
hypoglycemia, hyperglycemia, abnormal postprandial excursions, nocturnal
glucose patterns, and insulin--carbohydrate mismatch, without treating
nonexistent abnormalities as major problems. \\

Intervention appropriateness
& Consistency of recommendations with the available data and identified
problems; safety, conservativeness, and clinical actionability of the
proposed interventions; avoidance of unsupported insulin adjustments,
particularly major changes to basal or mealtime insulin doses. \\

Coverage
& Coverage of overall glucose trends, postprandial and nocturnal
abnormalities, hypo- and hyperglycemia risks, insulin- and diet-related
factors, and follow-up monitoring, with clear prioritization of the most
important issues. \\

Clarity
& Clarity of report structure and language, comprehensibility for
clinicians and patients, specificity and traceability of recommendations,
and appropriate indication of the need for repeated or longer-term
monitoring. \\
\hline
\end{tabularx}
\end{table*}

\begin{table}[htbp]
\centering
\caption{Pooled inter-rater agreement in physician assessment of daily and longitudinal management report quality. Agreement was calculated separately for each dimension across reports from all evaluation groups and all three generation methods. $\kappa_{12}$, $\kappa_{13}$, and $\kappa_{23}$ denote pairwise weighted Cohen's $\kappa$ for physicians 1--2, 1--3, and 2--3, respectively. Mean $\kappa$ is their arithmetic mean. Exact agreement denotes identical ratings from all three physicians. Values are point estimates.}
\label{tab:physician_report_agreement}
\small
\setlength{\tabcolsep}{3pt}
\begin{tabularx}{\textwidth}{@{}>{\raggedright\arraybackslash}Xrrrrrr@{}}
\toprule
\textbf{Dimension} & \shortstack{Ordinal\\$\alpha$} & $\kappa_{12}$ & $\kappa_{13}$ & $\kappa_{23}$ & \shortstack{Mean\\$\kappa$} & \shortstack{Exact\\agreement (\%)} \\
\midrule
Factuality & 0.138 & 0.040 & 0.165 & 0.193 & 0.133 & 55.9 \\
Problem detection & 0.118 & 0.170 & 0.036 & 0.140 & 0.115 & 52.5 \\
Intervention appropriateness & 0.183 & 0.074 & 0.295 & 0.129 & 0.166 & 38.4 \\
Coverage & 0.064 & 0.165 & 0.002 & 0.145 & 0.104 & 41.2 \\
Clarity & $-0.044$ & $-0.007$ & $-0.022$ & 0.062 & 0.011 & 38.4 \\
\bottomrule
\end{tabularx}
\end{table}

\section{GlucoReason-Bench construction diagram}
\label{sec:supp_relocated_displays}

The concept construction and clinical annotation workflow is shown in Supplementary Fig.~\ref{fig:supp_benchmark_construction}. The benchmark vocabulary, concept group construction, clinician-informed frequency stratification, and task instance statistics are described in Supplementary Section~\ref{sec:supp_02} (Supplementary Tables~\ref{tab:supp_insight_group_mapping}, \ref{tab:supp_etiology_group_mapping} and~\ref{tab:supp_group_statistics}).

\begin{figure}[p]
\centering
\includegraphics[
  width=0.95\textwidth,
  height=0.78\textheight,
  keepaspectratio
]{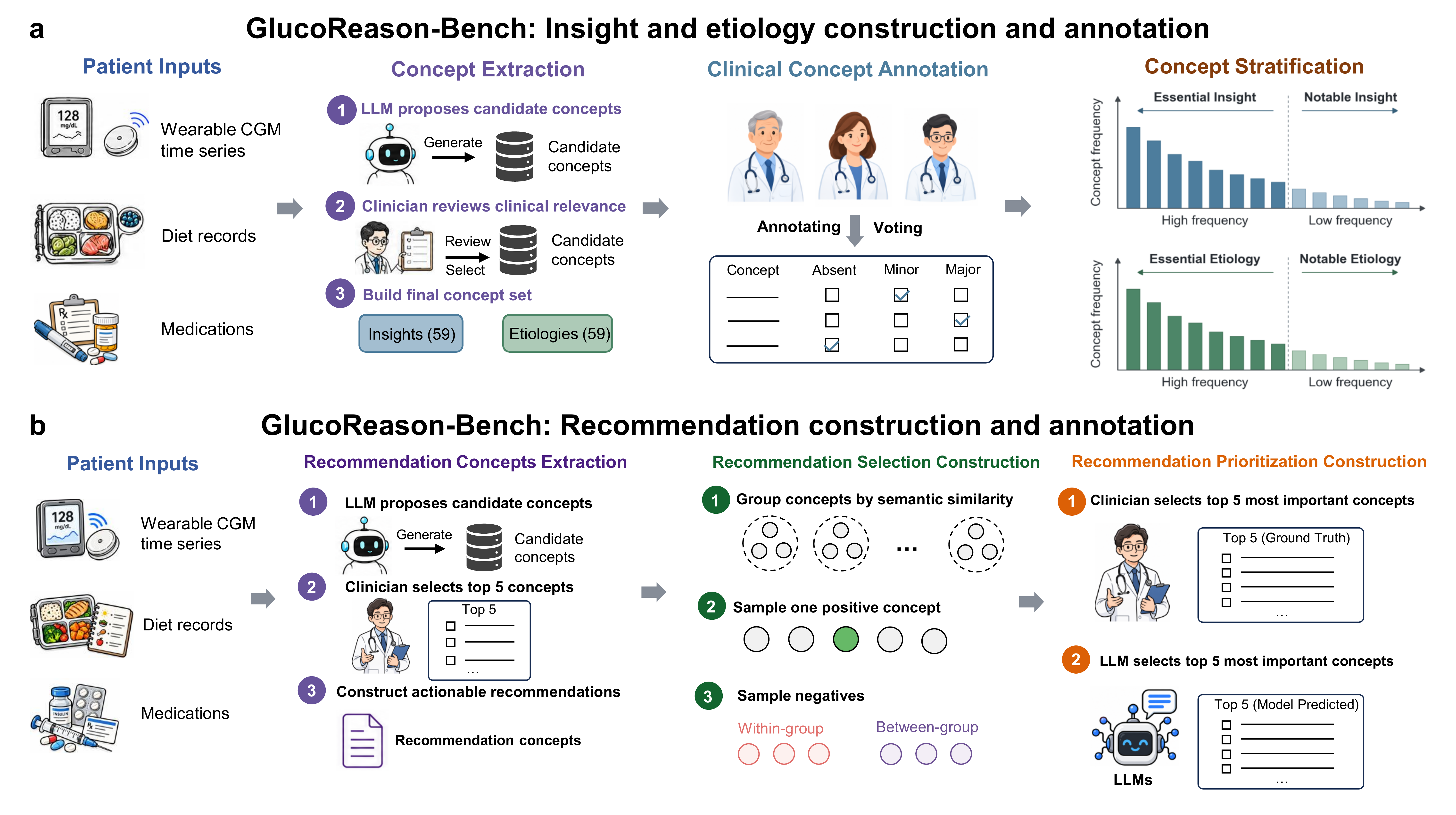}
\caption{Construction and clinical annotation of GlucoReason-Bench.
(a) Insight and etiology concept extraction, independent physician 
annotation, consensus-based label determination, and frequency-based 
stratification.
(b) Recommendation concept extraction, clinician annotation, and 
construction of recommendation selection and prioritization tasks.
}
\label{fig:supp_benchmark_construction}
\end{figure}


\clearpage
\section{Interpretability and longitudinal report generation}
\label{sec:supp_interpretability_longitudinal}

Supplementary Fig.~\ref{fig:supp_interpretability_longitudinal} illustrates the inspectable clinical concepts, a representative comparison of recommendations, and the shared longitudinal summarization workflow. The representative comparison is illustrative rather than a population-level evaluation. The report examples and physician assessment protocol are described in Supplementary Sections~\ref{sec:supp_12} and~\ref{sec:supp_13}, respectively.

\subsection{Longitudinal report synthesis prompt template}

GPT-5.5 synthesized chronologically ordered daily reports without access to the source patient records or original CGM time series. The three-day prompt instructed the model to identify recurring and contradictory patterns, infer plausible shared causes, and prioritize recommendations according to the consistency and strength of evidence in the daily reports. The 14-day version followed the same prompt design, with the observation window and input report sequence extended to 14 days. Within each evaluation window, identical synthesis prompts and inference configurations were applied across all three report generation methods. The following is an English translation of the original Chinese three-day template.

\noindent\textbf{System message.}
\begin{quote}
\small
You are a diabetes clinician. You will receive three daily clinician-facing reports for the same patient, arranged chronologically. After synthesizing the information from the three days, generate a concise, concrete Chinese actionable recommendation report in priority order for the treating physician.

Your core task is to identify cross-day patterns and select recommendations supported by stronger evidence. Do not simply concatenate or recount the three daily reports.

Before organizing the recommendations, consider the following four aspects:
\begin{enumerate}[leftmargin=*]
\item Similar patterns: identify recurring glucose phenomena, time periods, meal or medication issues, and recommendations with consistent directions across days. Combine the evidence to judge which problems are more likely to recur.
\item Contradictory patterns: identify opposite observations or opposing adjustment directions for the same meal or time period on different days. Examine possible contextual explanations, such as meal size, medication timing, overlapping correction doses, basal delivery or activity differences. Distinguish differences between time periods from genuine contradictions. Do not mechanically vote or average adjustment directions; propose an approach that better explains the three days of information, specifying conditions where necessary.
\item Plausible shared causes: connect apparently different phenomena. For example, postprandial hyperglycemia followed by frequent corrections and subsequent hypoglycemia may belong to the same chain of problems. Reasonable integrative inferences not explicitly stated in the original reports are permitted; explain which factor might account for problems on multiple days or time periods and combine recommendations accordingly. Use expressions such as ``possibly'' or ``suggests'' without repeatedly emphasizing that causality is uncertain.
\item Compare the strength of evidence for recommendations: prioritize recommendations supported by similar observations across days, consistent directions, and the ability to explain multiple problems. Lower the priority of recommendations supported by only one day or contradicted by other days, or make them conditional. Important events such as a single episode of severe hypoglycemia may still receive high priority. Repeated recommendations do not establish that they were implemented or necessarily correct; judge them against the reported observations.
\end{enumerate}

When synthesizing, distinguish the following three cases to keep judgments concrete and accurate:
\begin{itemize}[leftmargin=*]
\item Shared observations are different from shared recommendations. For example, if the first two days explicitly report post-correction hypoglycemia and the third day only recommends standardized correction, summarize this as recurrent post-correction hypoglycemia on the first two days and consistent correction advice in all three reports, not hypoglycemia after correction on all three days.
\item Shared causes may be inferred, but do not fabricate missing links in a chain of events. For example, postprandial hyperglycemia on one day and a glucose decrease on another do not establish that the first day began with hypoglycemia or that its hyperglycemia was rebound-related or incidental. Consider candidate causes such as meal--dose matching, medication timing or overlapping corrections, and prioritize a response using the available records. Use wording such as ``may be related to'' or ``more consistent with'' rather than unsupported claims such as ``proves'', ``directly causes'', or ``is definitively the central cause''.
\item Preserve dates, meals and numerical values as originally stated. A glucose value of 50 mg/dL on one day must not be described as occurring on both later days. Conditional thresholds are not measured outcomes; differing daily dosing thresholds must not be combined into a new numerical range. When days show opposing patterns, do not deem a recommendation incorrect merely by counting occurrences.
\end{itemize}

Actionable recommendation requirements:
\begin{itemize}[leftmargin=*]
\item Provide 3--5 actions most worth taking, merging repetitions. Each should state what to do, with one or two sentences explaining the cross-day pattern, plausible shared cause, or reason for greater confidence.
\item When the evidence is consistent, give directional advice such as reducing insulin for a particular meal, standardizing corrections, adjusting medication timing, or checking basal rates during a specific period. Do not reduce every action to a generic request for further verification or assessment. For medication or pump settings, state that the treating physician determines implementation.
\item For genuine contradictions, prioritize the more credible shared cause or give a clear conditional adjustment direction rather than only stating that a conflict prevents judgment.
\item Retain and synthesize evidence-supported routine management advice from the original reports. Do not fabricate precise medication doses, adjustment percentages or pump parameters.
\item Use only patient information contained in the three reports. Do not access or pretend to have reviewed source patient data, and do not invent three-day summary metrics. Preserve units when citing glucose values and do not confuse dates or meals. Do not convert conditional thresholds, preventive reminders or recommendations into events that have already occurred.
\end{itemize}

The output format should be essentially the same as that of a single-day actionable recommendation report:

1. \textbf{Short, specific action heading}: State the recommended action first, followed by the supporting similar pattern, contradictory pattern or plausible shared cause. Refer naturally to day1/day2/day3 or ``the first two days'' or ``the last two days'' if appropriate; there is no need to list every daily value.

2. \textbf{Another action heading}: ...

Output only 3--5 numbered recommendations, one paragraph per item, with a total length of approximately 450--800 Chinese characters. Do not output a report title, tables, patient summary, day-by-day review, separate analysis section, confidence scores, disclaimers or conclusion. Use concise and specific language similar to the daily clinician report, so that the reader can identify which actions to prioritize.
\end{quote}

\noindent\textbf{User message.}
\begin{quote}
\small
Synthesize the following three daily clinician reports for the same patient, identify similar patterns, contradictory patterns and plausible shared causes, and output recommendations supported by stronger evidence.

Observation period: \{start date\} to \{end date\}.

Directly output 3--5 numbered recommendations in the same format as the daily report.

\textless daily\_report day="day1" date="\{day 1 date\}"\textgreater

\{full day 1 clinician report\}

\textless /daily\_report\textgreater

\textless daily\_report day="day2" date="\{day 2 date\}"\textgreater

\{full day 2 clinician report\}

\textless /daily\_report\textgreater

\textless daily\_report day="day3" date="\{day 3 date\}"\textgreater

\{full day 3 clinician report\}

\textless /daily\_report\textgreater
\end{quote}

\begin{figure}[p]
\centering
\includegraphics[
  width=1.0\textwidth,
  height=0.78\textheight,
  keepaspectratio
]{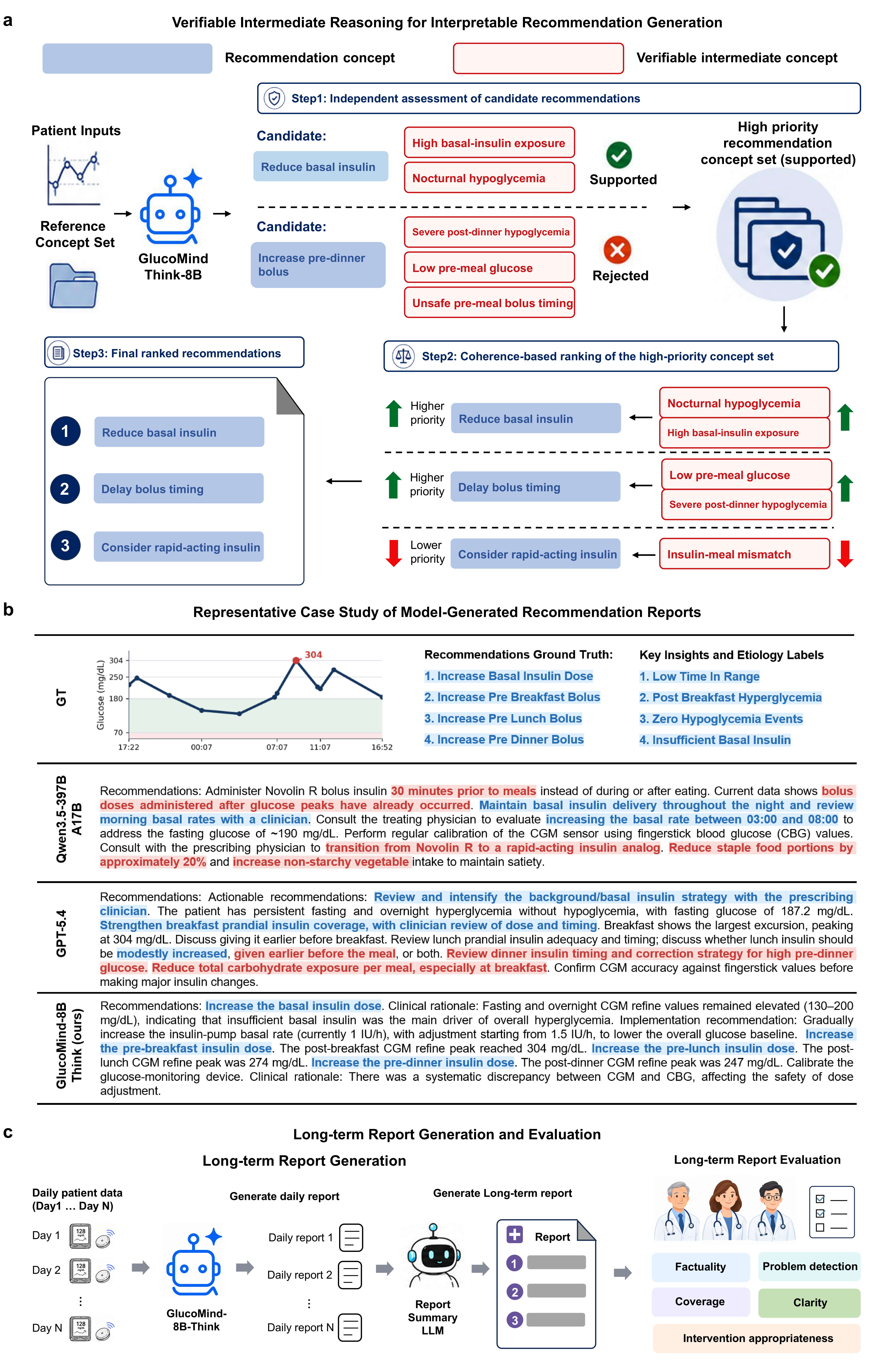}
\caption{Interpretability and longitudinal generation
of individualized management reports.
(a) Example of GlucoMind reasoning with clinically
defined, inspectable intermediate concepts. Dark-blue text
indicates recommendation concepts, and red text
indicates intermediate clinical concepts.
(b) Representative comparison of clinician-annotated
recommendations and model-generated reports.
Blue and red text indicate correct and incorrect
or incomplete content, respectively.
(c) Generation and evaluation of longitudinal
management reports from daily reports using
a shared summarization model.
}
\label{fig:supp_interpretability_longitudinal}
\end{figure}
\clearpage

\section{Recommendation category composition and reference-set relevance}
\label{sec:supp_contextual_recommendations}

\subsection{Fixed recommendation category mapping}

To characterize the contextual specificity of management recommendations, we partitioned the 22 predefined recommendation concepts into six broadly applicable and 16 context-dependent concepts using a fixed concept-level mapping (Supplementary Table~\ref{tab:supp_contextual_mapping}). This mapping was applied to both benchmark ranking predictions and recommendations extracted from generated reports. Recommendation entries outside the predefined vocabulary were excluded from the category analysis. These operational categories describe recommendation types rather than their appropriateness for an individual patient.

\begin{table}[!htbp]
\caption{Fixed mapping of the 22 recommendation concepts used in the recommendation-category composition analysis. The labels denote operational concept categories rather than patient-level appropriateness or safety.}
\label{tab:supp_contextual_mapping}
\centering
\small
\setlength{\tabcolsep}{5pt}
\renewcommand{\arraystretch}{1.12}
\begin{tabularx}{\linewidth}{@{}p{0.23\linewidth}r>{\raggedright\arraybackslash}X@{}}
\toprule
\textbf{Category} & \textbf{No.} & \textbf{Recommendation concepts} \\
\midrule
Broadly applicable & 6 & Calibrate glucose monitoring device; switch to rapid-acting insulin; increase dietary protein intake; monitor ketone levels; reduce refined carbohydrate intake; reduce total carbohydrate intake. \\
\addlinespace
Context-dependent & 16 & Increase basal insulin dose; increase pre-breakfast bolus; increase pre-lunch bolus; increase pre-dinner bolus; reduce basal insulin; reduce pre-breakfast insulin; reduce pre-lunch insulin; reduce pre-dinner insulin; regulate rescue carbohydrate intake; delay breakfast injection; delay lunch injection; delay dinner injection; advance breakfast injection; advance lunch injection; advance dinner injection; administer correction bolus. \\
\bottomrule
\end{tabularx}
\end{table}

The category composition is calculated by micro-aggregation across reports. Let $n_{i,C}$ and $n_{i,B}$ denote the counts of recommendation entries included in the context-dependent and broadly applicable categories, respectively, for case $i$. The context-dependent proportion is
\begin{equation}
\mathrm{Ratio}_{C} = \frac{\sum_i n_{i,C}}{\sum_i (n_{i,C}+n_{i,B})}.
\label{eq:supp_contextual_ratio}
\end{equation}
The broadly applicable proportion is $1-\mathrm{Ratio}_{C}$. Both proportions are calculated over all recommendation entries included in the category analysis.

\subsection{Context-dependent recommendation relevance}

As an additional exploratory analysis, we evaluated agreement with clinician-annotated references specifically for the context-dependent category in a 20-case evaluation. For a given method, let $N_{\mathrm{pred},C}$ denote the total number of predicted context-dependent recommendations, $N_{\mathrm{ref},C}$ the total number of reference context-dependent recommendations, and $TP_C$ the number of context-dependent predictions matched to the reference for the corresponding case. Micro-averaged reference-set precision, recall, and F1 were calculated from the aggregate counts as
\begin{equation}
P_C = \frac{TP_C}{N_{\mathrm{pred},C}}, \qquad
R_C = \frac{TP_C}{N_{\mathrm{ref},C}}, \qquad
F1_C = \frac{2TP_C}{N_{\mathrm{pred},C}+N_{\mathrm{ref},C}}.
\label{eq:supp_contextual_prf}
\end{equation}
These metrics quantify agreement with clinician-annotated context-dependent recommendations. The results are presented in Supplementary Table~\ref{tab:supp_contextual_relevance}.

\begin{table}[!htbp]
\caption{Micro-averaged reference-set relevance of context-dependent recommendations in a 20-case evaluation. Pred. and Ref. denote the numbers of predicted and reference context-dependent recommendations, respectively; TP denotes matched recommendations. Precision, recall and F1 are percentages. Results are descriptive point estimates.}
\label{tab:supp_contextual_relevance}
\centering
\small
\setlength{\tabcolsep}{4pt}
\renewcommand{\arraystretch}{1.12}
\begin{tabularx}{\linewidth}{@{}>{\raggedright\arraybackslash}Xrrrrrrr@{}}
\toprule
\textbf{Method} & \textbf{Cases} & \textbf{Pred.} & \textbf{Ref.} & \textbf{TP} & \textbf{Precision} & \textbf{Recall} & \textbf{F1} \\
\midrule
Qwen3.5-397B-A17B & 20 & 46 & 47 & 18 & 39.1 & 38.3 & 38.7 \\
Gemini-3.1-Pro & 20 & 61 & 47 & 23 & 37.7 & 48.9 & 42.6 \\
GPT-5.4 & 20 & 72 & 47 & 33 & 45.8 & 70.2 & 55.5 \\
GlucoMind & 20 & 75 & 47 & 37 & 49.3 & 78.7 & 60.7 \\
\bottomrule
\end{tabularx}
\end{table}

Among the four evaluated methods, GlucoMind achieves the highest micro-averaged precision (49.3\%), recall (78.7\%), and F1 (60.7\%) for context-dependent recommendations, indicating greater recovery of clinician-annotated recommendations with higher precision than the evaluated baselines in this 20-case evaluation.

\section{Physician agreement in comparative report assessment}
\label{sec:supp_relative_preference_agreement}

Relative preference agreement derived from physician ratings is summarized in Supplementary Table~\ref{tab:supp_relative_preference_agreement}. Among pairwise comparisons in which both physicians expressed non-tied preferences, agreement was 75.6\%, 73.9\%, and 75.1\% for factuality, problem detection, and intervention appropriateness, respectively, and 67.9\% and 57.4\% for coverage and clarity. No-reversal agreement ranged from 92.0\% to 94.8\%, whereas complete ranking agreement ranged from 27.6\% to 39.9\%. Physicians showed greater observed directional agreement in their comparative assessments of factuality, problem detection, and intervention appropriateness than in coverage and clarity.

\begin{table}[!htbp]
\caption{Agreement in physicians' relative assessments of report-generation methods. Values are percentages with 95\% confidence intervals in parentheses, estimated using cohort-stratified patient-level cluster bootstrap resampling. Explicit preference agreement is conditional on both physicians expressing non-tied preferences; no-reversal agreement allows a tie from one physician but excludes comparisons in which both express ties. Complete ranking agreement requires all three physicians to assign identical orderings, including ties. Definitions are provided in Supplementary Section~\ref{sec:supp_13}.}
\label{tab:supp_relative_preference_agreement}
\centering
\small
\setlength{\tabcolsep}{4pt}
\renewcommand{\arraystretch}{1.15}
\begin{tabularx}{\linewidth}{@{}>{\raggedright\arraybackslash}Xccc@{}}
\toprule
\textbf{Dimension} & \shortstack{\textbf{Explicit preference}\\\textbf{agreement}} & \shortstack{\textbf{No-reversal}\\\textbf{agreement}} & \shortstack{\textbf{Complete ranking}\\\textbf{agreement}} \\
\midrule
Factuality & 75.6 (66.4--83.4) & 94.8 (92.9--96.4) & 37.1 (31.8--42.9) \\
Problem detection & 73.9 (65.5--81.2) & 93.5 (91.2--95.4) & 39.9 (34.5--46.2) \\
Intervention appropriateness & 75.1 (68.0--81.4) & 92.3 (90.2--94.2) & 34.0 (29.4--39.2) \\
Coverage & 67.9 (60.0--75.5) & 92.3 (90.1--94.3) & 27.6 (24.1--31.8) \\
Clarity & 57.4 (48.1--66.9) & 92.0 (90.0--94.0) & 36.5 (31.8--41.8) \\
\bottomrule
\end{tabularx}
\end{table}

\clearpage
\end{document}